\documentclass[10pt]{article}
\usepackage[utf8]{inputenc}
\usepackage{pgfplots}
\pgfplotsset{compat=1.15}
\usepackage{setspace}
\usepackage{geometry}
\usepackage{subcaption}
\usepackage{multirow}
\providecommand{\tmix}{t_{\mathrm{mix}}}
\providecommand{\tavg}{t_{\mathrm{avg}}}

\providecommand{\var}{\mathrm{Var}}

\providecommand{\ra}{\rightarrow}

\providecommand{\ds}{\dots}

\providecommand{\cA}{\mathcal{A}}
\providecommand{\cB}{\mathcal{B}}

\providecommand{\cD}{\mathcal{D}}

\providecommand{\cF}{\mathcal{F}}

\providecommand{\cI}{\mathcal{I}}

\providecommand{\cM}{\mathcal{M}}

\providecommand{\cS}{\mathcal{S}}
\providecommand{\cT}{\mathcal{T}}
\providecommand{\cU}{\mathcal{U}}

\providecommand{\bA}{\mathbf{A}}
\providecommand{\bB}{\mathbf{B}}

\providecommand{\bD}{\mathbf{D}}

\providecommand{\bG}{\mathbf{G}}

\providecommand{\bI}{\mathbf{I}}

\providecommand{\bK}{\mathbf{K}}

\providecommand{\bP}{\mathbf{P}}
\providecommand{\br}{\mathbf{r}}
\providecommand{\bQ}{\mathbf{Q}}
\providecommand{\bR}{\mathbf{R}}

\providecommand{\bU}{\mathbf{U}}
\providecommand{\bV}{\mathbf{V}}

\providecommand{\bY}{\mathbf{Y}}
\providecommand{\bZ}{\mathbf{Z}}
\providecommand{\bPi}{\mathbf{\Pi}}
\providecommand{\bDelta}{\mathbf{\Delta}}

\providecommand{\R}{\mathbb{R}}

\providecommand{\I}{\mathbb{I}}

\providecommand{\E}{\mathbb{E}}

\providecommand{\frakM}{\mathfrak{M}}

\providecommand{\TV}[1]{d_{\mathrm{TV}}\left(#1\right)}
\providecommand{\spnorm}[1]{\mathrm{sp}\left(#1\right)}
\providecommand{\linftynorm}[1]{\left\|#1\right\|_\infty}
\providecommand{\lonenorm}[1]{\left\|#1\right\|_1}

\providecommand{\set}[1]{\left\{#1\right\}}

\providecommand{\ceil}[1]{\left\lceil#1\right\rceil}

\providecommand{\sqbk}[1]{\left[#1\right]}
\providecommand{\sqbkcond}[2]{\left[#1\,\middle|\,#2\right]}

\providecommand{\bracket}[1]{\left(#1\right)}

\providecommand{\opspnorm}[1]{\left\|#1\right\|_{\mathrm{sp}\to\mathrm{sp}}}

\usepackage{authblk}
\usepackage{bbm}
\usepackage{bm}
\usepackage{booktabs}
\usepackage{threeparttable}
\usepackage{graphicx}
\usepackage{amsmath,amssymb,amsfonts}
\usepackage{amsthm}
\usepackage{algorithm}
\usepackage{algorithmic}
\usepackage[ruled,vlined,algo2e]{algorithm2e}
\SetKwInput{KwInput}{Input}
\SetKwInput{KwInit}{Initialize}
\usepackage{color}
\usepackage{xcolor}
\usepackage{appendix}
\usepackage{pgfplots}
\pgfplotsset{compat=1.15}
\usepackage{setspace}
\usepackage{geometry}
\usepackage{mathtools}

\usepackage{tikz}
\usetikzlibrary{arrows.meta, positioning}

\usepackage{natbib}
\usepackage[T1]{fontenc}    %
\usepackage{hyperref}       %
\hypersetup{
    colorlinks = true,
    linkcolor = red,
    anchorcolor = blue,
    citecolor = blue,
    filecolor = blue,
    urlcolor = blue
    }

\newtheorem{assumption}{Assumption}
\newtheorem{corollary}{Corollary}
\newtheorem{lemma}{Lemma}
\newtheorem{definition}{Definition}
\newtheorem{theorem}{Theorem}

\newtheorem{proposition}{Proposition}

\numberwithin{equation}{section}

\title{Minimax-Optimal Average-Reward RL via \texorpdfstring{$\lambda$}{lambda}-Targeted Q-Learning}

\author[1]{Zijun Chen}
\author[2]{Shengbo Wang}
\author[3]{Zaiwei Chen}
\author[4]{Nian Si\thanks{Corresponding author: niansi@ust.hk}}
\affil[1]{Department of Computer Science and Engineering, HKUST}
\affil[2]{Department of Management Science and Engineering, Stanford University}
\affil[3]{Edwardson School of Industrial Engineering, Purdue University}
\affil[4]{Industrial Engineering and Decision Analytics, HKUST}
\date{December 29, 2026}
\begin{document}
    \maketitle
    \thispagestyle{plain}
    \begin{abstract}
        Classical work on reinforcement learning (RL) in average-reward Markov decision processes (AMDPs) has focused primarily on asymptotic convergence and optimizing policy performance. The optimal relative $Q$-function $Q^*$ also plays a central role in policy improvement, yet establishing sharp finite-sample guarantees for $Q$-learning remains challenging. A key obstacle is that the average-reward Bellman operator need not be contractive in the span seminorm, making it difficult to control the propagation of errors across \(Q\)-learning iterations. While introducing discounting restores contraction, it generally introduces approximation bias in \(Q^*\).
In this paper, we address this difficulty through \(\lambda\)-targeting, which iteratively adjusts the rewards of an auxiliary discounted MDP while keeping the discount factor fixed at $1-\lambda$.
Under the unichain assumption, we establish sample complexity upper bounds of $\widetilde{O}(|\cS||\cA|\tavg^4\varepsilon^{-2})$ and $\widetilde{O}(\tavg^4\mu_\wedge^{-1}\varepsilon^{-2}+\tavg\tmix(P_{\pi_b})\mu_{\wedge}^{-1})$ which accommodate both synchronous and asynchronous settings, respectively. $\cS$ and $\cA$ denote the state and action spaces, respectively; $\tavg$ is the averaging time, $\tmix(P_{\pi_b})$ stands for the mixing time of the Markov chain
induced by the behavior policy $\pi_{b}$, and $\mu_{\wedge}$ is the minimum stationary state-action occupancy probability under the behavior policy. Furthermore, by incorporating the variance reduction technique, we propose an algorithm that matches the minimax lower bound of $\widetilde{\Theta}(|\cS||\cA|\tavg^{3}\varepsilon^{-2})$ in estimating $Q^*$.
Finally, we validate our theoretical findings through numerical experiments in an inventory management setting.
    \end{abstract}

{
\section{Introduction}
Many sequential decision-making problems in operations involve stochastic systems that operate continuously, without a finite planning horizon or a natural discounting of future costs and revenues. For example, queueing networks must serve ongoing streams of customers~\citep{dai2022queueing, anselmi2024learning}, inventories must be replenished through repeated demand cycles~\citep{bu2024asymptotic}, and production facilities must coordinate processing and maintenance over extended periods~\citep{darendeliler2023joint}. In these settings, the quality of a policy is naturally measured by its long-run cost or reward per unit time. Average-reward Markov decision processes (AMDPs) provide a framework for policy optimization under this criterion~\citep{Puterman1994MDP}.

This long-run perspective is closely tied to system stability. In many operations applications, well-performing policies are expected to induce a stable regime in which average performance converges to a unique, policy-dependent value that is independent of the initial system state~\citep{bramson2008stability}. Steady-state service levels and operating costs then characterize the policy's long-run performance, allowing meaningful comparisons across systems initialized with different backlogs or inventory levels. Motivated by this operational requirement, we study finite-state AMDPs under the unichain assumption \citep{Puterman1994MDP}, which requires any admissible stationary policy to induce a single recurrent class and hence makes each policy's long-run average reward independent of the initial state.

When transition dynamics are unknown or too complex to specify, reinforcement learning (RL) enables operational policies to be learned from simulation or observed transitions. In particular, model-free RL~\citep{sutton2018reinforcement} can update value estimates directly from sampled transitions, avoiding the construction and storage of a transition model and making it attractive for complex operational systems. Q-learning~\citep{watkins92a}, originally proposed for the discounted setting, is a classic model-free RL algorithm. Its simple update rule makes it easy to implement and adapt, contributing to its widespread use and empirical success~\citep{darendeliler2023joint,oroojlooyjadid2022deep}.

To extend $Q$-learning to the average-reward setting, existing methods can be broadly categorized into two approaches: (1) $Q$-learning based on relative value iteration (RVI) \citep{abounadi2001learning, wan2021averagereward}, and (2) the use of discounted $Q$-learning, with the discount factor chosen close to or successively approaching $1$, as an approximation to the average-reward problem~\citep{wei2020modelfreereinforcementlearninginfinitehorizon, pmlr-v238-jin24b, jiao2026samplecomplexityaveragerewardqlearning}. While both approaches have been studied extensively in the literature, most results concern asymptotic convergence~\citep{abounadi2001learning, wan2021averagereward, wan2024convergenceaveragerewardqlearningweakly, yu2026asynchronous}. Finite-time analyses have emerged only recently~\citep{jiao2026samplecomplexityaveragerewardqlearning, pmlr-v238-jin24b, chen2026achievingvarepsilon2dependenceaveragereward}, but whether $Q$-learning-type methods can achieve minimax-optimal sample complexity remains open.

Compared with the discounted setting, developing sample-efficient $Q$-learning-based methods for the long-run average objective is fundamentally more challenging. Specifically, the Bellman operator is not a contraction mapping under any norm and need not be contractive even in the span seminorm without strong structural assumptions, such as a uniformly positive Doeblin coefficient across all policies~\citep{Puterman1994MDP}. Consequently, methods based on RVI~\citep{wan2021averagereward, wan2024convergenceaveragerewardqlearningweakly} lack the contraction property that plays a central role in finite-time analysis. Approaches that approximate the average-reward problem using discounted $Q$-learning retain contraction at each fixed discount factor $\gamma<1$, but introduce approximation bias. In iterative model-free methods such as $Q$-learning, this bias manifests as a systematic error relative to the average-reward target in each single-sample Bellman update, which propagates through the recursion and can accumulate over successive iterations.
To reduce this approximation bias, one can either fix $\gamma$ close to one or gradually increase it toward one. As $\gamma$ approaches one, the contraction of the discounted Bellman operator weakens and the effective horizon $(1-\gamma)^{-1}$ grows. For a $Q$-learning algorithm that gradually increases $\gamma$, \citet[Theorem~5.2]{pmlr-v238-jin24b} establish a sample complexity of $\widetilde{O}(\varepsilon^{-9})$ for estimating the optimal relative $Q$-function. To achieve an improved convergence rate, we explore how structural properties of an AMDP dictate the difficulty of Q-learning and design algorithms that exploit these structures.

We address this difficulty by developing a \emph{$\lambda$-targeting framework} that corrects the bias introduced by using a discounted problem to approximate the average-reward problem. The algorithm consists of two nested loops, with outer iterates $Q_m$ and inner iterates $\widehat{U}_{m,n}$. At the outer iteration $m$, we hold $Q_m$ fixed and generate $\widehat{U}_{m,n}$ using $Q$-learning to approximate the unique solution $U_m$ of the auxiliary discounted Bellman equation
\begin{equation}\label{eqn:intro_lambda_BE}
U_m(s,a)=\mathbb E_{s'\sim P(\cdot\mid s,a)}
\left[r(s,a,s')+\lambda V_{Q_m}(s')
+(1-\lambda)\max_{a'\in\cA}U_m(s',a')\right],
\end{equation}
where $V_{Q_m}(s):=\max_{a\in\cA}Q_m(s,a)$. This auxiliary problem retains the original transition kernel and uses a discount factor $1-\lambda$, with the additional reward $\lambda V_{Q_m}(s')$ compensating for the continuation value removed by discounting. After $N$ inner iterations, we update the outer iterate by setting $Q_{m+1}=\widehat{U}_{m,N}$ up to an additive constant.

To see why this correction matters, suppose that $Q_m=Q^*$. The unique solution $U_m$ of~\eqref{eqn:intro_lambda_BE} then differs from $Q^*$ only by an additive constant, so solving the auxiliary discounted problem preserves the relative $Q$-function exactly. Thus, the correction removes the discount-approximation bias at the optimum for every fixed $0<\lambda<1$, without requiring an accuracy-dependent limit $\lambda\downarrow0$. In general, however, $Q_m$ may differ from $Q^*$, and the inner loop returns only an approximation $\widehat{U}_{m,N}$ to $U_m$. The outer update therefore involves two sources of error: the reference error inherited from $Q_m$ and the inner-loop approximation error $\widehat{U}_{m,N}-U_m$. We control these errors separately. For $0<\lambda\leq1/(\tavg+1)$, where $\tavg$ measures how quickly time-averaged state distributions approach the stationary distribution (see Section~\ref{subsec:averaging_time_and_mixing_time}), we show that the exact outer update $Q_{m+1}=U_m$ contracts the error in the span seminorm by a universal factor $\kappa<1$. The approximate update $Q_{m+1}=\widehat{U}_{m,N}$ introduces an additional perturbation, which we bound through a finite-time analysis of the inner-loop $Q$-learning algorithm~\citep{li2024qlearning, li2022sample}.

The $\lambda$-targeting framework provides a flexible route from discounted RL to average-reward learning. Any discounted RL procedure that provides the required Q-function estimation guarantee for~\eqref{eqn:intro_lambda_BE} can serve as the inner solver.
We instantiate this framework with ordinary Q-learning and show that it accommodates both synchronous sampling and asynchronous updates along a single trajectory. Replacing the inner solver with variance-reduced Q-learning further improves the synchronous sample complexity to the minimax-optimal rate. To our knowledge, this yields the first model-free Q-learning-based algorithm attaining minimax optimality for estimating the optimal relative Q-function under synchronous sampling, as we elaborate in the following discussion.

\subsection{Our Contributions}
We consider finite state and action spaces $\cS$ and $\cA$ under the unichain assumption. Our objective is to obtain an estimate $\widehat{Q}$ satisfying $\mathrm{sp}(\widehat Q-Q^*)\leq\varepsilon$ with high probability, where $\mathrm{sp}(\cdot)$ is the span seminorm defined as $\mathrm{sp}(x):=\max_{i} x_i - \min_{i} x_i$. The upper bounds below are stated for $0<\varepsilon\leq1$ and rewards in $[0,1]$, and $\widetilde O$ suppresses logarithmic factors. Our contributions are as follows:
\begin{enumerate}
\item \textbf{A modular framework for average-reward algorithm design and analysis (Section~\ref{sec:methodology}).} We introduce the $\lambda$-targeted Bellman operator and show that $Q^*$ is a fixed point of its solution map $\cB_\lambda$ modulo additive constants for every $0<\lambda<1$. When $\lambda\leq1/(\tavg+1)$, this map contracts the span seminorm by a universal factor. The resulting iteration removes the reference error geometrically while avoiding a persistent discount-approximation bias. This yields a general convergence guarantee for inexact discounted solvers: logarithmically many outer iterations suffice, with each inner problem solved to accuracy proportional to $\varepsilon$. The framework separates the average-reward convergence argument from the design and analysis of the discounted solver. In particular, variance reduction can improve sample efficiency, and asynchronous updates can accommodate trajectory data, while retaining the same outer argument. New discounted Q-estimation guarantees can therefore carry over after verifying their assumptions for the auxiliary rewards.

\item \textbf{Sample-efficient synchronous and asynchronous Q-learning (Section~\ref{sec:targeted_q_learning}).} Using ordinary discounted Q-learning as the inner solver gives simple $\lambda$-targeted algorithms with high-probability guarantees for their last iterates. Under synchronous sampling, Algorithm~\ref{alg:sync_stab_q_learning} uses
\[
\widetilde O\bracket{\frac{|\cS||\cA|\tavg^4}{\varepsilon^2}}
\]
samples. Under asynchronous sampling from an irreducible, aperiodic behavior chain, Algorithm~\ref{alg:async_stab_q_learning} uses
\[
\widetilde O\bracket{\frac{\tavg^4}{\mu_\wedge\varepsilon^2}+\frac{\tavg\tmix(P_{\pi_b})}{\mu_\wedge}},
\]
where $\mu_\wedge>0$ is the minimum stationary state-action occupancy under the behavior policy $\pi_b$, and $\tmix(P_{\pi_b})$ is its mixing time. The second term accounts for mixing of the behavior chain. These guarantees combine the optimal $\varepsilon^{-2}$ dependence with polynomial dependence on the structural parameters, without imposing a contraction assumption on the average-reward Bellman operator.

\item \textbf{An optimal sample-complexity upper bound through variance reduction (Section~\ref{sec:targeted_v_r_q_learning}).} Replacing the ordinary discounted solver by variance-reduced Q-learning yields Algorithm~\ref{alg:sync_v_r_q_learning}, with synchronous sample complexity
\[
\widetilde O\bracket{\frac{|\cS||\cA|\tavg^3}{\varepsilon^2}}.
\]
This removes one factor of $\tavg$ while preserving the $\lambda$-targeting construction. Together with the lower bound below, it gives, to our knowledge, the first model-free Q-learning method attaining the minimax rate for relative Q-function estimation under synchronous sampling, up to logarithmic factors. The improvement also illustrates the framework's methodological value: a stronger discounted solver directly produces a stronger average-reward algorithm.

\item \textbf{A matching lower bound for relative Q-function estimation (Section~\ref{sec:minimax_lower_bound}).} We establish a worst-case sample-complexity lower bound of
\[
\Omega\bracket{\frac{|\cS||\cA|\tau^3}{\varepsilon^2}}
\]
for fixed confidence and sufficiently small $\varepsilon$ over unichain MDPs with a prescribed averaging-time bound $\tau$. The lower bound applies to every estimator based on a fixed, nonadaptive generative sampling design, including model-based estimators. It matches the variance-reduced upper bound in the state and action cardinalities, averaging time, and accuracy, establishing minimax optimality in this sampling model. In particular, the cubic dependence on averaging time is intrinsic to estimating the relative Q-function in this model.
\end{enumerate}

}

\subsection{Related Work}
This section reviews finite-sample guarantees for average-reward Q-learning and related model-free RL algorithms, with a particular focus on works closely related to ours.

\paragraph{Asymptotic Convergence of Average-Reward Q-learning.} Leveraging stochastic approximation (SA) and ordinary differential equation (ODE) techniques, \citet{borkar2000ode} and~\citet{abounadi2001learning} established almost sure convergence of average-reward Q-learning under unichain-type conditions. Subsequent extensions~\citep{wan2021averagereward, wan2024convergenceaveragerewardqlearningweakly, yu2026asynchronous, yu2026averagerewardreinforcementlearningsemimarkov} covered broader classes such as weakly communicating MDPs and semi-MDPs. These results are asymptotic and do not yield finite-time last-iterate guarantees.

\paragraph{Finite-Sample Guarantees for Average-Reward Q-learning.} A number of recent works study finite-sample guarantees for average-reward Q-learning and its variants. This research has proceeded primarily along two paths. The first line of work studies finite-sample guarantees for average-reward Q-learning by imposing explicit contraction assumptions. \citet{NEURIPS2021_096ffc29} establish a finite-time convergence rate $\widetilde{O}(|\cS||\cA|J^3(1-\beta)^{-5}\varepsilon^{-2})$ under a $J$-step $\beta$-contraction assumption for synchronous Q-learning. In the asynchronous setting,~\citet{chen2025nonasymptotic} derives the rate $\widetilde{O}(|\cS|^3|\cA|^3\mu_{\wedge}^{-2}(1-\beta)^{-5}\varepsilon^{-2})$ under a $1$-step $\beta$-contraction assumption.

The second line of work relaxes these assumptions, since contraction assumptions are often difficult to verify in practice. However, these works are often suboptimal in $\varepsilon$. \citet{pmlr-v238-jin24b} use a discounted approximation technique to approximate the average-reward problem and achieve a rate of $\widetilde{O}(|\cS||\cA|B\varepsilon^{-9})$, where $B$ is an MDP-dependent constant. \citet{bravo2024stochastic} establish finite-sample bounds on the expected Bellman residual of RVI Q-learning in the sup norm of order $\widetilde{O}(\varepsilon^{-6})$. For weakly communicating MDPs, \citet{kar2026minimaxconvergenceratessynchronous} establish a sample complexity bound of $\widetilde{O}(\varepsilon^{-6})$ for obtaining an $\varepsilon$-optimal greedy policy via RVI Q-learning. Recently, \citet{jiao2026samplecomplexityaveragerewardqlearning} show that an average-reward Q-learning algorithm achieves a sample complexity of $\widetilde{O}(|\cS||\cA|\mathrm{sp}(h^*)^{3}\varepsilon^{-3})$ in estimating $g^*$ via discounted approximation, where $h^*$ is the optimal relative value function. \citet{chen2026achievingvarepsilon2dependenceaveragereward}, on the other hand, establish that the lazy Q-learning algorithm achieves a sample complexity of $\widetilde{O}(|\cS||\cA|2^{6K}\varepsilon^{-2})$, where $K$ is the reachability parameter.

In conclusion, recent work either relies on strong contraction assumptions, is suboptimal in terms of $\varepsilon$, or exhibits exponential dependence on structural parameters. We summarize the state-of-the-art sample complexity results for average-reward Q-learning in the literature, together with a comparison to our work, in Table~\ref{tab:summary_rate}.

Beyond Q-learning and its variants, other value-based methods such as UCB-REF, SAVIA, SAVIC, and SHARP have been proposed and analyzed in~\citet{zhang2023sharpermodelfreereinforcementlearning},~\citet{lee2025nearoptimalsamplecomplexitymdps, lee2026learningpolicysingletrajectory}, and~\citet{zurek2026optimalmodelfreelearningaveragereward}, respectively. In contrast to Q-learning, where each update requires only one additional sample, these methods can require $\Omega(\varepsilon^{-1})$ samples per state-action pair in a single update.

\paragraph{Stochastic Approximation.}
Q-learning-type algorithms in RL can be viewed as SA schemes \citep{robbins1951stochastic} for solving the Bellman equation. The asymptotic convergence of SA algorithms has been extensively studied in the classical literature. See, for example, \citet{borkar2008stochastic,kushner2003stochastic,borkar2000ode,borkar1998asynchronous} and~\citet{abounadi2002stochastic}. More recent research has focused on establishing finite-sample guarantees for SA. See \citet{chen2024lyapunov,srikant2019finite,mou2024optimal,chandak2022concentration,huo2024collusionmemorynonlinearitystochastic,wainwright2019variancereducedqlearningminimaxoptimal} and the references therein. However, existing finite-sample analyses of SA either do not apply to average-reward Q-learning due to the lack of contraction \citep{chen2024lyapunov,chandak2022concentration} or yield suboptimal rates when relying solely on the nonexpansiveness of the Bellman operator \citep{bravo2024stochastic}.

\begin{table*}[t]
\centering
\caption{Summary of state-of-the-art results on average-reward Q-learning for obtaining $\varepsilon$-optimal Q-functions.}
\label{tab:summary_rate}
\begin{threeparttable}

\begin{tabular}{llll}
        \toprule
        Setting & Assumption & Sample Complexity & Reference \\
        \midrule
        \multirow{5}{*}{\rotatebox{90}{\footnotesize Synchronous}} &$J$-step $\beta$-contraction &$\widetilde{O}(|\cS||\cA|J^3(1-\beta)^{-5}\varepsilon^{-2})$& \citet{NEURIPS2021_096ffc29} \\
        & Uniformly ergodic & $\widetilde{O}(|\cS||\cA|B\varepsilon^{-9})$ & \citet{pmlr-v238-jin24b}\\
        & Reachability & $\widetilde{O}(|\cS||\cA|2^{6K}\varepsilon^{-2})$ & \citet{chen2026achievingvarepsilon2dependenceaveragereward} \\
        & Unichain & $\widetilde{O}(|\cS||\cA|\tavg^4\varepsilon^{-2})$ & \textbf{This work (Theorem~\ref{thm:sync_stablized_q_learning})} \\
        & Unichain & $\widetilde{\Theta}(|\cS||\cA|\tavg^{3}\varepsilon^{-2})$ & \textbf{This work (Theorem~\ref{thm:v_r_stablized_q_learning})} \\
         \midrule
        \multirow{4}{*}{\rotatebox{90}{\footnotesize Asynchronous}}&$\beta$-contraction & $\widetilde{O}(|\cS|^{3}|\cA|^{3}\mu_{\wedge}^{-2}(1-\beta)^{-5}\varepsilon^{-2})$ & \citet{chen2025nonasymptotic} \\
        & Reachability & $\widetilde{O}(|\cS|^3|\cA|^{3}2^{8K}\mu_{\wedge}^{-2}\varepsilon^{-2})$ & \citet{chen2026achievingvarepsilon2dependenceaveragereward} \\
        & Unichain & $\widetilde{O}(\tavg^4 \mu_{\wedge}^{-1}\varepsilon^{-2}+\tavg\tmix(P_{\pi_b})\mu_\wedge^{-1})$ & \textbf{This work (Theorem~\ref{thm:async_stablized_q_learning})}\\
        & Unichain & $\widetilde{O}(\tavg^{3}\mu_{\wedge}^{-1}\varepsilon^{-2}+\tavg\tmix(P_{\pi_b})\mu_\wedge^{-1})$ & \textbf{This work (Theorem~\ref{thm:async_v_r_stablized_q_learning})} \\
        \midrule
        - & Minimax Lower Bound &  $\widetilde{\Omega}(|\cS||\cA|\tavg^3\varepsilon^{-2})$ & \textbf{This work (Theorem~\ref{thm:lower_bound})}\\
        \bottomrule
\end{tabular}

\begin{tablenotes}[flushleft]
\footnotesize
\item \emph{Notes.}
Here, $\widetilde{O}(\cdot)$ hides logarithmic factors.
The quantities $|\cS|$ and $|\cA|$ denote the cardinalities of the state and action spaces, respectively. $B$ is an MDP-dependent constant, $K$ is the reachability parameter, $\tavg$ is the averaging time with $\tavg \leq O(K)$, $\tmix(P_{\pi_b})$ is the mixing time of the behavior policy $\pi_b$, and $\mu_\wedge:=\min_{(s,a):\,\rho_{\pi_b}(s)\pi_b(a\mid s)>0}\rho_{\pi_b}(s)\pi_b(a\mid s)$. Sample complexity refers to the total number of samples required to achieve either $\mathrm{sp}(\widehat{Q} - Q^*)\leq \varepsilon$ with high probability or $\mathbb{E}[\mathrm{sp}(\widehat{Q} - Q^*)^2]\leq \varepsilon^2$, where $\widehat{Q}$ is the estimate returned by Q-learning. Both asynchronous bounds in this work require Assumptions~\ref{ass:unichain} and~\ref{ass:behavior_policy}.
\end{tablenotes}
\end{threeparttable}
\end{table*}%

\section{Preliminaries}
\label{sec:preliminary}
This section provides background on average-reward RL under the unichain assumption and introduces the definitions of mixing time and averaging time that will be used later in the analysis.

\subsection{Average-Reward Reinforcement Learning}
We consider a finite AMDP represented by the tuple $\cM = (\cS, \cA, P, r)$, where $\cS$ and $\cA$ are the finite state and action spaces, respectively, $P:\cS \times \cA \to \Delta(\cS)$ is the transition kernel that specifies the conditional distribution of the next state given the current state and action, and $r:\cS \times \cA \times \cS \to [0,1]$ is the reward function. Note that assuming that the rewards lie in $[0,1]$ is without loss of generality since we consider finite AMDPs.

An AMDP evolves as follows. At each time $t \geq 0$, given the current state of the environment $s_t \in \cS$, the decision maker selects an action $a_t$ according to a policy $\pi$. The next state $s_{t+1}$ is drawn from $P(\cdot \mid s_t, a_t)$, and the decision maker receives a reward of $r(s_t, a_t, s_{t+1})$ at time $t$. The process then repeats. Although a policy may in general depend on the entire history, it is well known that, in a finite AMDP, it suffices to consider stationary deterministic policies \citep{Puterman1994MDP}. We denote the set of such policies by $\Pi^{\mathrm{SD}}$. For later use, we also denote the set of stationary (stochastic) policies by $\Pi^{\mathrm{S}}$. Each stationary policy $\pi: \cS \to \Delta(\cA)$ specifies a distribution over actions at each state $s \in \cS$. We denote the transition kernel of the Markov chain induced by $\pi$ by $P_\pi(s, s')=\sum_{a\in \cA}\pi(a|s)P(s'|s,a)$.

Given a policy $\pi \in \Pi^{\mathrm{S}}$ and an initial state $s \in \cS$, we define the average reward under $\pi$ starting from $s$ as
\[
g^{\pi}(s) := \lim_{T \to \infty} \frac{1}{T} \mathbb{E}^{\pi}\sqbkcond{\sum_{t=0}^{T-1} r(s_t, a_t, s_{t+1})}{s_0 = s}.
\]
The limit always exists because $\pi$ induces a finite-state Markov chain and the reward function is bounded \citep{Puterman1994MDP}. Moreover, classical dynamic programming theory \citep{Puterman1994MDP} guarantees there exists a stationary deterministic policy $\pi^*$ that is optimal for all initial states, that is,
\[
g^{\pi^*}(s) \geq g^\pi(s), \qquad \forall\, s \in \cS, \quad \forall\, \pi \in \Pi^{\mathrm{SD}}.
\]
We denote the optimal average reward by $g^* := g^{\pi^*}$.

In model-free RL \citep{sutton2018reinforcement}, both the transition kernel and the reward function are \textit{unknown}, and the goal is to learn an optimal policy from observational data. In many operational settings, such as admission control in queueing systems \citep{weber2024reinforcement}, inventory management \citep{vanwijk2019optimal}, and equipment maintenance \citep{feinberg2013strong}, the controlled system exhibits an intrinsic stability property whereby the long-run average reward under any fixed stationary policy is independent of the initial state. Motivated by this observation, we study average-reward RL under the following unichain assumption.
\begin{assumption}
    \label{ass:unichain}
    For every policy $\pi \in \Pi^{\mathrm{SD}}$, the induced Markov chain has a single recurrent class.
\end{assumption}

Under Assumption~\ref{ass:unichain}, it is well known that the average reward $g^\pi(s)$ is independent of the initial state $s$ for every stationary policy $\pi$ \citep{Puterman1994MDP}. In particular, the optimal average reward $g^*(s)$ is constant across states. Therefore, with a slight abuse of notation, we use $g^\pi$ and $g^*$ to denote the scalar average rewards under policy $\pi$ and an optimal policy $\pi^*$, respectively.

To find an optimal policy, the key tool is the Bellman optimality equation \citep{bellman1966dynamic}. To prepare for the introduction of Q-learning, we will state the equation in terms of the Q-function, also called the state-action relative value function.
Specifically, we define the Bellman operator $\cT:\R^{|\cS||\cA|}\to \R^{|\cS||\cA|}$ by
\begin{equation}
    \label{equ:bellman_operator}
    \cT(Q)(s,a) := \E_{s'\sim P(\cdot \mid s,a)}\sqbk{r(s,a,s') + \max_{a'\in \cA}Q(s',a')},\quad \forall (s,a)\in \cS\times \cA,
\end{equation}
and define an optimal Q-function $Q^*$ as any function such that $(g^*,Q^*)$ satisfies the Bellman optimality equation
\begin{equation}
    \label{equ:bellman_equation}
    g^* \mathbf{1} + Q^* = \cT(Q^*),
\end{equation}
where $\mathbf{1}$ denotes the vector of all ones. Note that this equation does not uniquely determine $Q^*$. Indeed, for any constant $c\in\R$, we have $\cT(Q^* + c\mathbf{1}) = \cT(Q^*) + c\mathbf{1} = g^*\mathbf{1} + (Q^* + c\mathbf{1})$, implying that $Q^* + c\mathbf{1}$ is also a solution to~\eqref{equ:bellman_equation}. Under Assumption~\ref{ass:unichain}, $Q^*$ is unique up to a constant shift~\citep{Puterman1994MDP}. Fortunately, such a constant shift is irrelevant for identifying an optimal policy, as any policy that acts greedily with respect to $Q^*$ is optimal, and the set of greedy actions is invariant under constant shifts. Thus, we can achieve the goal of average-reward RL by learning $Q^*$ with sufficient accuracy up to a constant shift. This observation motivates classical algorithms such as RVI Q-learning~\citep{abounadi2001learning}.

\subsection{Averaging Time and Mixing Time}
\label{subsec:averaging_time_and_mixing_time}

To quantify the statistical complexity of RL in AMDPs, it is insufficient to rely solely on the boundedness of rewards and the unichain assumption. Indeed, even when the rewards are uniformly bounded and Assumption~\ref{ass:unichain} holds, the span of the optimal Q-function $Q^*$ can be arbitrarily large as the reward function and transition kernel vary. For example, a family of two-state unichain AMDPs in~\citet[Figure~1 and Theorem~27]{zurek2025spanagnosticoptimalsamplecomplexity} has rewards in $[0,1]$ and satisfies $\mathrm{sp}(Q^*)\geq T/2$ for any $T\geq 1$. Establishing meaningful minimax guarantees for estimating $Q^*$ therefore requires additional structural restrictions on the class of AMDPs under consideration.

Existing work has considered various structural parameters, including the diameter $D$, the span of the optimal bias function $h^*$, and the uniform mixing time~\citep{NIPS2008_e4a6222c,zurek2025the,wang2024optimalsamplecomplexityaverage,pmlr-v238-jin24b,zurek2026optimalmodelfreelearningaveragereward}. Although closely related, these parameters capture different aspects of the underlying dynamics.

A common approach is to impose a uniform bound on the mixing times of the Markov chains induced by stationary policies. Specifically, given a transition kernel $K\in [0,1]^{|\cS|\times |\cS|}$ with a unique stationary distribution $\rho$, the mixing time is defined as
\begin{equation}
    \label{equ:mixing_time}
    \tmix(K) := \inf\set{T\geq 1: \max_{s\in \cS}\TV{K^T(s, \cdot), \rho(\cdot)} \leq \frac{1}{4}},
\end{equation}
where $\TV{\mu,\nu}:= \frac{1}{2}\sum_{x\in \cS}|\mu(x) - \nu(x)|$ denotes the total variation distance between two probability measures $\mu$ and $\nu$. The mixing time $\tmix(K)$ characterizes the time scale at which the marginal distribution of a Markov chain with transition kernel $K$ converges geometrically to its stationary distribution, uniformly over all initial states. However, such convergence is stronger than what is needed for the long-run average reward to be independent of the initial state. Indeed, under Assumption~\ref{ass:unichain}, a stationary policy $\pi$ may induce a periodic Markov chain with infinite mixing time, yet its time-averaged transition probabilities still converge to the unique stationary distribution from every initial state. Motivated by this observation, we introduce the \emph{averaging time}, which captures a weaker notion of stability and is finite for every finite unichain MDP.

For a transition kernel $K$, the averaging time is defined as
\begin{equation}
    \label{equ:averaging_time}
    \tavg(K):= \inf\set{T\geq 1: \max_{s\in \cS}\TV{\frac{1}{T}\sum_{t=0}^{T-1} K^t(s, \cdot), \rho(\cdot)}\leq \frac{1}{4}}.
\end{equation}
The following lemma shows that, under Assumption~\ref{ass:unichain}, the averaging time $\tavg(P_\pi)$ is uniformly bounded over all stationary policies. Moreover, the mixing time upper bounds the averaging time up to a constant factor, whereas the converse does not hold in general.

\begin{lemma}
    \label{lem:bound_tave_by_tmix}
    Under Assumption~\ref{ass:unichain}, we have $\tavg(P_\pi) \leq 8\tmix(P_\pi)$ for all $\pi \in \Pi^{\mathrm{S}}$. Moreover, $\tavg := \sup_{\pi\in\Pi^{\mathrm{S}}}\tavg(P_\pi)<\infty$.
\end{lemma}

The proof of Lemma~\ref{lem:bound_tave_by_tmix} is provided in Appendix~\ref{app:subsec:proof_of_corollary_bound_tave_by_tmix}. This lemma shows that the averaging time is a more flexible measure of stability than the mixing time, as it remains finite even for periodic chains.

\section{The \texorpdfstring{$\lambda$}{lambda}-Targeting Method and Algorithm Framework}
\label{sec:methodology}

A key challenge in establishing finite-sample guarantees for average-reward Q-learning is that the Bellman operator $\cT$ is generally not a contraction in the span seminorm. To address this challenge, we develop a $\lambda$-targeting method that reduces the estimation of $Q^*$ to a sequence of discounted RL problems.

At each iteration, we use the current Q-function $Q$ as a reference to construct an auxiliary discounted MDP with discount factor $1-\lambda$ and one-step reward
$r(s,a,s')+\lambda V_Q(s')$, where
$V_Q(s'):=\max_{a'\in\cA}Q(s',a')$.
We then solve this auxiliary discounted MDP to obtain its optimal Q-function, denoted by $\cB_\lambda(Q)$, which becomes the next iterate.

The key property of this construction is that when the reference is the optimal Q-function $Q^\ast$ of the original average-reward MDP, solving the auxiliary MDP recovers the same relative Q-function:
\[
    \cB_\lambda(Q^\ast)
    = Q^\ast+\frac{g^\ast}{\lambda}\mathbf{1}.
\]
Thus, discounting does not introduce approximation bias at the desired solution. Moreover, for a suitable choice of $\lambda$, $\cB_\lambda$ contracts the span distance between any two Q-functions by a universal factor strictly less than one (Section~\ref{subsec:stablized_value_iteration}, Proposition~\ref{prop:operator_b_contraction}). Consequently, repeatedly applying $B_\lambda$  yields iterates that converge geometrically to $Q^*$  in the span seminorm.

\subsection{\texorpdfstring{$\lambda$}{lambda}-Targeted Bellman Operator}
\label{subsec:stablized_value_iteration}
We begin by introducing the $\lambda$-targeted Bellman operator.
\begin{definition}
    Given a reference Q-function $Q\in\mathbb{R}^{|\mathcal{S}||\mathcal{A}|}$ and $\lambda\in(0,1)$, the $\lambda$-targeted Bellman operator $\cT_{\lambda,Q}:\mathbb{R}^{|\cS||\cA|}\to\mathbb{R}^{|\cS||\cA|}$ is defined as
\begin{equation}
    \label{equ:stablized_bellman_operator}
    \cT_{\lambda,Q}(U)(s,a) := \mathbb{E}_{s'\sim P(\cdot\mid s,a)}\sqbk{r(s,a,s') + \lambda V_Q(s') + (1-\lambda)V_U(s')},
\end{equation}
where $V_Q(s):=\max_{a\in\cA}Q(s,a)$ for all $s\in\mathcal{S}$.
\end{definition}

The operator $\cT_{\lambda,Q}$ can be viewed as the Bellman operator of a discounted MDP with the same transition kernel as the original AMDP, discount factor $1-\lambda$, and reward function
\begin{equation}
    \label{equ:modified_reward}
    r_Q(s,a,s') := r(s,a,s') + \lambda V_Q(s'),
\end{equation}
which we refer to as the $\lambda$-targeted reward. Therefore, for any fixed $Q$ and $\lambda$, the operator $\cT_{\lambda,Q}$ is a $(1-\lambda)$-contraction in the $\ell_\infty$-norm and thus has a unique fixed point, denoted by $U_Q$~\citep{banach1922operations}.

We next define the \textit{$\lambda$-targeted fixed-point operator} $\cB_\lambda:\R^{|\cS||\cA|}\to\R^{|\cS||\cA|}$, which maps a reference Q-function $Q$ to the unique fixed point of $\cT_{\lambda,Q}$, that is,
\begin{equation}
    \label{equ:stablized_fixed_point_operator}
    \cB_\lambda(Q) := U_Q, \quad \text{where} \quad \cT_{\lambda,Q}(U_Q) = U_Q.
\end{equation}

The following proposition establishes the contraction property of $\cB_\lambda$, which is central to the development of the $\lambda$-targeting method.
\begin{proposition}
    \label{prop:operator_b_contraction}
    Under Assumption~\ref{ass:unichain}, for any $0<\lambda\leq\frac{1}{\tavg+1}$, we have
    \begin{align*}
        \spnorm{\cB_\lambda(Q_1)-\cB_\lambda(Q_2)}
        \leq \kappa\spnorm{Q_1-Q_2}, \quad \forall \,Q_1,Q_2\in\R^{|\cS||\cA|},
    \end{align*}
    where $\kappa:=1-\tfrac{1}{2e}$. Moreover, $(g^*,Q^*)$ satisfies $\cB_\lambda(Q^*) = Q^*+\frac{g^*}{\lambda}\mathbf{1}$.
\end{proposition}

Proposition~\ref{prop:operator_b_contraction} establishes two important properties of $\cB_\lambda$. First, the contraction factor $\kappa<1$ is a constant independent of the MDP-specific parameters $|\cS|$, $|\cA|$, and $\tavg$. Second, since $\spnorm{\cB_\lambda(Q^*)-Q^*}=0$, the contraction property implies that $Q^*$ is the unique fixed point of $\cB_\lambda$ up to a constant shift~\citep{chen2026nonasymptotic}. Together, these properties immediately yield a geometrically convergent planning algorithm. Specifically, starting from an arbitrary Q-function $Q_0$, the fixed-point iteration $Q_{n+1}=\cB_\lambda(Q_n)$ satisfies $\spnorm{Q_n-Q^*}\leq\kappa^n\spnorm{Q_0-Q^*}$. Our $\lambda$-targeted Q-learning algorithm extends this planning algorithm to the model-free RL setting, as we describe in the next subsection. Before proceeding, given the central role of Proposition~\ref{prop:operator_b_contraction}, we present its proof.

\begin{proof}[Proof of Proposition~\ref{prop:operator_b_contraction}]
The main challenge in proving Proposition~\ref{prop:operator_b_contraction} is to establish the contraction property of $\cB_\lambda$ in the span seminorm. A direct comparison of the fixed-point equations for two different reference Q-functions yields only nonexpansiveness. To establish contraction, we express the difference between the two fixed points in terms of a weighted average of policy-induced transition kernels. We then leverage the averaging property of unichain Markov chains to obtain a universal contraction factor $\kappa$ for a suitable choice of $\lambda$.

Since $\cB_\lambda(Q)$ is the unique fixed point of $\cT_{\lambda,Q}$, we have $\cB_\lambda(Q) = \overline{r} + \lambda P V_Q + (1-\lambda) P V_{\cB_\lambda(Q)}$,
where $\overline{r}(s,a) := \sum_{s'\in\cS} P(s'\mid s,a)r(s,a,s')$ for all $(s,a)\in\cS\times\cA$. Therefore,
\begin{align}\label{equ:fixed_point_in_b_operator}
    \cB_\lambda(Q_1)-\cB_\lambda(Q_2)
    &= \lambda P(V_{Q_1}-V_{Q_2}) + (1-\lambda)P(V_{\cB_\lambda(Q_1)}-V_{\cB_\lambda(Q_2)}),\quad \forall \,Q_1,Q_2\in\R^{|\cS||\cA|}.
\end{align}
We next derive an explicit expression for $\cB_\lambda(Q_1)-\cB_\lambda(Q_2)$.

Note that, by the definition of $V_Q$, for any $s\in\cS$, we have
\begin{align*}
    \min_{a\in\cA}(Q_1-Q_2)(s,a) \leq (V_{Q_1}-V_{Q_2})(s) \leq \max_{a\in\cA}(Q_1-Q_2)(s,a).
\end{align*}
Therefore, there exists a probability distribution $\pi_{Q_1,Q_2}(\cdot\mid s)\in\Delta(\cA)$ such that
\begin{align*}
    V_{Q_1}(s)-V_{Q_2}(s) = \sum_{a\in\cA}\pi_{Q_1,Q_2}(a\mid s)(Q_1-Q_2)(s,a).
\end{align*}
Since this holds for all $s\in\cS$, we have $V_{Q_1}-V_{Q_2}=\Pi_{Q_1,Q_2}(Q_1-Q_2)$, where the policy matrix $\Pi_{Q_1,Q_2}\in\R^{|\cS|\times|\cS||\cA|}$ is defined by $\Pi_{Q_1,Q_2}(s,(s',a)) := \mathbf{1}\{s=s'\}\pi_{Q_1,Q_2}(a\mid s)$ for all $s,s'\in\cS$ and $a\in\cA$.
Similarly, we have $V_{\cB_\lambda(Q_1)}-V_{\cB_\lambda(Q_2)}=\Pi_{\cB_\lambda(Q_1),\cB_\lambda(Q_2)}(\cB_\lambda(Q_1)-\cB_\lambda(Q_2))$ for some $\pi_{\cB_\lambda(Q_1),\cB_\lambda(Q_2)}\in\Pi^{\mathrm{S}}$. Using the above two expressions together with~\eqref{equ:fixed_point_in_b_operator}, we obtain
\begin{equation}
    \label{equ:delta_difference}
    \cB_\lambda(Q_1)-\cB_\lambda(Q_2)
    = \lambda P\Pi_{Q_1,Q_2}(Q_1-Q_2)
    + (1-\lambda)P\Pi_{\cB_\lambda(Q_1),\cB_\lambda(Q_2)}(\cB_\lambda(Q_1)-\cB_\lambda(Q_2)).
\end{equation}
Rearranging~\eqref{equ:delta_difference} and using the Neumann series expansion for $(I-(1-\lambda)P\Pi_{\cB_\lambda(Q_1),\cB_\lambda(Q_2)})^{-1}$ \citep{conway2019course}, we obtain
\begin{equation}
    \label{equ:delta_b_operator}
    \cB_\lambda(Q_1)-\cB_\lambda(Q_2)
    = P\underbrace{\sqbk{\lambda\sum_{k=0}^{\infty}(1-\lambda)^k
    (\Pi_{\cB_\lambda(Q_1),\cB_\lambda(Q_2)}P)^k}}_{:=P_{\pi_{\cB_\lambda}}^{\mathrm{weighted}}}
    \Pi_{Q_1,Q_2}(Q_1-Q_2).
\end{equation}
With the representation in~\eqref{equ:delta_b_operator}, we next leverage the averaging property of unichain Markov chains to establish contraction in the span seminorm for a suitable choice of $\lambda$ in terms of $\tavg$.

Taking the span seminorm on both sides of~\eqref{equ:delta_b_operator} and using the nonexpansiveness of $P$ in the span seminorm, we obtain
\begin{align}\label{eq:prop1:final}
    \spnorm{\cB_\lambda(Q_1)-\cB_\lambda(Q_2)}
    \leq \spnorm{P_{\pi_{\cB_\lambda}}^{\mathrm{weighted}}\Pi_{Q_1,Q_2}(Q_1-Q_2)}.
\end{align}
We next establish the span contraction of $P_{\pi_{\cB_\lambda}}^{\mathrm{weighted}}$ using the following lemma, which provides a general contraction bound in the span seminorm for a geometrically weighted average of the powers of a stochastic kernel in terms of its averaging time. See Appendix~\ref{app:subsec:proof_of_lemma_resolvent_contraction} for the proof.

\begin{lemma}
    \label{lem:resolvent_contraction}
    Let $K$ be a stochastic kernel with $\tavg(K)<\infty$. For any $\lambda\in(0,1)$ and $V\in\R^{\cS}$, we have
    \begin{align*}
        \spnorm{\lambda\sum_{t=0}^\infty (1-\lambda)^t K^t V}
        \leq \bracket{1-\frac{1}{2}\cdot\frac{\tavg(K)\lambda(1-\lambda)^{\tavg(K)-1}}{1-(1-\lambda)^{\tavg(K)}}}\spnorm{V}.
    \end{align*}
\end{lemma}

Since $\Pi_{\cB_{\lambda}(Q_1), \cB_{\lambda}(Q_2)}P$ induces a unichain with an averaging time bounded by $\tavg$ (cf. Lemma \ref{lem:bound_tave_by_tmix}), we have $T:=\tavg(\Pi_{\cB_{\lambda}(Q_1), \cB_{\lambda}(Q_2)} P)\leq \tavg$. Therefore, applying Lemma~\ref{lem:resolvent_contraction} with $K=\Pi_{\cB_\lambda(Q_1),\cB_\lambda(Q_2)}P$ and letting $T=\tavg(K)$, we have, for any $V\in\R^{\cS}$,
\begin{align*}
    \spnorm{P_{\pi_{\cB_\lambda}}^{\mathrm{weighted}}V}
    &\leq \bracket{1-\frac{1}{2}\cdot\frac{T\lambda(1-\lambda)^{T-1}}{1-(1-\lambda)^T}}\spnorm{V} \\
    &\leq \bracket{1-\frac{1}{2}(1-\lambda)^T}\spnorm{V} \\
    &\leq \bracket{1-\frac{1}{2}\bracket{1+\frac{1}{T}}^{-T}}\spnorm{V} \\
    &\leq \bracket{1-\frac{1}{2e}}\spnorm{V},
\end{align*}
where the second inequality follows from Bernoulli's inequality, which gives $1-(1-\lambda)^T\leq T\lambda$, the third inequality follows from $\lambda\leq 1/(\tavg+1)\leq 1/(T+1)$, and the last inequality follows from $1+x\leq e^x$.
Finally, combining the previous inequality with~\eqref{eq:prop1:final}, we obtain
\begin{align*}
    \spnorm{\cB_\lambda(Q_1)-\cB_\lambda(Q_2)}
    &\leq \left(1-\frac{1}{2e}\right)\spnorm{\Pi_{Q_1,Q_2}(Q_1-Q_2)}
    \leq \kappa\spnorm{Q_1-Q_2},
\end{align*}
where the last inequality follows from $\kappa=1-1/(2e)$ and the nonexpansiveness of $\Pi_{Q_1,Q_2}$ in the span seminorm.

Since $V_{Q+c\mathbf{1}}=V_Q+c\mathbf{1}$ for any $c\in\R$ and $P\mathbf{1}=\mathbf{1}$, we have
\begin{align*}
    \cT_{\lambda,Q^*}\bracket{Q^*+\frac{g^*}{\lambda}\mathbf{1}}
    &= \overline{r}+\lambda PV_{Q^*}+(1-\lambda)PV_{Q^*+\frac{g^*}{\lambda}\mathbf{1}} \\
    &= \overline{r}+PV_{Q^*}+\frac{(1-\lambda)g^*}{\lambda}\mathbf{1} \\
    &= Q^*+g^*\mathbf{1}+\frac{(1-\lambda)g^*}{\lambda}\mathbf{1} \\
    &= Q^*+\frac{g^*}{\lambda}\mathbf{1},
\end{align*}
where the third equality follows from the Bellman equation~\eqref{equ:bellman_equation}. Therefore, $Q^*+\frac{g^*}{\lambda}\mathbf{1}$ is the unique fixed point of $\cT_{\lambda,Q^*}$. Hence, by the definition of $\cB_\lambda$, we have $\cB_\lambda(Q^*) = Q^* + \frac{g^*}{\lambda}\mathbf{1}$.
\end{proof}

\subsection{\texorpdfstring{$\lambda$}{lambda}-Targeted Meta Framework}
\label{subsec:meta_lambda_targeted_algorithmic_framework}

In the model-free RL setting, where $\cB_\lambda(Q_n)$ can only be estimated from data, we consider an inexact version of the fixed-point iteration $Q_{n+1}=\cB_\lambda(Q_n)$. Specifically, since evaluating $\cB_\lambda(Q_n)$ amounts to solving a discounted MDP with discount factor $1-\lambda$ and reward function $r_{Q_n}$, we can leverage existing discounted RL algorithms to approximate $\cB_\lambda(Q_n)$ at each iteration. This observation gives rise to our $\lambda$-targeted meta-algorithm.

To present the algorithmic framework in full generality, suppose we have access to an oracle $\mathsf{QOracle}(Q,\lambda)$ that, given a reference Q-function $Q\in\mathbb{R}^{|\mathcal{S}||\mathcal{A}|}$ and $\lambda\in(0,1)$, returns an estimate of $\cB_\lambda(Q)$. The resulting $\lambda$-targeted meta-algorithm and its convergence bound are presented below.

\begin{algorithm2e}[h]
\caption{$\lambda$-Targeted Meta-Algorithm}
\label{alg:stablized_value_iteration}
\DontPrintSemicolon

\textbf{Input:} $\lambda$,
fixed-point oracle $\mathsf{QOracle}$,
number of iterations $M$,
initial $Q$ value $\widehat{Q}_{0}$\;

\For{$m=0,\cdots,M-1$}{
    \begin{equation}
        \label{equ:oracle_assign}
        \widehat{Q}_{m+1}
        = \mathsf{QOracle}(\widehat{Q}_{m}, \lambda)
    \end{equation}
}

\Return{$\widehat{Q}_{M}$}\;
\end{algorithm2e}

\begin{theorem}
    \label{thm:stablized_value_iteration}
    Suppose that the conditions of Proposition~\ref{prop:operator_b_contraction} hold and that the estimation oracle satisfies $\linftynorm{\mathsf{QOracle}(Q,\lambda)-\cB_\lambda(Q)}
        \leq \varepsilon$ for all $Q\in\R^{|\cS||\cA|}$.
    Then the output $\widehat{Q}_M$ of Algorithm~\ref{alg:stablized_value_iteration} satisfies
    \begin{align*}
        \spnorm{\widehat{Q}_M-Q^*}
        \leq \frac{2\varepsilon}{1-\kappa}+\kappa^M\spnorm{\widehat{Q}_0-Q^*}.
    \end{align*}
\end{theorem}

Theorem~\ref{thm:stablized_value_iteration} states that the initial error decays geometrically with $M$, while the cumulative effect of the oracle errors is bounded by $\tfrac{2\varepsilon}{1-\kappa}=4e\varepsilon$. In particular, initializing $\widehat{Q}_0=\mathbf{0}$ and using $\spnorm{Q^*}\leq\tavg$ by Lemma~\ref{lem:bias_span_under_unichain}, we see that Algorithm~\ref{alg:stablized_value_iteration} requires only $O(\log\tfrac{\tavg}{\varepsilon})$ iterations to achieve $\spnorm{\widehat{Q}_M-Q^*}\leq O(\varepsilon)$.

To implement the oracle $\mathsf{QOracle}(Q,\lambda)$, recall that for a given reference Q-function $Q$, $\cB_\lambda(Q)$ is the optimal Q-function of a discounted MDP with discount factor $1-\lambda$ and reward function $r_Q$. Therefore, any discounted Q-learning algorithm can serve as the oracle in Algorithm~\ref{alg:stablized_value_iteration}, giving practitioners the flexibility to choose an algorithm that best suits their application. From a theoretical perspective, our framework allows us to translate existing sample complexity guarantees for discounted RL algorithms~\citep{gheshlaghi2013minimax,li2024qlearning,li2022sample,wainwright2019variancereducedqlearningminimaxoptimal} into those for average-reward RL at the cost of only an additional logarithmic factor in $\tavg/\varepsilon$. In particular, through the analysis of variance-reduced Q-learning in Section~\ref{sec:targeted_v_r_q_learning} and the minimax lower bound in Section~\ref{sec:minimax_lower_bound}, we show that our framework can preserve minimax optimality when extending discounted RL algorithms to the average-reward setting.

\section{\texorpdfstring{$\lambda$}{lambda}-Targeted Q-Learning}
\label{sec:targeted_q_learning}

We now apply the framework developed in Sections~\ref{subsec:stablized_value_iteration} and~\ref{subsec:meta_lambda_targeted_algorithmic_framework} to develop $\lambda$-targeted Q-learning. Specifically, at each outer iteration $m$, we use discounted Q-learning to approximate $\cB_\lambda(\widehat{Q}_m)$, the optimal Q-function of a discounted MDP with the same transition kernel as the original AMDP, discount factor $1-\lambda$, and $\lambda$-targeted reward function $r_{\widehat{Q}_m}$ defined in~\eqref{equ:modified_reward}.

Importantly, this approach requires no modification to the discounted Q-learning algorithm itself. We simply update the reward function at each outer iteration. In Sections~\ref{subsec:synchronous_stablized_q_learning} and~\ref{subsec:asynchronous_stablized_q_learning}, we use synchronous and asynchronous discounted Q-learning as oracle subroutines, respectively, and establish the corresponding sample complexity guarantees.

\subsection{Synchronous \texorpdfstring{$\lambda$}{lambda}-Targeted Q-Learning}
\label{subsec:synchronous_stablized_q_learning}

In the synchronous setting, we assume that the RL agent has access to a generative model that allows it to independently sample a next state and observe the corresponding reward for every state-action pair at each iteration.

Synchronous $\lambda$-targeted Q-learning maintains two estimators, $\widehat{Q}_m$ and $\widehat{Q}_{m,n}$, where $\widehat{Q}_m$ serves as the reference Q-function at the $m$-th outer iteration and $\widehat{Q}_{m,n}$ estimates $\cB_\lambda(\widehat{Q}_m)$ at the $n$-th inner iteration. To describe the inner-loop update, let $\widehat{\cT}_{m,n}$ denote the one-sample empirical $\lambda$-targeted Bellman operator. Specifically, for each $(s,a)\in\cS\times\cA$, independently draw a fresh sample $s'\sim P(\cdot\mid s,a)$, observe $r(s,a,s')$, and set
\begin{equation}
    \label{equ:empirical_bellman_estimator}
    \widehat{\cT}_{m,n}(Q)(s,a)
    := r(s,a,s')+\lambda V_{\widehat{Q}_m}(s')
    +(1-\lambda)V_Q(s').
\end{equation}
Thus, constructing each empirical operator $\widehat{\cT}_{m,n}$ requires $|\cS||\cA|$ transition samples from the generative model. Moreover, conditional on $\widehat{Q}_m$, $\widehat{\cT}_{m,n}$ is an unbiased estimator of $\cT_{\lambda,\widehat{Q}_m}$, that is, $\mathbb{E}[\widehat{\cT}_{m,n}(Q)\mid\widehat{Q}_m]
    = \cT_{\lambda,\widehat{Q}_m}(Q)$ for all $Q\in\R^{|\cS||\cA|}$.
With this notation, we present synchronous $\lambda$-targeted Q-learning in Algorithm~\ref{alg:sync_stab_q_learning}.

\begin{algorithm2e}[ht]
\caption{Synchronous $\lambda$-Targeted Q-Learning}
\label{alg:sync_stab_q_learning}
\DontPrintSemicolon

\textbf{Input:} $\lambda$, step size $\alpha$,
number of inner iterations $N$,
number of outer iterations $M$,
initial value $\widehat{Q}_{0}=\mathbf{0}$\;

\For{$m=0,\cdots,M-1$}{
    Set $\widehat{Q}_{m,0} = \widehat{Q}_{m}$\;

    \For{$n=1,\cdots,N$}{
            Sample $\widehat{\cT}_{m,n}$ and update $\widehat{Q}_{m,n}$ via
            \begin{equation}
                \label{equ:sync_inner_q_update}
                \widehat{Q}_{m,n}
                    = (1-\alpha)\widehat{Q}_{m,n-1}
                    + \alpha\widehat{\cT}_{m,n}
                    (\widehat{Q}_{m,n-1}).
            \end{equation}
    }

    Update $\widehat{Q}_{m+1}$
    \begin{equation}
        \label{equ:sync_outer_q_update}
        \widehat{Q}_{m+1}
        = \widehat{Q}_{m,N}
        - \min_{(s,a)\in\cS\times\cA}
        \widehat{Q}_{m,N}(s,a)\mathbf{1}.
    \end{equation}
}
\Return{$\widehat{Q}_{M}$}\;
\end{algorithm2e}

Algorithm~\ref{alg:sync_stab_q_learning} consists of two loops. At each outer iteration $m$, the inner loop approximates $\cB_\lambda(\widehat{Q}_m)$, the unique fixed point of $\cT_{\lambda,\widehat{Q}_m}$, using a constant step size $\alpha\in(0,1]$ for simplicity. The outer loop then recenters the resulting Q-function by a constant shift to maintain numerical stability and uses it as the next reference Q-function $\widehat{Q}_{m+1}$.

We next present the finite-time analysis of Algorithm~\ref{alg:sync_stab_q_learning} in Theorem~\ref{thm:sync_stablized_q_learning}, whose proof is deferred to Section~\ref{app:sec:proofs_of_targeted_q_learning}.

\begin{theorem}
    \label{thm:sync_stablized_q_learning}
    Suppose Assumption~\ref{ass:unichain} holds and let $\lambda\in (0,\tfrac{1}{\tavg+1}]$. There exist universal constants $c_{sn},c_{sm}>0$ such that, for any error probability $\delta\in(0,1)$ and accuracy level $\varepsilon\in(0,\lambda^{-1}]$, running Algorithm~\ref{alg:sync_stab_q_learning} with
    \begin{align*}
        \alpha = \frac{\log^3 N}{\lambda N}, \quad
        N \geq \left\lceil\frac{c_{sn}(1+\varepsilon)\log^4 N}{\lambda^4\varepsilon^2}\log\frac{|\cS||\cA|NM}{\delta}\right\rceil, \quad
        M \geq \left\lceil c_{sm}\log\frac{\tavg}{\varepsilon}\right\rceil
    \end{align*}
    yields $\spnorm{\widehat{Q}_M-Q^*}\leq\varepsilon$ with probability at least $1-\delta$.
\end{theorem}

We clarify some implications of Theorem~\ref{thm:sync_stablized_q_learning}.

\paragraph{Sample complexity.}

Choosing $\lambda = 1/(\tavg+1)$, $M=\widetilde{O}(1)$, and $N = \widetilde{O}(\tavg^4/\varepsilon^2)$ in Theorem~\ref{thm:sync_stablized_q_learning} yields a sample complexity upper bound of
\[
|\cS||\cA|MN = \widetilde{O}\bracket{\frac{|\cS||\cA|\tavg^4}{\varepsilon^2}}
\]
for obtaining an $\varepsilon$-accurate estimate of $Q^*$ in the span seminorm with high probability. Here, the factor $|\cS||\cA|$ accounts for the independent samples drawn for all state-action pairs in each synchronous update.

\paragraph{Prior-knowledge-free extension.} To achieve the above sample complexity, we need to apply Theorem~\ref{thm:sync_stablized_q_learning} with $\lambda = \Theta(1/\tavg)$, which requires prior knowledge of $\tavg$. For sufficiently small target accuracy $\varepsilon$, we can remove this dependence by letting $\lambda$ vanish slowly with $\varepsilon$, leading to the following result.

\begin{corollary}
    \label{cor:sync_stablized_q_learning_prior_knowledge_free}
    Suppose Assumption~\ref{ass:unichain} holds. There exist universal constants $c_{snp},c_{smp}>0$ such that, for any $\zeta>0$, error probability $\delta\in(0,1)$, and accuracy level $\varepsilon\in(0,(\tavg+1)^{-4/\zeta})$, running Algorithm~\ref{alg:sync_stab_q_learning} with $\lambda=\varepsilon^{\zeta/4}$ and
    \begin{align*}
        \alpha = \frac{\log^3 N}{\varepsilon^{\zeta/4}N}, \quad
        N \geq \left\lceil\frac{c_{snp}\log^4 N}{\varepsilon^{2+\zeta}}\log\frac{|\cS||\cA|NM}{\delta}\right\rceil, \quad
        M \geq \left\lceil c_{smp}\bracket{1+\frac{\zeta}{4}}\log\frac{1}{\varepsilon}\right\rceil
    \end{align*}
    yields $\spnorm{\widehat{Q}_M-Q^*}\leq\varepsilon$ with probability at least $1-\delta$.
\end{corollary}

Indeed, the choice $\lambda=\varepsilon^{\zeta/4}$ is independent of $\tavg$ and satisfies $\lambda\leq 1/(\tavg+1)$ whenever $\varepsilon<(\tavg+1)^{-4/\zeta}$. Substituting this choice of $\lambda$ into Theorem~\ref{thm:sync_stablized_q_learning} yields the stated iteration requirements. We defer the proof of Corollary~\ref{cor:sync_stablized_q_learning_prior_knowledge_free} to Appendix~\ref{app:subsec:prior_knowledge_free}.

\subsection{Asynchronous \texorpdfstring{$\lambda$}{lambda}-Targeted Q-Learning}
\label{subsec:asynchronous_stablized_q_learning}
We next consider the asynchronous setting, where samples are collected along a single Markovian trajectory. We apply the $\lambda$-targeted framework to develop asynchronous $\lambda$-targeted Q-learning and establish its sample complexity guarantees.

Consider a single trajectory generated by a stationary behavior policy $\pi_b:\cS\ra\Delta(\cA)$. To facilitate the description of the algorithm, we reindex the trajectory of state-action pairs as $\mathfrak{T}=\set{(s_{m,n},a_{m,n})}_{m,n}$, with $n=0,\ds,N$ and $m=0,\ds,M-1$, where
\begin{align*}
    a_{m,n}\sim\pi_b(\cdot\mid s_{m,n}),\quad
    s_{m,n+1}\sim P(\cdot\mid s_{m,n},a_{m,n}),\quad
    s_{m,0}\sim P(\cdot\mid s_{m-1,N},a_{m-1,N}).
\end{align*}
This reindexing simply partitions the trajectory into $M$ consecutive blocks, one for each outer iteration. Importantly, $\mathfrak{T}$ remains a single sample path of a time-homogeneous Markov chain, with no restarts between outer iterations.

As in the synchronous setting, asynchronous $\lambda$-targeted Q-learning  maintains two estimators, $\widehat{Q}_m$ and $\widehat{Q}_{m,n}$, where $\widehat{Q}_m$ serves as the reference Q-function at the $m$-th outer iteration and $\widehat{Q}_{m,n}$ estimates $\cB_\lambda(\widehat{Q}_m)$ at the $n$-th inner iteration. The key difference is that only the entry corresponding to the visited state-action pair is updated at each inner iteration. The complete algorithm is summarized in Algorithm~\ref{alg:async_stab_q_learning}.

\begin{algorithm2e}[ht]
\caption{Asynchronous $\lambda$-Targeted Q-Learning}
\label{alg:async_stab_q_learning}
\DontPrintSemicolon

\textbf{Input:} $\lambda$,
learning rate $\alpha$,
number of inner iterations $N$,
number of outer iterations $M$,
initial state $s_{0,0}=s_{0}$,
behavior policy $\pi_b$,
initial value $\widehat{Q}_{0}=\mathbf{0}$\;

\For{$m=0,\cdots,M-1$}{
    Set $\widehat{Q}_{m,0}=\widehat{Q}_{m}$\;

    \For{$n=1,\cdots,N$}{
        Draw action
        $a_{m,n-1}\sim\pi_b(\cdot| s_{m,n-1})$,
        sample
        $s_{m,n}\sim P(\cdot| s_{m,n-1},a_{m,n-1})$,
        compute the one-step Bellman target
        \begin{align*}
    Y_{m,n} := r(s_{m,n-1},a_{m,n-1},s_{m,n})
    + \lambda V_{\widehat{Q}_m}(s_{m,n})
    + (1-\lambda)V_{\widehat{Q}_{m,n-1}}(s_{m,n}),
\end{align*}
        and update $\widehat{Q}_{m,n}$ via
        \begin{align}
            \label{equ:async_inner_q_update}
            \widehat{Q}_{m,n}(s,a)&= \widehat{Q}_{m,n-1}(s,a)\quad\forall (s,a)\neq (s_{m,n-1},a_{m,n-1}), \\
            \widehat{Q}_{m,n}(s_{m,n-1}, a_{m, n-1})
            &= (1-\alpha)\widehat{Q}_{m,n-1}(s_{m,n-1}, a_{m, n-1})
            + \alpha Y_{m,n}.
        \end{align}
    }

    Update $\widehat{Q}_{m+1}$ and $s_{m+1,0}$ according to
    \begin{gather*}
        \widehat{Q}_{m+1}
        = \widehat{Q}_{m,N}
        - \min_{(s,a)\in\cS\times\cA}
        \widehat{Q}_{m,N}(s,a)\mathbf{1},\\
        s_{m+1,0}\sim P(\cdot| s_{m,N},a_{m,N}),
        \qquad\text{where}\qquad
        a_{m,N}\sim\pi_b(\cdot| s_{m,N}).
    \end{gather*}
}
\Return{$\widehat{Q}_{M}$}\;
\end{algorithm2e}

Since accurate estimation of $Q^*$ in the asynchronous setting requires sufficiently many visits to each state-action pair, we choose a behavior policy satisfying $\pi_b(a\mid s)>0$ for all $(s,a)\in\cS\times\cA$ and impose the following additional assumption, which is standard in the literature~\citep{li2024qlearning,chen2025nonasymptotic,srikant2019finite}.

\begin{assumption}
    \label{ass:behavior_policy}
    The Markov chain $\mathfrak{T}$ induced by the behavior policy $\pi_{b}$ is irreducible and aperiodic on $\cS\times \cA$.
\end{assumption}

Under Assumption~\ref{ass:behavior_policy}, let $\rho_{\pi_b}$ denote the stationary distribution of the Markov chain induced by $\pi_b$ on $\cS$, and let $\mu_{\wedge}:=\min_{(s,a)\in\cS\times\cA}\rho_{\pi_b}(s)\pi_b(a\mid s)$ denote the minimum state-action occupancy probability under $\pi_b$. We next establish a finite-sample convergence guarantee for asynchronous $\lambda$-targeted Q-learning.

\begin{theorem}
    \label{thm:async_stablized_q_learning}
    Suppose Assumptions~\ref{ass:unichain} and~\ref{ass:behavior_policy} hold and let $\lambda\in (0,\tfrac{1}{\tavg+1}]$. There exist universal constants $c_{an},c_{am}>0$ such that, for any error probability $\delta\in(0,1)$ and accuracy level $\varepsilon\in(0,1]$, running Algorithm~\ref{alg:async_stab_q_learning} with
    \begin{equation}
        \label{equ:async_parameter_selection}
        \alpha = \frac{\log^3 N}{\lambda N\mu_\wedge}, \quad
        N \geq \left\lceil\frac{c_{an}\log^2\frac{|\cS||\cA|NM}{\delta}}{\mu_\wedge}
        \max\set{\frac{\log^3 N}{\lambda^4\varepsilon^2},\frac{\tmix(P_{\pi_b})}{\lambda}}\right\rceil, \quad
        M \geq \left\lceil c_{am}\log\frac{\tavg}{\varepsilon}\right\rceil
    \end{equation}
    yields $\spnorm{\widehat{Q}_M-Q^*}\leq\varepsilon$ with probability at least $1-\delta$.
\end{theorem}

As in the synchronous setting, we can translate Theorem~\ref{thm:async_stablized_q_learning} into a sample complexity guarantee. Specifically, choosing $\lambda=\tfrac{1}{\tavg+1}$ and setting the remaining parameters as in~\eqref{equ:async_parameter_selection}, asynchronous $\lambda$-targeted Q-learning requires
\begin{align*}
    \widetilde{O}\bracket{\frac{\tavg^4}{\mu_\wedge\varepsilon^2}+\frac{\tavg\tmix(P_{\pi_b})}{\mu_\wedge}}
\end{align*}
transition samples to obtain an $\varepsilon$-accurate estimate of $Q^*$ in the span seminorm with high probability. The first term matches the sample complexity bound in the synchronous setting, with $|\cS||\cA|$ replaced by $1/\mu_\wedge$ to account for the nonuniform sampling of state-action pairs. The second term captures the additional burn-in period required for the Markov chain induced by the behavior policy $\pi_b$ to mix sufficiently for the inner-loop SA updates to be effective.

\section{Minimax Optimality through Variance Reduction}
\label{sec:targeted_v_r_q_learning}
In this section, we develop a minimax-optimal variant of $\lambda$-targeted Q-learning by incorporating the variance reduction technique proposed by~\citet{wainwright2019variancereducedqlearningminimaxoptimal}. In Section~\ref{subsec:v_r_sync_q_learning}, we first incorporate Wainwright's variance reduction technique into the $\lambda$-targeting framework, yielding an improved sample complexity upper bound for estimating $Q^*$. Then, in Section~\ref{sec:minimax_lower_bound}, we establish a minimax lower bound that matches our upper bound in its dependence on $\varepsilon$, $|\cS|$, $|\cA|$, and $\tavg$. Together, these results establish the minimax optimality of the proposed $\lambda$-targeted variance-reduced synchronous Q-learning algorithm.

\subsection{\texorpdfstring{$\lambda$}{lambda}-Targeted Variance-Reduced Synchronous Q-Learning}
\label{subsec:v_r_sync_q_learning}

To introduce variance reduction, we need some additional notation. Let $\{\widehat{Q}_m\}_{m\geq 0}$ be a sequence of Q-function estimators. For a given integer $L_n\geq 1$, draw $s_{m,n,\ell}\sim P(\cdot\mid s,a)$ independently across $(s,a,m,n,\ell)$. We define the \textit{averaged empirical Bellman operator} by
\begin{equation}
    \label{equ:sync_averaging_operator}
    \widetilde{\cT}_{m,n}(Q)(s,a) := \frac{1}{L_n}\sum_{\ell=1}^{L_n}\left[r(s,a,s_{m,n,\ell})+\lambda V_{\widehat{Q}_m}(s_{m,n,\ell})+(1-\lambda)V_Q(s_{m,n,\ell})\right].
\end{equation}

\begin{algorithm2e}[ht]
\caption{Variance-Reduced $\lambda$-Targeted Q-Learning}
\label{alg:sync_v_r_q_learning}
\DontPrintSemicolon

\textbf{Input:} $\lambda$, number of outer iterations $M$,
number of epochs $N$,
epoch length $K$,
recentering lengths $\{L_n\}_{n=0}^{N-1}$,
learning rates $\{\alpha_k\}_{k=1}^{K}$,
initial value $\widehat{Q}_{0}=\mathbf{0}$\;

\For{$m=0,\cdots,M-1$}{
    Set $\widehat{Q}_{m,0}=\widehat{Q}_{m}$\;

    \For{$n=0,\cdots,N-1$}{
        Form $\widetilde{\cT}_{m,n}(\widehat{Q}_{m,n})$ according to~\eqref{equ:sync_averaging_operator}, and set $\widehat{Q}_{m,n}^{0} = \widehat{Q}_{m, n}$.\\
    \For{$k=1,\ldots, K$}{
        Sample an independent one-sample empirical Bellman operator $\widehat{\cT}_{m,n}^{k}$ and compute
        \[
        \widehat{Q}_{m,n}^{k} = (1-\alpha_{k})\widehat{Q}_{m,n}^{k-1} + \alpha_{k}\bracket{\widehat{\cT}_{m,n}^{k}(\widehat{Q}_{m,n}^{k-1}) - \widehat{\cT}_{m,n}^{k}(\widehat{Q}_{m,n}) + \widetilde{\cT}_{m, n}(\widehat{Q}_{m,n})}.
        \]
    }
        Set $\widehat{Q}_{m,n+1} = \widehat{Q}_{m,n}^{K}$
    }

    Set
    \[
        \widehat{Q}_{m+1}
        = \widehat{Q}_{m,N}
        - \min_{(s,a)\in\cS\times\cA}
        \widehat{Q}_{m,N}(s,a)\mathbf{1}.
    \]
}
\Return{$\widehat{Q}_{M}$}\;
\end{algorithm2e}

Algorithm~\ref{alg:sync_v_r_q_learning} consists of three nested loops indexed by $m$, $n$, and $k$. At each outer iteration $m$, the algorithm fixes the reference Q-function $\widehat{Q}_m$ and employs the variance-reduced Q-learning algorithm proposed by~\citet{wainwright2019variancereducedqlearningminimaxoptimal} to approximate the fixed point $\cB_\lambda(\widehat{Q}_m)$ of the operator $\cT_{\lambda,\widehat{Q}_m}$. Specifically, each outer iteration consists of $N$ epochs, each with $K$ updates. At the start of epoch $n$, we use $L_n$ fresh samples per state-action pair to estimate the Bellman operator at $\widehat{Q}_{m,n}$. We then perform $K$ updates. Each update uses a fresh next-state sample for each state-action pair and shares that sample between the two evaluations of $\widehat{\cT}_{m,n}^{k}$. After $N$ epochs, the algorithm recenters $\widehat{Q}_{m,N}$ by subtracting its minimum entry to obtain $\widehat{Q}_{m+1}$. After $M$ outer iterations, the resulting $\widehat{Q}_M$ approximates $Q^*$ with the following guarantee.

\begin{theorem}
    \label{thm:v_r_stablized_q_learning}
    Suppose Assumption~\ref{ass:unichain} holds and let $0<\lambda\leq\tfrac{1}{\tavg+1}$. There exist universal constants $c_{vn},c_{vm},c_{vk},c_{vl}>0$ such that, for any error probability $\delta\in(0,1)$ and accuracy level $\varepsilon\in(0,1]$, running Algorithm~\ref{alg:sync_v_r_q_learning} with
    \begin{equation}
        \alpha_k = \frac{1}{1+\lambda k}, \qquad
        K = \left\lceil\frac{c_{vk}}{\lambda^3}\log\frac{|\cS||\cA|NM}{\lambda\delta}\right\rceil, \qquad
        L_n = \left\lceil\frac{c_{vl}4^n}{\lambda^2}\log\frac{|\cS||\cA|NM}{\lambda\delta}\right\rceil
    \end{equation}
    and
    \begin{equation}
        N = \left\lceil\log_2\frac{c_{vn}}{\sqrt{\lambda}\varepsilon}\right\rceil, \qquad
        M = \left\lceil c_{vm}\log\frac{4\tavg}{\varepsilon}\right\rceil
    \end{equation}
    yields $\spnorm{\widehat{Q}_M-Q^*}\leq\varepsilon$ with probability at least $1-\delta$.
\end{theorem}

We now derive the sample complexity of Algorithm~\ref{alg:sync_v_r_q_learning} based on Theorem \ref{thm:v_r_stablized_q_learning}. Each epoch $n$ of an outer iteration uses $|\cS||\cA|(K+L_n)$ samples. Summing over the $N=\widetilde{O}(1)$ epochs and $M=\widetilde{O}(1)$ outer iterations, we obtain a total sample size of $|\cS||\cA|M(NK+\sum_{n=0}^{N-1}L_n)$. Choosing $\lambda=1/(\tavg+1)$ yields a sample complexity of
\begin{align*}
    \widetilde{O}\bracket{\frac{|\cS||\cA|\tavg^3}{\varepsilon^2}}.
\end{align*}
To establish the minimax optimality of Algorithm~\ref{alg:sync_v_r_q_learning} for estimating $Q^*$ in the span seminorm, we next derive a matching minimax lower bound.

\subsection{Minimax Optimality for Estimating \texorpdfstring{$Q^*$}{Q-star}}
\label{sec:minimax_lower_bound}
In this section, we establish a minimax lower bound for estimating the optimal Q-function under a generative model that allows the learning algorithm to specify the allocation of samples across state-action pairs in advance. To state the result, we first introduce some notation and describe the data-generating mechanism available to admissible learning algorithms. We denote by $\frakM_{\rm uni}(\tau)$ the class of unichain MDPs with averaging time at most $\tau$ and rewards bounded between $0$ and $1$, that is, $$\frakM_{\rm uni}(\tau) := \set{\cM=(\cS,\cA,P,r): \text{Assumption~\ref{ass:unichain} holds}, \tavg\leq\tau,\ 0\leq r\leq 1}.$$
For each $\cM\in\frakM_{\rm uni}(\tau)$, let $Q^*(\cM)$ denote its optimal relative Q-function.

We consider a measurable space $(\Omega,\cF)$ that supports a collection of next-state and reward samples $\bigl\{(s'_i(s,a),r_i(s,a,s'_i(s,a))):(s,a)\in\cS\times\cA\bigr\}_{i=1}^n$.
For each MDP $\cM$, let $\mathbb{P}_{\cM}$ be a probability measure on $(\Omega,\cF)$ such that, under $\mathbb{P}_{\cM}$, these random pairs are mutually independent across $(s,a,i)$ and $s'_i(s,a)\sim P_{\cM}(\cdot\mid s,a)$ for all $(s,a)\in\cS\times\cA$ and $i=1,\ldots,n$. For any deterministic sequence of state-action pairs $\{(s_i,a_i)\}_{i=1}^n\in(\cS\times\cA)^n$, define the observed dataset as $\cD_n := \bigl\{(s'_i(s_i,a_i),r_i(s_i,a_i,s'_i(s_i,a_i)))\bigr\}_{i=1}^n$,
and let $\cF_n:=\sigma(\cD_n)$. Given a sample size $n$, a Q-function estimator $\widetilde Q$ is any measurable function of the dataset $\cD_n$. Equivalently, $\widetilde Q(\cD_n):\Omega\to\R^{|\cS||\cA|}$ is an $\cF_n$-measurable random vector.

\begin{theorem}
    \label{thm:lower_bound}
    Suppose $|\cS|\geq 2$. Then there exists a universal constant $c_{\mathrm{lb}}>0$ such that, for any $\tau\geq 16$, $\varepsilon\in(0,\tau/256)$, $\delta\in(0,\frac{1}{8})$, and any deterministic choice of state-action pairs $\{(s_i,a_i)\}_{i=1}^n\in(\cS\times\cA)^n$, if
    \begin{align*}
        n\leq c_{\mathrm{lb}}\frac{|\cS||\cA|\tau^3}{\varepsilon^2}\log\frac{1}{\delta},
    \end{align*}
    then
    \begin{align*}
        \inf_{\widetilde{Q}}
        \sup_{\cM\in\mathfrak{M}_{\mathrm{uni}}(\tau)}
        \mathbb{P}_{\cM}\bracket{
        \spnorm{\widetilde{Q}(\cD_n)-Q^*}>\varepsilon
        }
        \geq\delta,
    \end{align*}
    where $Q^*$ is the optimal relative Q-function of $\cM$ and the infimum is taken over all measurable functions $\widetilde{Q}$ of the dataset $\cD_n$.
\end{theorem}

Theorem~\ref{thm:lower_bound} implies that, for any deterministic allocation of samples fixed in advance, estimating $Q^*$ to within $\varepsilon$ in the span seminorm uniformly over $\frakM_{\rm uni}(\tau)$ requires at least $\widetilde{\Omega}(|\cS||\cA|\tau^3\varepsilon^{-2})$ samples. On the other hand, since $\tavg\leq\tau$ for every $\cM\in\frakM_{\rm uni}(\tau)$, Theorem~\ref{thm:v_r_stablized_q_learning} yields a matching upper bound by choosing $\lambda=1/(\tau+1)$ and $M=\lceil c_{vm}\log(4\tau/\varepsilon)\rceil$. Together, these results establish the minimax optimality of Algorithm~\ref{alg:sync_v_r_q_learning} up to logarithmic factors and characterize the minimax sample complexity as
\begin{align*}
    \widetilde{\Theta}\bracket{\frac{|\cS||\cA|\tau^3}{\varepsilon^2}}.
\end{align*}
In particular, the cubic dependence on the averaging time is minimax optimal. Comparing this lower bound with the upper bounds in Theorems~\ref{thm:sync_stablized_q_learning} and~\ref{thm:async_stablized_q_learning} suggests that $\lambda$-targeted Q-learning without variance reduction may incur an additional factor of $\tavg$ in its worst-case sample complexity.

We next outline the proof of Theorem~\ref{thm:lower_bound} below and defer the details to Appendix~\ref{app:subsec:proof_of_theorem_lower_bound}.

\noindent\textit{Proof Sketch of Theorem \ref{thm:lower_bound}.} We begin by constructing a family of MDP instances.

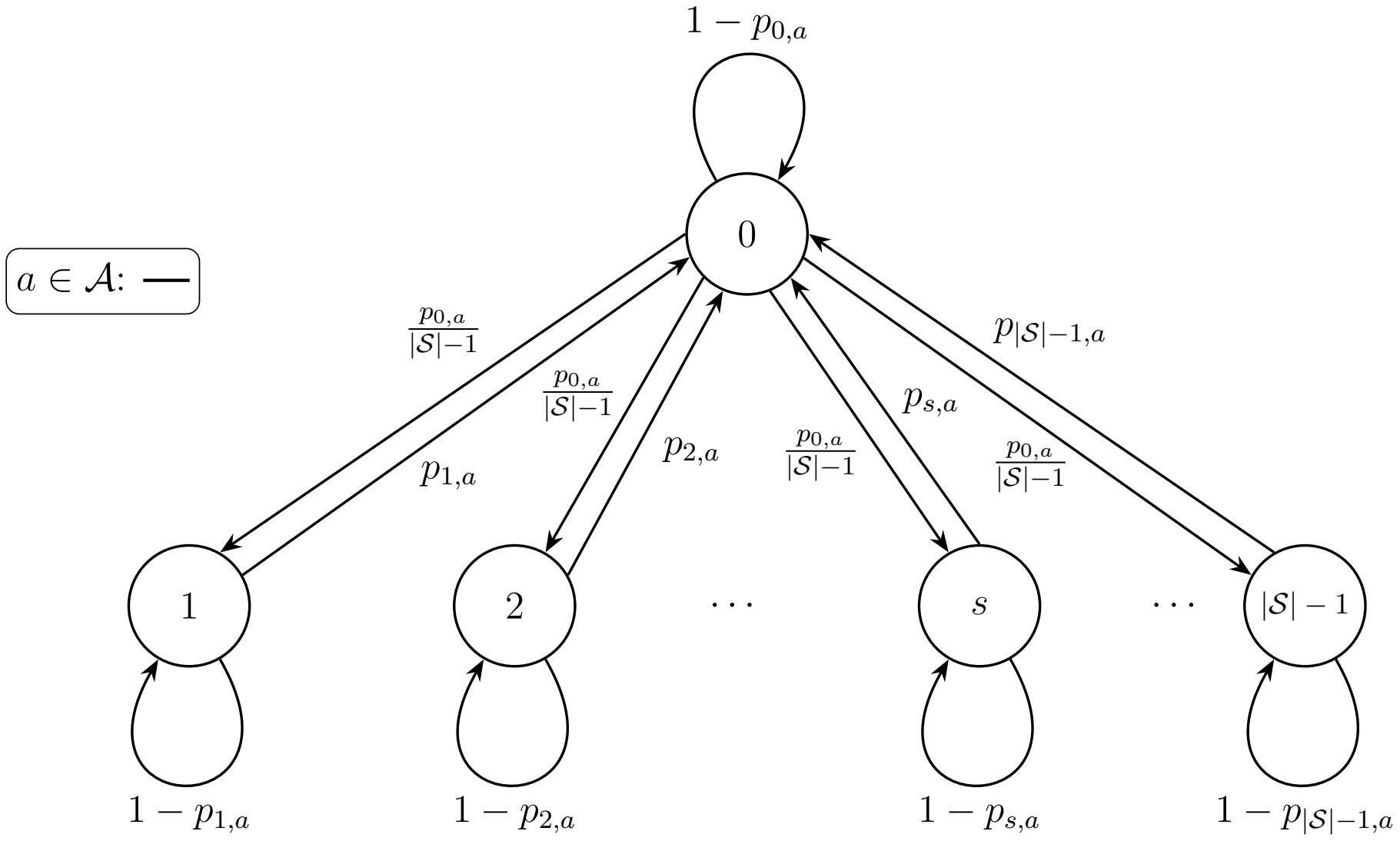
\begin{figure}[ht]
\centering
\scalebox{0.8}
{\begin{tikzpicture}[
    >=Stealth,
    state/.style={
        circle,
        draw=black,
        thick,
        minimum size=13mm,
        inner sep=0pt,
        font=\large
    },
    trans/.style={->, thick},
    prob/.style={font=\large},
    every node/.style={font=\large}
]

\node[state] (s0) at (-1.5,4) {$0$};

\node[state] (s1) at (-7.5,0) {$1$};
\node[state] (s2) at (-4.0,0) {$2$};
\node (dotsL) at (-1.625,0) {$\cdots$};
\node[state] (sz) at (1.0,0) {$s$};
\node (dotsR) at (3.125,0) {$\cdots$};
\node[state] (sk) at (4.5,0) {{\small $|\mathcal S|-1$}};

\draw[trans]
(s0) to[loop above,
    out=120,
    in=60,
    looseness=8
]
node[prob, pos=0.5] {$1-p_{0,a}$} (s0);

\draw[trans]
(s0.180) --
node[prob, pos=0.4, yshift=3mm, xshift=-6mm] {$\frac{p_{0,a}}{|\mathcal S|-1}$} (s1.60);

\draw[trans]
(s1.30) --
node[prob, pos=0.4, yshift=-3mm, xshift=3mm] {$p_{1,a}$} (s0.202.5);

\draw[trans]
(s0.225) --
node[prob, pos=0.5, yshift=2mm, xshift=-5mm] {$\frac{p_{0,a}}{|\mathcal S|-1}$}
(s2.60);

\draw[trans]
(s2.30) --
node[prob, pos=0.5, yshift=-2mm, xshift=5mm] {$p_{2,a}$} (s0.247.5);

\draw[trans]
(s0.292.5) --
node[prob, pos=0.7, yshift=2mm, xshift=-8mm] {$\frac{p_{0,a}}{|\mathcal S|-1}$}
(sz.120);

\draw[trans]
(sz.90) --
node[prob, pos=0.6, yshift=-2mm, xshift=7mm] {$p_{s,a}$} (s0.315);

\draw[trans]
(s0.337.5) --
node[prob, pos=0.6, yshift=-2mm, xshift=-4.5mm] {$\frac{p_{0,a}}{|\mathcal S|-1}$} (sk.150);

\draw[trans]
(sk.120) --
node[prob, pos=0.6, yshift=3mm, xshift=6mm] {$p_{|\mathcal S|-1,a}$} (s0.0);

\draw[trans]
(s1) edge[out=300,
    in=240,
    looseness=8]
node[prob, below] {$1-p_{1,a}$} (s1);

\draw[trans]
(s2) edge[out=300,
    in=240,
    looseness=8]
node[prob, below] {$1-p_{2,a}$} (s2);

\draw[trans]
(sz) edge[out=300,
    in=240,
    looseness=8]
node[prob, below] {$1-p_{s,a}$} (sz);

\draw[trans]
(sk) edge[out=300,
    in=240,
    looseness=8]
node[prob, below] {$1-p_{|\cS|-1,a}$} (sk);
\node[draw, rounded corners, inner sep=3pt, anchor=east, xshift=1.5cm, yshift=1.5cm] at (current bounding box.west) {
            \begin{tabular}{@{}r@{}l@{}}
                \textcolor{black}{$a \in \cA$: \rule[0.5ex]{0.5cm}{1pt}} &
            \end{tabular}
        };
\end{tikzpicture}
}
\caption{Transition diagram for the family of hard MDP instances in Definition~\ref{defn:hard_mdp_instance}.}
    \label{fig:hard_mdp_instance}
\end{figure}

\begin{definition}
    \label{defn:hard_mdp_instance}
    Consider a hard MDP instance $\cM\in\frakM_{\rm uni}(\tau)$ with finite state and action spaces $\cS$ and $\cA$ of cardinalities $|\cS|$ and $|\cA|$, respectively. Without loss of generality, we write $\cS=\set{0,1,\ldots,|\cS|-1}$ and $\cA=\set{0,1,\ldots,|\cA|-1}$. The transition kernel and reward function are defined as follows. For all $s\in\set{1,\ldots,|\cS|-1}$ and $a\in\cA$, we have
\begin{align}
    P(0\mid 0,a) &= 1-p_{0,a}, \quad &P(s\mid 0,a) &= \frac{p_{0,a}}{|\cS|-1}, \\
    P(0\mid s,a) &= p_{s,a}, \quad &P(s\mid s,a) &= 1-p_{s,a}, \\
    r(0,a) &= 0, \quad &r(s,a) &= 1,
\end{align}
where all unspecified transition probabilities are zero, $r(s,a,s')=r(s,a)$ for all $s'\in\cS$, and the parameters $\{p_{s,a}\}\in(0,1/2]^{|\cS||\cA|}$ are chosen such that $\tavg\leq\tau$. The transition diagram of this MDP instance is shown in Figure~\ref{fig:hard_mdp_instance}.
\end{definition}

Consider state $0$ as the root node and states $\{1,\ldots,|\cS|-1\}$ as leaf nodes. Since every leaf communicates with state $0$ and every state has a positive self-loop probability, the Markov chain induced by any stationary policy $\pi$ is irreducible and aperiodic. Thus, $\cM$ is a unichain MDP satisfying Assumption~\ref{ass:unichain}. Moreover, since $r(s,\cdot,\cdot)=1$ for all $s\in\cS\setminus\{0\}$, an optimal policy $\pi^*$ satisfies $\pi^*(s)\in\arg\min_{a\in\cA}p_{s,a}$ for all $s\in\cS\setminus\{0\}$.

To establish the lower bound, we reduce the problem of estimating $Q^*$ to a hypothesis testing problem. Specifically, we construct a baseline MDP instance $\cM_0$ and a family of alternative MDP instances $\{\cM_z:z\in(\cS\setminus\{0\})\times\cA\}$ from the family in Definition~\ref{defn:hard_mdp_instance}. In the baseline instance $\cM_0$, we set $p_{0,a}=p$ for all $a\in\cA$ and $p_{s,a}=q$ for all $(s,a)\in(\cS\setminus\{0\})\times\cA$. Each alternative instance $\cM_z$ differs from $\cM_0$ only in the transition probabilities at a single state-action pair $z=(s,a)$, where we set $p_z=p$ instead of $q$.

The key observation is that, with a suitable choice of $p$ and $q$, any sufficiently accurate estimator of $Q^*$ can be used to distinguish $\cM_0$ from each alternative instance $\cM_z$. However, using Le Cam's two-point method, we show that, for any deterministic allocation fixed in advance, there exists an alternative instance $\cM_z$ such that distinguishing $\cM_0$ from $\cM_z$ with both error probabilities below $\delta\in(0,1/8)$ requires $\widetilde{\Omega}(|\cS||\cA|\tavg^3/\varepsilon^2)$ samples, where $\tavg=\Theta(\tau)$ for the constructed instances. This establishes the desired lower bound on the sample complexity of estimating $Q^*$.

\section{Numerical Experiments}
\label{sec:numerical_experiment}

In this section, we conduct two numerical experiments to evaluate our methods and validate our theoretical results. In Section~\ref{subsec:inventory_control_problem}, we consider an inventory control problem with lost sales, a classical problem in operations research. In Section~\ref{subsec:lower_bound_verification}, we empirically verify the minimax-optimal dependence of the sample complexity of variance-reduced $\lambda$-targeted Q-learning on $\tavg$ using the hard MDP instances constructed in Definition~\ref{defn:hard_mdp_instance}.

\subsection{Inventory Control Problems}
\label{subsec:inventory_control_problem}
We investigate the dependence of the estimation error $\varepsilon$ on the sample size $n$ and evaluate our approach on a modified discrete-time inventory management problem with lost sales. In each period, the agent chooses an order quantity to maximize the long-term average profit.

Let $I$ denote the maximum inventory level, and $O$ the maximum order quantity per period. The state space is $\cS = \{0, 1, \ldots, I\}$ and the action space is $\cA = \{0, 1, \ldots, O\}$, where $s_t\in \cS$ and $a_t\in \cA$ denote the inventory level and order quantity, respectively, at the beginning of period $t$. The demands $\{D_t\}$ are i.i.d. random variables with a fixed distribution $p_{D}\in \Delta(\mathcal{D})$. Storage capacity limits the effective order to $q(s_t, a_t) = \min \{a_t, I - s_t\}$. The state transition follows the inventory dynamics $s_{t+1}=\max\{s_{t}+q(s_t, a_t) - D_{t}, 0\}$. Sales and lost demand are given by $x_t = \min\{s_{t}+q(s_t, a_t), D_{t}\}$ and $\ell_t = \max\{D_{t} - s_{t}-q(s_t, a_t), 0\}$, respectively.

The MDP dynamics proceed as follows. The same demand draw $D_t$ determines both $s_{t+1}$ and the operating profit $R_t$, which serves as the reward and is given by
\[
R_t = px_t- bq(s_t, a_t) - hs_{t+1} - c\ell_t,
\]
where $p$ is the unit sales price, $b$ is the
unit purchase cost, $h$ is the holding cost,
and $c$ is the penalty per unit of lost
demand. The reward can be random
even when the state, action, and next
state are fixed.

For our experiments, we set the parameters as follows: $I=10$, $O=5$, $\cD = \{0, 1,2,3,4, 10\}$, and $(p,b,h,c)=(3, 2, 0.2, 3)$. We use the nominal demand distribution $p_{D} = (0.1, 0.2, 0.3, 0.3, 0.09, 0.01)$ supported on $\cD$. We select $\lambda=0.2$ in our setting, and $\alpha = O(\frac{\log^3 N}{\lambda N})$ for the step size. For each data point, we average over 10 independent runs and report the average span error for $\lambda$-targeted synchronous Q-learning (Algorithm~\ref{alg:sync_stab_q_learning}, $\lambda$-sync) and variance-reduced $\lambda$-targeted Q-learning (Algorithm~\ref{alg:sync_v_r_q_learning}, $\lambda$-VR). We also compare the performance of our algorithms with the baselines \textit{RVI Q-learning}~\citep{wan2024convergenceaveragerewardqlearningweakly}, \textit{Stochastic Shortest Path Q-learning (SSP)}~\citep{abounadi2001learning}, and \textit{Feasible Q-learning}~\citep{pmlr-v238-jin24b}. We report span errors in the original profit units.

\begin{figure}[htbp]
    \centering
    \begin{subfigure}[t]{0.48\textwidth}
        \centering
        \includegraphics[width=\linewidth]{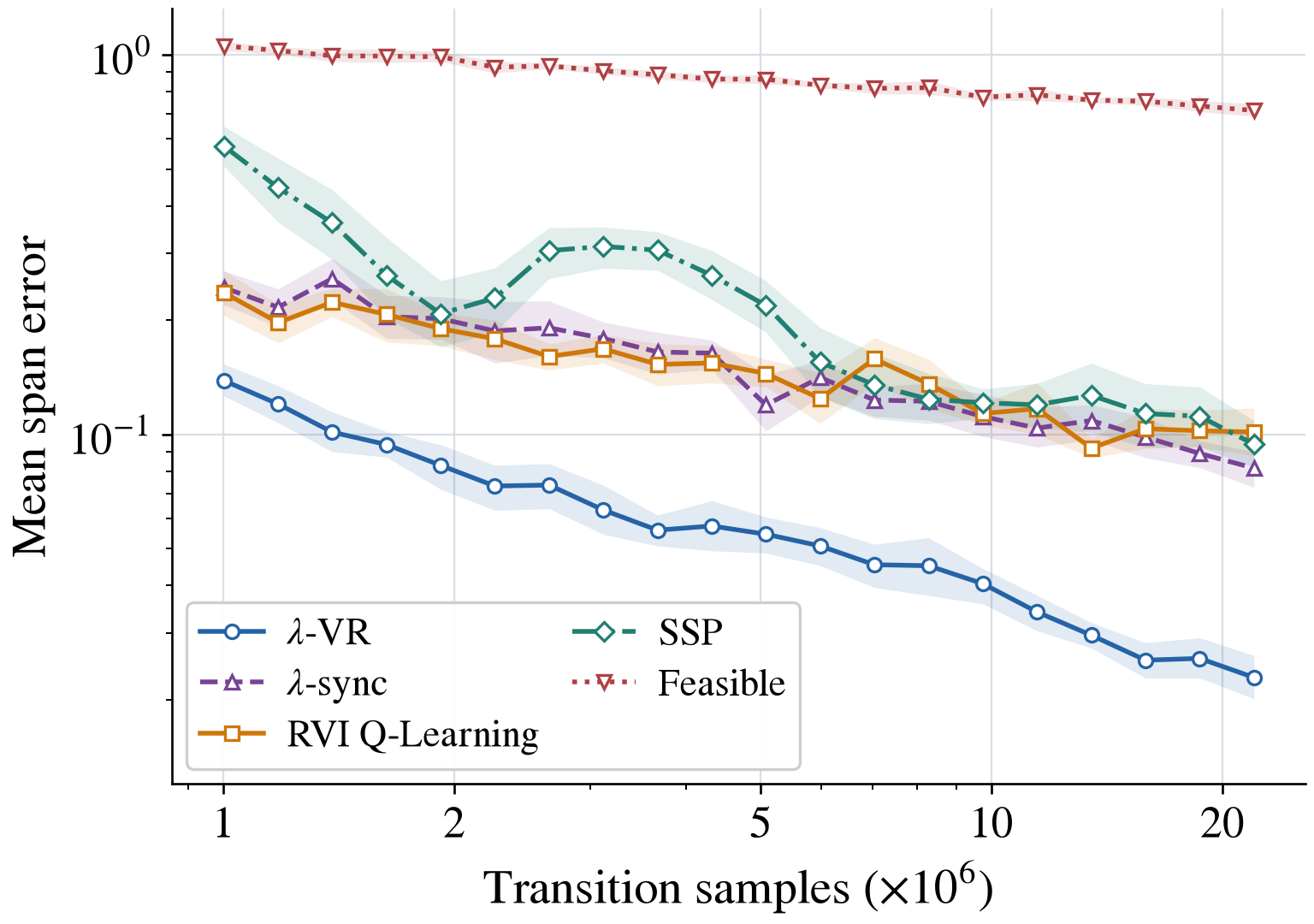}
        \caption{Inventory control problem.}
        \label{fig:inventory}
    \end{subfigure}
    \hfill
    \begin{subfigure}[t]{0.48\textwidth}
        \centering
        \includegraphics[width=\linewidth]{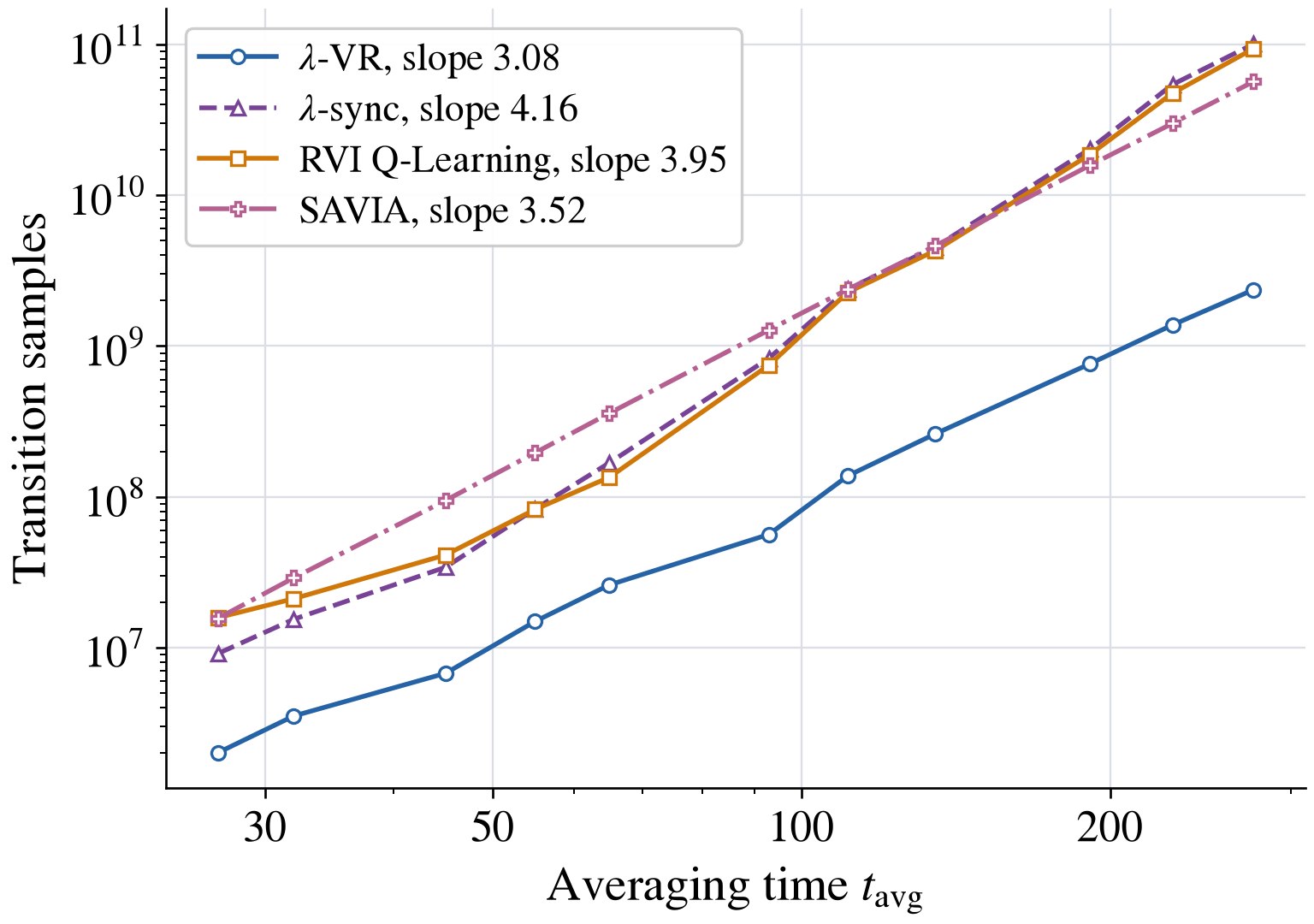}
        \caption{Hard instance example.}
        \label{fig:hard_instance}
    \end{subfigure}
    \caption{Comparison of the convergence performance of different algorithms for the inventory control problem and the hard instance example.}
    \label{fig:experiments}
\end{figure}

Figure~\ref{fig:inventory} shows how the span error between the estimated Q-function $\widehat{Q}$ and the optimal Q-function $Q^*$ varies with the total sample size. $\lambda$-VR converges faster than the other algorithms and achieves the lowest mean span error at every sample size shown. The $\lambda$-targeted Q-learning algorithm performs comparably to RVI Q-learning while exhibiting greater sample efficiency than Feasible Q-learning.

\subsection{MDP Instances from the Lower Bound Construction}
\label{subsec:lower_bound_verification}
In this section, we verify the minimax optimality of our variance-reduced $\lambda$-targeted Q-learning algorithm by evaluating its performance on the hard MDP instances constructed in Definition~\ref{defn:hard_mdp_instance}. We compare the performance of our $\lambda$-targeted synchronous Q-learning and variance-reduced $\lambda$-targeted Q-learning algorithms with the RVI Q-learning algorithm~\citep{wan2024convergenceaveragerewardqlearningweakly} and SAVIA~\citep{lee2025nearoptimalsamplecomplexitymdps} as baselines.

We fix $|\cS| = 10$ and $|\cA| = 5$ throughout this experiment. We test $11$ values of $\tavg\in [27, 276]$ by varying the transition probability $p$ in the hard MDP instance (Definition~\ref{defn:hard_mdp_instance}).

From Figure~\ref{fig:hard_instance}, we can see that our variance-reduced $\lambda$-targeted Q-learning (Algorithm~\ref{alg:sync_v_r_q_learning}) uses fewer transition samples than the baselines at all $11$ averaging times. The fitted log-log slope of $3.08$ for variance-reduced $\lambda$-targeted Q-learning is consistent with the cubic scaling in $\tavg$ established in Theorem~\ref{thm:v_r_stablized_q_learning} over the tested range.

\section{Conclusion}
\label{sec:conclusion}

This paper develops a theory of $\lambda$-targeted Q-learning for estimating the optimal Q-function $Q^*$ in average-reward RL under the unichain assumption. Our key contribution is to introduce the $\lambda$-targeted fixed-point operator $\cB_\lambda$ and show that, for a suitable choice of $\lambda$, it is a contraction in the span seminorm with a universal contraction factor and has $Q^*$ as its unique fixed point up to a constant shift. Building on these properties, we develop a general framework for iteratively estimating $Q^*$ that accommodates any fixed-point oracle for discounted MDPs. We then establish finite-sample guarantees for both synchronous and asynchronous $\lambda$-targeted Q-learning. By further incorporating variance reduction, we develop a variant of synchronous $\lambda$-targeted Q-learning that achieves the minimax-optimal sample complexity.

Several interesting directions remain for future research. One direction is to extend the $\lambda$-targeting framework to average-reward RL under weaker assumptions, such as the weakly communicating assumption, under which $Q^*$ may no longer be unique up to a constant shift. Another direction is to develop and analyze $\lambda$-targeted Q-learning with function approximation to accommodate large or continuous state spaces. Of particular interest is whether the $\lambda$-targeting framework can help mitigate the instability associated with the deadly triad of function approximation, bootstrapping, and off-policy learning.

    \section*{Acknowledgement}
    N. Si’s research is generously supported by the Early Career Scheme [Grant 26210125] from the
Hong Kong Research Grants Council.
    \bibliographystyle{plainnat}
    \bibliography{reference}
\newpage
    \appendix
    \appendixpage
\section{Notation}
In the following text, we use boldface to represent matrices and vectors. The reward vector $\br \in \R^{|\cS||\cA||\cS|}$ has entries $r(s,a,s')$, and the expected reward vector $\overline{\br}\in [0,1]^{|\cS||\cA|}$ has entries $\overline{\br}(s,a)=\sum_{s'\in \cS}P(s'|s,a)r(s,a,s')$. Analogously, we use $\bQ, \bQ^{\pi}\in \R^{|\cS||\cA|}$ and $\bV,\bV^{\pi}\in \R^{|\cS|}$ to represent $Q,Q^\pi,V$ and $V^\pi$, respectively. For the iterates, we write $\bV_{t}(s)=\max_{a\in \cA}\bQ_{t}(s,a)$, with matching indices throughout.

The $(s,a)$-th row of the transition matrix $\bP\in [0,1]^{|\cS||\cA|\times |\cS|}$ is $P(\cdot|s,a)$. Its block-diagonal form $\bR\in [0,1]^{|\cS||\cA|\times |\cS||\cA||\cS|}$ has entries $\bR[(s,a), (s',a',s'')]=\I_{\{(s,a)=(s',a')\}}P(s''|s,a)$, where $\I$ is the indicator function. Thus $\overline{\br}=\bR\br$, and the two matrices are
\begin{equation}
    \label{equ:transition_kernel_matrices}
    \mathbf{P} = \left[\begin{array}{c}
        P(\cdot |s_1,a_1)\\
        P(\cdot |s_1, a_2)\\
        \vdots\\
        P(\cdot |s_{|\cS|}, a_{|\cA|})
    \end{array}
    \right]
    \qquad
    \mathbf{R} = \left[
        \begin{array}{cccc}
            P(\cdot|s_1, a_1) &&& \\
            & P(\cdot|s_1, a_2) && \\
            && \ddots & \\
            &&& P(\cdot|s_{|\cS|}, a_{|\cA|})
        \end{array}
    \right].
\end{equation}
Writing $t$ for the index $(m,n)$ and $s_t(s,a)$ for the sampled next state given $(s,a)$, we define the empirical transition matrices $\bP_t$ and $\bR_t$ as
\begin{equation}
    \label{equ:empirical_transition_kernel_matrices}
    \mathbf{P}_t = \left[\begin{array}{c}
        \mathbbm{1}_{s_t(s_1, a_1)}\\
        \mathbbm{1}_{s_t(s_1, a_2)}\\
        \vdots\\
        \mathbbm{1}_{s_t(s_{|\cS|}, a_{|\cA|})}
    \end{array}
    \right]
    \qquad
    \mathbf{R}_{t} = \left[
        \begin{array}{cccc}
            \mathbbm{1}_{s_t(s_1, a_1)} &&& \\
            & \mathbbm{1}_{s_t(s_1, a_2)} && \\
            && \ddots & \\
            &&& \mathbbm{1}_{s_t(s_{|\cS|}, a_{|\cA|})}
        \end{array}
    \right],
\end{equation}
where $\mathbbm{1}_{i}$ is the $i$-th unit row vector. Let $\otimes$ denote the Kronecker product and $\mathbf{1}_{|\cS||\cA|}$ the vector of ones of dimension $|\cS||\cA|$. Then $\bP \bV = \bR (\mathbf{1}_{|\cS||\cA|}\otimes \bV)$ for all $\bV\in \R^{|\cS|}$.

For a stationary policy $\pi \in \Pi^{\mathrm{S}}$, define the policy matrix $\bPi^\pi \in [0,1]^{|\cS|\times |\cS||\cA|}$ by
\[
\bPi^\pi:= \left[
        \begin{array}{cccc}
            \bm{\pi}(s_1)^{\top} &&& \\
            & \bm{\pi}(s_2)^{\top} && \\
            && \ddots & \\
            &&& \bm{\pi}(s_{|\cS|})^{\top}
        \end{array}
    \right],
\]
where $\bm{\pi}(s)$ is the column vector of action probabilities at $s$. Then $\bP_\pi=\bPi^\pi\bP$ and $\bV^\pi=\bPi^\pi\bQ^\pi$. We use $\bV^\pi$ and $\bQ^\pi$ for relative value functions, defined up to a common additive constant, and write $\bV^*=\bV_{\bQ^*}$. For any linear map $\bA: \R^{d}\to \R^{m}$ that maps constant vectors to constant vectors, we define the operator norm induced by the span seminorm as
\[
\left\|\bA\right\|_{\mathrm{sp}\to \mathrm{sp}} := \sup_{\mathbf{x}\in\mathbb{R}^d:\ \spnorm{\mathbf{x}}\neq 0}
\frac{\spnorm{\bA \mathbf{x}}}{\spnorm{\mathbf{x}}}.
\]

\section{Auxiliary Techniques}
We collect two bounds used in the proofs.

\begin{lemma}[Bias span under the unichain assumption]
    \label{lem:bias_span_under_unichain}
    Under Assumption~\ref{ass:unichain}, for any stationary policy $\pi$,
    \[
    \spnorm{\bV^\pi} \leq \tavg(\bP_\pi)-1,\quad\text{and}\quad \spnorm{\bQ^\pi} \leq \tavg(\bP_\pi) \leq \tavg.
    \]
\end{lemma}
\begin{proof}
    For a fixed policy $\pi \in \Pi^{\mathrm{S}}$, write $\bPi=\bPi^\pi$. Let $\bK=\bP_\pi=\bPi\bP$ and $T=\tavg(\bK)$. The Bellman equation gives
    \[
    \bV^\pi + g^{\pi}\mathbf 1 = \bPi \overline{\br} + \bK\bV^\pi.
    \]
    Define the operator
    \[
    \bG_T := \sum_{t=0}^{T-1} \bracket{1-\frac{t+1}{T}}\bK^t.
    \]
    Then
    \[
    \bracket{\bI - \bK}\bG_T = \bG_T\bracket{\bI - \bK} =  \bI - \bA_T,\qquad\text{where}\qquad \bA_T = \frac{1}{T}\sum_{t=0}^{T-1} \bK^t.
    \]
    Thus
    \[
    (\bI - \bA_T) \bV^\pi = \bG_T(\bI - \bK) \bV^\pi = \bG_T (\bPi\overline{\br} - g^\pi \mathbf 1)\implies \bV^\pi = \bA_T \bV^\pi + \bG_T(\bPi\overline{\br} - g^\pi \mathbf{1}).
    \]
    By~\eqref{equ:averaging_time}, each row of $\bA_T$ is within $1/4$ of the stationary distribution in total variation. Hence any two rows are within $1/2$ of each other, so $\opspnorm{\bA_T}\leq 1/2$. Taking the span seminorm, we obtain
    \begin{align*}
        \spnorm{\bV^{\pi}} \leq& \spnorm{\bA_T \bV^\pi} + \spnorm{\bG_T(\bPi \overline{\br} - g^\pi \mathbf{1})}\\
        \leq& \frac{1}{2}\spnorm{\bV^\pi} + \sum_{t=0}^{T-1}\bracket{1-\frac{t+1}{T}} = \frac{1}{2}\spnorm{\bV^\pi} + \frac{T-1}{2},
    \end{align*}
    where the last inequality follows from $0\leq \overline{\br}(s,a)\leq 1$ and the stochasticity of $\bK^t\bPi$. We conclude $\mathrm{sp}(\bV^\pi)\leq T-1$. The Bellman equation $\bQ^\pi + g^\pi \mathbf{1} = \overline{\br} + \bP\bV^\pi$ implies
    \[
    \spnorm{\bQ^\pi} \leq \spnorm{\overline{\br}} + \spnorm{\bP\bV^\pi} \leq 1 + \spnorm{\bV^\pi} \leq T=\tavg(\bK) \leq \tavg.
    \]
    For a policy greedy with respect to $\bQ^*$, the pair $(\bQ^*,\bV_{\bQ^*})$ satisfies the policy evaluation equations, so the same argument gives $\spnorm{\bQ^*}\leq\tavg$.
\end{proof}

\begin{lemma}
    \label{lem:iterator_bound_for_q_and_v}
    Suppose that $0\leq\gamma<1$, $\br\geq\mathbf{0}$, and for all $t\geq 1$, the step size satisfies $0\leq\alpha_t\leq 1$, and both $\bR_t$ and $\bP_t$ are row-stochastic matrices of the dimensions in~\eqref{equ:empirical_transition_kernel_matrices}. Let $\mathbf{0}\leq \bQ_0\leq \frac{\|\br\|_{\infty}}{1-\gamma}\mathbf{1}$ and set
    \[
    \bQ_{t} = (1-\alpha_t)\bQ_{t-1} + \alpha_t \bracket{\bR_t\br + \gamma \bP_t \bV_{t-1}}.
    \]
    Then for all $t\geq 0$,
    \[
    \mathbf{0}\leq \bQ_t \leq \frac{\|\br\|_{\infty}}{1-\gamma}\mathbf{1},\qquad \text{and}\qquad \mathbf{0}\leq \bV_t \leq \frac{\|\br\|_{\infty}}{1-\gamma}\mathbf{1}.
    \]
\end{lemma}
\begin{proof}
    The claim holds at $t=0$ by the initialization and the definition of $\bV_0$. If it holds at $t-1$, row stochasticity gives
    \begin{align*}
        \mathbf{0}\leq \bQ_t =& (1-\alpha_t)\bQ_{t-1} + \alpha_t \bracket{\bR_t\br + \gamma \bP_t \bV_{t-1}}\\
        \leq& (1-\alpha_t)\frac{\|\br\|_{\infty}}{1-\gamma}\mathbf{1} + \alpha_t\bracket{\|\br\|_{\infty} + \frac{\gamma \|\br\|_{\infty}}{1-\gamma}}\mathbf{1}\\
        =& \frac{\|\br\|_{\infty}}{1-\gamma}\mathbf{1}.
    \end{align*}
    Taking the maximum over actions gives the same bounds for $\bV_t$.
\end{proof}

\section{Proofs of the Results in Section~\ref{sec:methodology}}

\subsection{Proof of Lemma~\ref{lem:resolvent_contraction}}
\label{app:subsec:proof_of_lemma_resolvent_contraction}
    Let $\rho$ denote the stationary distribution of $\bK$, and recall that $\bA_T=\frac{1}{T}\sum_{t=0}^{T-1} \bK^t$. For $T=\tavg(\bK)$ and all $s,s'\in\cS$, we have
    \begin{equation}
        \label{equ:averaging_operator_contraction_coefficient}
    \TV{\bA_T(s, \cdot), \bA_T(s', \cdot)} \leq \TV{\bA_T(s, \cdot), \rho(\cdot)} + \TV{\bA_T(s', \cdot), \rho(\cdot)} \leq \frac{1}{2}.
    \end{equation}
    Let
    \[
    \omega_t := \frac{\lambda(1-\lambda)^t}{1 - (1-\lambda)^T},\quad \text{where}\quad \sum_{t=0}^{T-1} \omega_t = 1\quad \text{and}\quad \omega_0 > \omega_1 > \cdots > \omega_{T-1},
    \]
    and define the stochastic matrix
    \[
    \bB_{\lambda, T} := \frac{\lambda}{1-(1-\lambda)^T}\sum_{t=0}^{T-1}(1-\lambda)^{t}\bK^{t} = \sum_{t=0}^{T-1} \omega_{t} \bK^{t}.
    \]
    Grouping the geometric series into blocks of length $T$ gives
    \begin{align*}
        \lambda\sum_{t=0}^\infty(1-\lambda)^t \bK^t =& (1-(1-\lambda)^T)\sum_{t=0}^{\infty}(1-\lambda)^{t T} \bK^{t T} \bracket{\frac{\lambda}{1-(1-\lambda)^T}\sum_{t'=0}^{T-1}(1-\lambda)^{t'}\bK^{t'}}\\
        =& (1-(1-\lambda)^T)\sum_{t=0}^\infty (1-\lambda)^{t T} \bK^{t T} \bB_{\lambda, T}.
    \end{align*}
    If $T\omega_{T-1}=1$, then $\bB_{\lambda,T}=\bA_T$ and we may take $\widetilde{\bB}=\bI$ in the convex combination below. Otherwise, define $\widetilde{\bB}$ by
    \begin{align*}
        \widetilde{\bB}(s,s') :=& \frac{1}{1-T\omega_{T-1}} \bracket{\bB_{\lambda, T}(s, s') - T\omega_{T-1}\bA_{T}(s,s')}\\
        =& \frac{1}{1-T\omega_{T-1}} \bracket{\sum_{t=0}^{T-1} \omega_t \bK^t(s, s') - \omega_{T-1}\sum_{t=0}^{T-1} \bK^t(s, s')}\\
        =& \frac{1}{1-T\omega_{T-1}}\bracket{\sum_{t=0}^{T-1}\bracket{\omega_{t} - \omega_{T-1}}\bK^{t}(s,s')}\geq 0.
    \end{align*}
    In this case each row sums to one, since
    \begin{align*}
        \sum_{s'\in \cS} \widetilde{\bB}(s, s') =&\frac{1}{1-T\omega_{T-1}} \bracket{\sum_{s'\in \cS} \bB_{\lambda, T}(s, s') - T\cdot \omega_{T-1}\sum_{s'\in \cS} \bA_T(s, s')}\\
        =& \frac{1}{1-T\omega_{T-1}} \bracket{1 - T\cdot \omega_{T-1}} = 1.
    \end{align*}
    Thus we can write $\bB_{\lambda,T}$ as the convex combination
    \[
    \bB_{\lambda, T} = \omega_{T-1} T\cdot \bA_{T} + \bracket{1-T\omega_{T-1}}\widetilde{\bB}.
    \]
    By~\eqref{equ:averaging_operator_contraction_coefficient}, $\opspnorm{\bA_T}\leq 1/2$. Since $\widetilde{\bB}$ is stochastic, we obtain
    \[
    \spnorm{\bB_{\lambda, T} \bV} \leq T\omega_{T-1} \frac{1}{2} \spnorm{\bV} + (1-T\omega_{T-1}) \spnorm{\bV} = \bracket{1- \frac{T\omega_{T-1}}{2}}\spnorm{\bV}.
    \]
    Finally, since each power of $\bK$ is nonexpansive in the span seminorm and the block weights sum to one, we conclude that
    \[
    \opspnorm{\lambda\sum_{t=0}^\infty (1-\lambda)^t \bK^t} \leq 1-\frac{1}{2}\cdot \frac{T\lambda(1-\lambda)^{T-1}}{1-(1-\lambda)^{T}}.
    \]
    Substituting $T=\tavg(\bK)$ completes the proof.

\subsection{Proof of Proposition~\ref{prop:operator_b_contraction}}
\label{app:subsec:detailed_proof_of_prop:operator_b_contraction}

    For any $\bQ_1,\bQ_2$, let $\bK_{\bQ}$ and $\bK_{\cB}$ denote the policy matrices $\bPi_{Q_1,Q_2}$ and $\bPi_{\cB_\lambda(Q_1),\cB_\lambda(Q_2)}$ obtained by the state-wise convex combinations. Thus
    \[
    \bV_{\bQ_{1}} - \bV_{\bQ_{2}} = \bK_{\bQ}(\bQ_{1} - \bQ_{2}),\quad \bV_{\cB_{\lambda}(\bQ_{1})} - \bV_{\cB_{\lambda}(\bQ_{2})} = \bK_{\cB}(\cB_{\lambda}(\bQ_{1}) - \cB_{\lambda}(\bQ_{2})).
    \]
    Subtracting the two fixed-point equations gives
    \begin{align*}
        \cB_{\lambda}(\bQ_{1}) - \cB_{\lambda}(\bQ_{2}) =& \overline{\br} + \lambda \bP \bV_{\bQ_{1}} + (1-\lambda)\bP \bV_{\cB_{\lambda}(\bQ_{1})} - \overline{\br} - \lambda \bP \bV_{\bQ_{2}} - (1-\lambda)\bP \bV_{\cB_{\lambda}(\bQ_{2})}\\
        =& \bP\sqbk{\lambda \bK_{\bQ}(\bQ_{1} - \bQ_{2}) + (1-\lambda)\bK_{\cB}(\cB_{\lambda}(\bQ_{1}) - \cB_{\lambda}(\bQ_{2}))}.
    \end{align*}
    Since $\bP\bK_{\cB}$ is stochastic, the Neumann series gives
    \begin{align*}
        \cB_{\lambda}(\bQ_{1}) - \cB_{\lambda}(\bQ_{2})=&\lambda(\bI - (1-\lambda)\bP\bK_{\cB})^{-1}  \bP\bK_{\bQ}(\bQ_{1} - \bQ_{2})\\
        =& \lambda\sum_{t=0}^{\infty}(1-\lambda)^{t}(\bP\bK_{\cB})^t \bP\bK_{\bQ}(\bQ_{1} - \bQ_{2})\\
        =& \bP \sqbk{\lambda\sum_{t=0}^\infty (1-\lambda)^t (\bK_{\cB}\bP)^t}\bK_{\bQ}(\bQ_1 - \bQ_2).
    \end{align*}
    Let $T=\tavg(\bK_{\cB}\bP)\leq\tavg$. Since $\bP$ and $\bK_{\bQ}$ are nonexpansive in the span seminorm, applying Lemma~\ref{lem:resolvent_contraction} to the middle factor gives
    \begin{equation}
        \label{equ:span_norm_contract_coefficient}
        \begin{aligned}
        \spnorm{\cB_{\lambda}(\bQ_1)-\cB_{\lambda}(\bQ_2)}
        &\leq \bracket{1-\frac{T\lambda(1-\lambda)^{T-1}}{2(1-(1-\lambda)^T)}}\spnorm{\bQ_1-\bQ_2}\\
        &\leq \bracket{1-\frac{1}{2e}}\spnorm{\bQ_1-\bQ_2},
        \end{aligned}
    \end{equation}
    where the last inequality follows from $0<\lambda\leq 1/(\tavg+1)$ and
    \[
        \frac{T\lambda(1-\lambda)^{T-1}}{1-(1-\lambda)^T}
        \geq (1-\lambda)^{T-1}\geq (1+1/\tavg)^{-\tavg}\geq 1/e.
    \]
    Write $\bQ_1\sim\bQ_2$ if $\bQ_1-\bQ_2\in\mathrm{span}(\mathbf{1})$. To see that $\bar\cB_{\lambda}([\bQ])=[\cB_{\lambda}(\bQ)]$ is well defined on $\R^{|\cS||\cA|}/\sim$, it suffices to show that
    \[
    \bQ\sim \bQ' \implies \cB_{\lambda}(\bQ) \sim \cB_{\lambda}(\bQ').
    \]
    Indeed, if $\bQ\sim \bQ'$, then $\bQ' = \bQ + c\mathbf{1}$ for some $c\in \R$. Let $\bU_{\bQ}$ be the fixed point of $\cT_{\lambda, \bQ}$. Then
    \begin{align*}
        \cT_{\lambda,\bQ + c\mathbf{1}}(\bU_{\bQ} + c\mathbf{1}) =& \bR\br + \lambda \bP \bV_{\bQ + c\mathbf{1}} + (1-\lambda)\bP \bV_{\bU_{\bQ} + c\mathbf{1}}\\
        =& \bR\br + \lambda \bP \bV_{\bQ} + c\lambda \mathbf{1} + (1-\lambda) \bP \bV_{\bU_{\bQ}} + c(1-\lambda)\mathbf{1}\\
        =& \bR\br + \lambda \bP \bV_{\bQ} + (1-\lambda) \bP \bV_{\bU_{\bQ}} + c\mathbf{1}\\
        =& \bU_{\bQ} + c\mathbf{1}.
    \end{align*}
    By uniqueness of the fixed point, $\cB_{\lambda}(\bQ') = \cB_{\lambda}(\bQ) + c\mathbf{1}$, so $\bar\cB_\lambda$ is well defined. In particular, for $\bQ^*$ we have
    \begin{equation}
        \label{equ:cB_fixed_point}
        \begin{aligned}
            \cT_{\lambda, \bQ^*}\bracket{\bQ^* + \frac{g^*}{\lambda}\mathbf{1}} =& \bR\br + \lambda \bP \bV_{\bQ^*} + (1-\lambda)\bP \bV_{\bQ^* + \frac{g^*}{\lambda}\mathbf{1}}\\
        =& \bR\br + \lambda\bP \bV_{\bQ^*} + (1-\lambda)\bP \bV_{\bQ^*} + \frac{1-\lambda}{\lambda}g^*\mathbf{1}\\
        =& \bR\br + \bP \bV_{\bQ^*} - g^*\mathbf{1} + \frac{1}{\lambda}g^* \mathbf{1} \\
        =& \bQ^* + \frac{g^*}{\lambda}\mathbf{1}.
        \end{aligned}
    \end{equation}
    The last equality follows from the Bellman optimality equation $g^*\mathbf{1} + \bQ^* = \bR\br + \bP \bV_{\bQ^*}$. By uniqueness of the fixed point of $\cT_{\lambda,\bQ^*}$, we have $\cB_{\lambda}(\bQ^*) = \bQ^* + \frac{g^*}{\lambda}\mathbf{1}$ and hence
    \[
    \bar\cB_{\lambda}([\bQ^*]) = [\cB_{\lambda}(\bQ^*)] = [\bQ^* + \frac{g^*}{\lambda}\mathbf{1}] = [\bQ^*].
    \]
    This completes the proof.

\subsection{Proof of Theorem~\ref{thm:stablized_value_iteration}}
Recall that $\widehat{Q}_{m+1} = \mathsf{QOracle}(\widehat{Q}_{m}, \lambda)$. By the triangle inequality,
\begin{align*}
    \spnorm{\widehat{Q}_{M} - Q^*} \leq& \spnorm{\widehat{Q}_{M} - \cB_{\lambda}(\widehat{Q}_{M-1})} + \spnorm{\cB_{\lambda}(\widehat{Q}_{M-1}) - Q^*}\\
    \overset{(i)}{\leq}& 2\linftynorm{\mathsf{QOracle}(\widehat{Q}_{M-1}, \lambda) - \cB_{\lambda}(\widehat{Q}_{M-1})} + \spnorm{\cB_{\lambda}(\widehat{Q}_{M-1}) - \cB_{\lambda}(Q^*)},
\end{align*}
where $(i)$ uses $\spnorm{x}\leq 2\linftynorm{x}$ and the fact that $\cB_\lambda(Q^*)-Q^*$ is constant. Iterating the contraction bound in Proposition~\ref{prop:operator_b_contraction} and applying $\linftynorm{\mathsf{QOracle}(Q,\lambda)-\cB_\lambda(Q)}
        \leq \varepsilon$ yields
\begin{align*}
    \spnorm{\widehat{Q}_{M} - Q^*} \leq& 2\sum_{i=0}^{M-1}\kappa^{i}\linftynorm{\mathsf{QOracle}(\widehat{Q}_{M-1-i},\lambda) - \cB_{\lambda}(\widehat{Q}_{M-1-i})} + \kappa^M\spnorm{\widehat{Q}_0 - Q^*}\\
    \leq & 2\varepsilon\sum_{i=0}^{M-1}\kappa^{i} + \kappa^M \spnorm{\widehat{Q}_0 - Q^*}\\
    \leq& \frac{2\varepsilon}{1-\kappa} + \kappa^M \spnorm{\widehat{Q}_0 - Q^*}.
\end{align*}
This completes the proof.

\section{Proofs for the Results in Section~\ref{sec:targeted_q_learning}}
\label{app:sec:proofs_of_targeted_q_learning}

Throughout the proofs, write $\br_m=\br_{\widehat{\bQ}_m}$ for the $\lambda$-targeted reward at outer iteration $m$. The updates in Algorithms~\ref{alg:sync_stab_q_learning} and~\ref{alg:async_stab_q_learning} give the following decomposition of the estimation error $\bDelta_{m+1}$:
\begin{align}
    \label{equ:value_iteration_decomposition}
    \begin{aligned}
            \bDelta_{m+1} =& \widehat{\bQ}_{m+1} - \bQ^*\\
    =& \widehat{\bQ}_{m+1} - \cB_{\lambda}(\widehat{\bQ}_m) + \cB_{\lambda}(\widehat{\bQ}_m) - \bQ^*\\
    =& \underbrace{\widehat{\bQ}_{m, N} - \cB_{\lambda}(\widehat{\bQ}_m)}_{\text{inner oracle error}}  - \min_{(s,a)\in \cS\times \cA}\widehat{\bQ}_{m, N}(s,a)\mathbf{1} + \underbrace{\cB_{\lambda}(\widehat{\bQ}_m) - \cB_{\lambda}(\bQ^*) + \frac{g^*}{\lambda}\mathbf{1}}_{\text{iteration error}},
    \end{aligned}
\end{align}
where the last line uses $\cB_{\lambda}(\bQ^*) = \bQ^* + \frac{g^*}{\lambda}\mathbf{1}$ from Proposition~\ref{prop:operator_b_contraction}. Taking the span seminorm eliminates the recentering term. Iterating the contraction bound as in the proof of Theorem~\ref{thm:stablized_value_iteration} gives
\begin{equation}
\label{equ:model_free_error_bound}
    \spnorm{\bDelta_{m+1}}\leq 2\sum_{i=0}^m \kappa^i \linftynorm{\widehat{\bQ}_{m-i, N} - \cB_{\lambda}(\widehat{\bQ}_{m-i} )} + \kappa^{m+1}\spnorm{\bDelta_0}.
\end{equation}

\subsection{Proof of Theorem~\ref{thm:sync_stablized_q_learning}}

For fixed $m$, the inner loop of Algorithm~\ref{alg:sync_stab_q_learning} performs discounted synchronous Q-learning with initial point $\widehat{\bQ}_{m,0}=\widehat{\bQ}_m$ and reward $\br_m$. In matrix form, the update~\eqref{equ:sync_inner_q_update} is
\begin{equation}
    \label{equ:sync_inner_discounted_q_update_with_next_state}
    \widehat{\bQ}_{m, n} = (1-\alpha)\widehat{\bQ}_{m, n-1} + \alpha (\bR_{m, n}\br_{m} + (1-\lambda)\bP_{m, n} \widehat{\bV}_{m, n-1}).
\end{equation}

The following lemma bounds the inner oracle error.
\begin{lemma}
\label{lem:sync_discount_reward_depends_on_s_prime}
    Fix $m$ and condition on the history before the inner loop. Suppose $0\leq \br_m(s,a,s')\leq 9$ for all $(s,a,s')$, $0\leq \widehat{\bQ}_{m,0}(s,a)\leq 9/\lambda$ for all $(s,a)$, $0<\lambda\leq 1/2$, and $\alpha=\log^3 N/(\lambda N)\in(0,1]$. For any $\delta\in(0,1)$, with probability at least $1-\delta$, we have
    \[
    \linftynorm{\widehat{\bQ}_{m, N} - \cB_{\lambda}(\widehat{\bQ}_{m})}\leq C_1\sqrt{\frac{(\log^4 N)\bracket{\log \frac{|\cS||\cA|N}{\delta}}}{\lambda^4 N}} + C_2\frac{(\log^4 N)\bracket{\log \frac{|\cS||\cA|N}{\delta}}}{\lambda^4 N},
    \]
    where $C_1,C_2>0$ are universal constants.
\end{lemma}
We prove Lemma~\ref{lem:sync_discount_reward_depends_on_s_prime} in Section~\ref{subsec:discounted_sync_with_deterministic_reward}. Fix $m\in\{0,\ldots,M-1\}$. The initialization $\widehat{\bQ}_0=\mathbf{0}$ and the recentering step~\eqref{equ:sync_outer_q_update} ensure that $\widehat{\bQ}_m\geq\mathbf{0}$.
Since $\br\geq 0$,~\eqref{equ:modified_reward} gives $\lambda \bV_{\widehat{\bQ}_m}(s')\leq \br_{\widehat{\bQ}_m}(s,a,s')\leq \linftynorm{\br_m}$ for every $(s,a,s')$.
Taking the maximum over $s'$ and using $\bV_{\widehat{\bQ}_m}(s)=\max_{a'\in\cA}\widehat{\bQ}_m(s,a')$ gives
\[
    0\leq \widehat{\bQ}_{m,0}(s,a)=\widehat{\bQ}_m(s,a)
    \leq \bV_{\widehat{\bQ}_m}(s)
    \leq \max_{s'\in\cS} \bV_{\widehat{\bQ}_m}(s')
    \leq \frac{\linftynorm{\br_m}}{\lambda},\qquad (s,a)\in\cS\times\cA.
\]
The discounted return lies between $0$ and $\sum_{t=0}^\infty(1-\lambda)^t\linftynorm{\br_m}=\linftynorm{\br_m}/\lambda$.
Thus every entry of $\cB_\lambda(\widehat{\bQ}_m)$ lies in the same interval as $\widehat{\bQ}_{m,0}(s,a)$, so
\[
    \linftynorm{\widehat{\bQ}_{m,0}-\cB_\lambda(\widehat{\bQ}_m)}
    \leq \frac{\linftynorm{\br_m}}{\lambda}.
\]
The initial condition in Lemma~\ref{lem:sync_discount_reward_depends_on_s_prime}
holds whenever $\linftynorm{\br_m}\leq 9$. The next lemma bounds the $\lambda$-targeted reward uniformly over the outer iterations.
\begin{lemma}
    \label{lem:bounded_pseduo_reward}
    Suppose Assumption~\ref{ass:unichain} holds. In Algorithm~\ref{alg:sync_stab_q_learning},
    take $\widehat{\bQ}_0=\mathbf{0}$, $0<\lambda\leq 1/(\tavg+1)$, and
    $\alpha=\log^3 N/(\lambda N)\in(0,1]$. For $\delta\in(0,1)$, suppose $N\geq 3$ and
    \[
    N\geq \frac{c}{\lambda^3} \log^4N\bracket{\log\frac{|\cS||\cA|NM}{\delta}}
    \]
    for a sufficiently large universal constant $c>0$. Then with probability at least $1-\delta$, the bounds
    \[
    \linftynorm{\br_m} \leq 9,\qquad
    \linftynorm{\widehat{\bQ}_m} \leq 2\tavg + \frac{6}{\lambda}
    \]
    hold simultaneously for all $m=0,\ldots,M-1$.
\end{lemma}
We prove Lemma~\ref{lem:bounded_pseduo_reward} in Section~\ref{app:subsec:bound_the_pseduo_reward}.

Let $\eta=(1-\kappa)\varepsilon/4$. If all preceding inner oracle errors are at most $\eta$ in the sup norm, their spans are at most $2\eta\leq 1/\lambda$. The induction in that proof then gives $\linftynorm{\br_m}\leq 9$. Conditional on this history, Lemma~\ref{lem:sync_discount_reward_depends_on_s_prime} and the choice of $N$ in Theorem~\ref{thm:sync_stablized_q_learning} give, with probability at least $1-\delta/M$,
\[
    \linftynorm{\widehat{\bQ}_{m,N}-\cB_\lambda(\widehat{\bQ}_m)}
    \leq \frac{C_1\varepsilon}{\sqrt{c_{sn}(1+\varepsilon)}}+
    \frac{C_2\varepsilon^2}{c_{sn}(1+\varepsilon)}\leq\eta
\]
for sufficiently large $c_{sn}$. Summing the probabilities of a first failure over the $M$ rounds gives at most $\delta$. Since $\spnorm{\bDelta_0}=\spnorm{\bQ^*}\leq\tavg$ by Lemma~\ref{lem:bias_span_under_unichain},~\eqref{equ:model_free_error_bound} now yields
\begin{equation}
    \label{equ:sync_final_bound}
    \spnorm{\bDelta_M}\leq \kappa^M\tavg+2\eta\frac{1-\kappa^M}{1-\kappa}
    =\kappa^M\tavg+(1-\kappa^M)\frac{\varepsilon}{2}\leq\varepsilon.
\end{equation}
The last inequality is immediate if $\varepsilon\geq\tavg$. Otherwise, $c_{sm}\geq 2/\log(1/\kappa)$ gives $\kappa^M\leq(\varepsilon/\tavg)^2\leq\varepsilon/(2\tavg-\varepsilon)$. This proves Theorem~\ref{thm:sync_stablized_q_learning}.

\subsubsection{Proof of Lemma~\ref{lem:sync_discount_reward_depends_on_s_prime}}
\label{subsec:discounted_sync_with_deterministic_reward}
We first state the synchronous Q-learning bound for a deterministic reward $\br^\circ(s,a)\in[0,1]$.

\begin{lemma}[Adapted from Theorem~EC.2 in~\citet{li2024qlearning}]
    \label{lem:sync_discounted_q_learning}
    Let $\delta\in(0,1)$, $\gamma\in[1/2,1)$, and $\varepsilon\in(0,1/(1-\gamma)]$.
    Consider the update $\bQ_t=(1-\alpha)\bQ_{t-1}+\alpha(\br^\circ+\gamma\bP_t\bV_{t-1})$, where $\bV_{t-1}(s)=\max_{a\in\cA}\bQ_{t-1}(s,a)$. Suppose
    \[
        \alpha=\frac{\log^3 T}{(1-\gamma)T}\in(0,1],\qquad
        T\geq\frac{c_{sd}(\log^4 T)\log\frac{|\cS||\cA|T}{\delta}}
        {(1-\gamma)^4\min\{\varepsilon^2,\varepsilon\}}
    \]
    for a sufficiently large universal constant $c_{sd}>0$. If $0\leq \bQ_0(s,a)\leq 1/(1-\gamma)$ for all $(s,a)$, then $\linftynorm{\bQ_T-\bQ^\circ}\leq\varepsilon$ with probability at least $1-\delta$, where $\bQ^\circ$ is the optimal discounted Q-function.
\end{lemma}

To verify the constant step size, use the weights in~(EC.9) of \citet[Online Appendix~EC.2]{li2024qlearning} and set $\beta=c_4(1-\gamma)/\log T$ as in their equation~(EC.11). For $t\geq CT/\log T$ with $Cc_4\geq4$, each weight with $i\leq(1-\beta)t$ is at most $e^{-\alpha\beta t}\leq T^{-4}$. The remaining weights are at most $\alpha\leq\log^4 T/((1-\gamma)T)$, and all weights sum to one. Thus~(EC.13)--(EC.15) still hold. Starting the recurrence~(EC.35)--(EC.38) at a sufficiently large constant multiple of $T/\log T$ still permits $k=\lfloor\log_2(\log T/C')\rfloor$ doublings for a universal $C'$, so $(1-\gamma)^{-2^{-k}}=O(1)$ by~(EC.8). This gives the same bound~(EC.39) up to universal constants.

\begin{proof}[Proof of Lemma~\ref{lem:sync_discount_reward_depends_on_s_prime}]
Condition on the history before round $m$. Set $\bQ_t=\widehat{\bQ}_{m,t}$ and $\gamma=1-\lambda$. For each $(s,a)$, let $s'_t=s'_t(s,a)\sim P(\cdot\mid s,a)$ denote the sampled next state. Then~\eqref{equ:sync_inner_q_update} becomes
\begin{equation}
    \label{equ:sync_standard_discounted_q_update_with_next_state}
    \bQ_t(s,a)=(1-\alpha)\bQ_{t-1}(s,a)+\alpha
    \underbrace{\bigl(\br_m(s,a,s'_t)+\gamma \bV_{t-1}(s'_t)\bigr)}_{\bY_t(s,a)}.
\end{equation}
The Bellman equation depends on $\br_m(s,a,s'_t)$ only through its mean given $(s,a)$. The proof of Theorem EC.2 in~\citet[Online Appendix~EC.2]{li2024qlearning} thus requires only two further changes.
\begin{itemize}
    \item \emph{Reward range.} Since $0\leq \br_m\leq 9$, both the target $\bY_t$ and the iterates in~\eqref{equ:sync_standard_discounted_q_update_with_next_state} remain in $[0,9/\lambda]$ entrywise. Dividing the rewards and Q-functions by $9$ recovers the bounds in their equations~(EC.5)--(EC.7) and controls both the early terms and the martingale increments in their Section~EC.2.2.

    \item \emph{Conditional variance.} The reward and continuation value share the same draw $s'_t$. In their equation~(EC.16), we therefore center the full target $\bY_t(s,a)$ and keep the same weights. Conditional on the history through step $t-1$, its variance satisfies
    \begin{equation}
        \label{equ:sync_target_variance}
        \var_{t-1}\bigl(\bY_t(s,a)\bigr)
        \leq 2\gamma^2\var_{t-1}\bigl(\bV_{t-1}(s'_t)\bigr)
        +2\var_{t-1}\bigl(\br_m(s,a,s'_t)\bigr).
    \end{equation}
    This inequality allows the two terms to be correlated. Since the reward lies in $[0,9]$, its variance is at most $9^2/4$. After normalization, the second term is at most $1/2$, which is absorbed by the $+1$ in their equation~(EC.18).
\end{itemize}
The rest of the proof carries over up to universal constants. Since $\gamma\geq 1/2$, their equation~(EC.39) with $T=N$ and failure parameter $\delta/2$ gives the claimed bound after rescaling by $9$. For $N$ below the threshold in their equation~(EC.8), the linear term alone dominates $9/\lambda$ for sufficiently large $C_2$.
\end{proof}

\subsubsection{Proof of Lemma~\ref{lem:bounded_pseduo_reward}}
\label{app:subsec:bound_the_pseduo_reward}

At outer iteration $m$, the $\lambda$-targeted reward $\br_m$ in~\eqref{equ:modified_reward} depends on the random reference $\widehat{\bQ}_m$ through the term $\lambda\bV_{\widehat{\bQ}_m}(s')$.
Lemma~\ref{lem:bounded_pseduo_reward} shows that, with probability at least $1-\delta$, $\linftynorm{\br_m}\leq 9$ simultaneously for all $m=0,\ldots,M-1$.
The key observation is that recentering makes $\|\widehat{\bQ}_m\|_{\infty}$ equal to $\mathrm{sp}(\widehat{\bQ}_m)$.
We can therefore bound $\br_m$ using only the span errors from the preceding inner loops.

\begin{proof}[Proof of Lemma~\ref{lem:bounded_pseduo_reward}]
We prove by induction on $m$ that, with probability at least $1-\delta$,
\[
    \epsilon_m^{\mathrm{in}}:=\spnorm{\widehat{\bQ}_{m,N}-\cB_\lambda(\widehat{\bQ}_m)}
    \leq \frac{1}{\lambda},\qquad m=0,\ldots,M-1.
\]
For $m=0$, we have $\widehat{\bQ}_0=\mathbf{0}$ and $\linftynorm{\br_0}=\linftynorm{\br}\leq 1$.
Suppose $\epsilon_i^{\mathrm{in}}\leq 1/\lambda$ for all $i<m$.
By recentering, Proposition~\ref{prop:operator_b_contraction}, and Lemma~\ref{lem:bias_span_under_unichain},
\[
\linftynorm{\widehat{\bQ}_m}=\spnorm{\widehat{\bQ}_m}
    \leq \spnorm{\bQ^*}+\kappa^m\spnorm{\bDelta_0}
        +\sum_{i=0}^{m-1}\kappa^i\epsilon_{m-1-i}^{\mathrm{in}}\leq 2\tavg+\frac{2e}{\lambda}\leq 2\tavg+\frac{6}{\lambda}.
\]
Since $\lambda\tavg\leq 1$, we obtain
\[
    \linftynorm{\br_m}\leq 1+\lambda\linftynorm{\widehat{\bQ}_m}
    \leq 7+2\lambda\tavg\leq 9.
\]
Condition on the samples from the preceding iterations. With the stated choice of $N$, Lemma~\ref{lem:sync_discount_reward_depends_on_s_prime} gives, with probability at least $1-\delta/M$,
\[
    \epsilon_m^{\mathrm{in}}
    \leq 2\linftynorm{\widehat{\bQ}_{m,N}-\cB_\lambda(\widehat{\bQ}_m)}
    \leq \frac{2C_1}{\sqrt{c\lambda}}+\frac{2C_2}{c\lambda}
    \leq \frac{1}{\lambda},
\]
where the last inequality holds for $c$ sufficiently large since $\lambda\leq 1$.
The probability of a first failure in any of the $M$ iterations is at most $M(\delta/M)=\delta$.
\end{proof}

\subsection{Proof of Theorem~\ref{thm:async_stablized_q_learning}}
At outer iteration $m$, Algorithm~\ref{alg:async_stab_q_learning} performs asynchronous Q-learning with reward $\br_m$ and discount factor $1-\lambda$. We first bound the inner oracle error.
\begin{lemma}
    \label{lem:async_discount_reward_depends_on_s_prime}
    Fix $m$ and condition on the history before the inner loop. Suppose Assumption~\ref{ass:behavior_policy} holds, $0\leq \br_m\leq 9$ and $0\leq \widehat{\bQ}_{m,0}\leq 9/\lambda$ entrywise, $0<\lambda\leq 1/2$, and $\alpha=\log^3 N/(\lambda N\mu_\wedge)$. For any $\delta\in(0,1)$ and $\varepsilon\in(0,1]$, if $N\geq 3$ and
    \[
    N\geq \frac{C_3\log^2\frac{|\cS||\cA|N}{\delta}}{\mu_\wedge}
    \max\set{\frac{\log^3 N}{\lambda^4\varepsilon^2},\frac{\tmix(P_{\pi_b})}{\lambda}}
    \]
    for a sufficiently large universal constant $C_3>0$, then $\linftynorm{\widehat{\bQ}_{m,N}-\cB_\lambda(\widehat{\bQ}_m)}\leq\varepsilon$ with probability at least $1-\delta$.
\end{lemma}
We prove Lemma~\ref{lem:async_discount_reward_depends_on_s_prime} in Section~\ref{subsec:discounted_async_with_deterministic_reward}.

\begin{corollary}
    \label{cor:async_bounded_reward}
    Under the conditions of Theorem~\ref{thm:async_stablized_q_learning}, suppose $N\geq 3$. With probability at least $1-\delta$, for all $m=0,\ldots,M-1$,
    \[
        \linftynorm{\br_m}\leq 9,\qquad
        \linftynorm{\widehat{\bQ}_m}\leq 2\tavg+\frac{6}{\lambda},\qquad
        \linftynorm{\widehat{\bQ}_{m,N}-\cB_\lambda(\widehat{\bQ}_m)}\leq\frac{(1-\kappa)\varepsilon}{4}.
    \]
\end{corollary}
\begin{proof}
We follow the induction in Section~\ref{app:subsec:bound_the_pseduo_reward}. Denote $\eta=(1-\kappa)\varepsilon/4$. If all preceding inner oracle errors are at most $\eta$ in the sup norm, their spans are at most $2\eta\leq 1/\lambda$. The proof of Lemma~\ref{lem:bounded_pseduo_reward} then gives the first two bounds, so $0\leq\widehat{\bQ}_{m,0}=\widehat{\bQ}_m\leq 9/\lambda$ entrywise. By~\eqref{equ:async_parameter_selection}, Lemma~\ref{lem:async_discount_reward_depends_on_s_prime} applies with accuracy $\eta$ and failure probability $\delta/M$. The probability of a first failure in any of the $M$ rounds is at most $\delta$.
\end{proof}

With $\eta=(1-\kappa)\varepsilon/4$, Corollary~\ref{cor:async_bounded_reward},~\eqref{equ:model_free_error_bound}, and $\spnorm{\bDelta_0}=\spnorm{\bQ^*}\leq\tavg$ (Lemma~\ref{lem:bias_span_under_unichain}) give
\[
    \spnorm{\bDelta_M}\leq \kappa^M\tavg
    +2\eta\frac{1-\kappa^M}{1-\kappa}
    =\kappa^M\tavg+(1-\kappa^M)\frac{\varepsilon}{2}\leq\varepsilon.
\]
The last inequality follows from $\kappa^M\leq(\varepsilon/\tavg)^2\leq\varepsilon/(2\tavg-\varepsilon)$ when $c_{am}\geq 2/\log(1/\kappa)$. This proves Theorem~\ref{thm:async_stablized_q_learning}.

\subsubsection{Proof of Lemma~\ref{lem:async_discount_reward_depends_on_s_prime}}
\label{subsec:discounted_async_with_deterministic_reward}
We first recall the asynchronous Q-learning bound for a deterministic reward $\br^\circ(s,a)\in[0,1]$. Along a trajectory generated by $\pi_b$, the update is
\begin{equation}
    \label{equ:async_standard_discounted_q_update}
    \begin{aligned}
        \bQ_t(s_{t-1},a_{t-1})
        &=(1-\alpha)\bQ_{t-1}(s_{t-1},a_{t-1})
        +\alpha\bracket{\br^\circ(s_{t-1},a_{t-1})+\gamma\bV_{t-1}(s_t)},\\
        \bQ_t(s,a)&=\bQ_{t-1}(s,a),\qquad (s,a)\neq(s_{t-1},a_{t-1}).
    \end{aligned}
\end{equation}
\begin{lemma}[Theorem~4 in~\citet{li2024qlearning}]
    \label{lem:async_discounted_q_learning}
    Suppose Assumption~\ref{ass:behavior_policy} holds. Let $\delta\in(0,1)$, $\varepsilon\in(0,1]$, and $\gamma\in[1/2,1)$. In~\eqref{equ:async_standard_discounted_q_update}, take $\alpha=\log^3 T/((1-\gamma)T\mu_\wedge)$ and $0\leq\bQ_0\leq 1/(1-\gamma)$ entrywise. If $T\geq 3$ and
    \[
        T\geq\frac{c_{\mathrm{ad}}\log^2\frac{|\cS||\cA|T}{\delta}}{\mu_\wedge}
        \max\set{\frac{\log^3 T}{(1-\gamma)^4\varepsilon^2},\frac{\tmix(P_{\pi_b})}{1-\gamma}}
    \]
    for a sufficiently large universal constant $c_{\mathrm{ad}}>0$, then $\linftynorm{\bQ_T-\bQ^\circ}\leq\varepsilon$ with probability at least $1-\delta$, where $\bQ^\circ$ is the optimal discounted Q-function.
\end{lemma}
Equation~(52a) of \citet{li2024qlearning} allows $0<c_1\leq 1$, so we take $c_1=1$. Since $(\bP\bPi^{\pi_b})^j=\bP P_{\pi_b}^{j-1}\bPi^{\pi_b}$ for $j\geq 1$, the state-action mixing time in their bound is at most $1+\tmix(P_{\pi_b})\leq 2\tmix(P_{\pi_b})$.

\begin{proof}[Proof of Lemma~\ref{lem:async_discount_reward_depends_on_s_prime}]
Condition on the history before round $m$ and set $\gamma=1-\lambda$. Let $\overline{\bQ}_t$ follow the same updates on the same trajectory and from the same initial point, with $\br_m(s,a,s')$ replaced by its conditional mean given $(s,a)$. Both updates have the same population Bellman operator. After scaling the rewards and initial values by $1/9$, we apply Lemma~\ref{lem:async_discounted_q_learning} with accuracy $\varepsilon/18$ and failure probability $\delta/2$ to obtain $\|\overline{\bQ}_N-\cB_\lambda(\widehat{\bQ}_m)\|_\infty
\leq\varepsilon/2$ in the original units.

Set $\bZ_0=\mathbf 0$. At each visit to $(s,a)$, update only that entry by
\[
  \bZ_t(s,a)=(1-\alpha)\bZ_{t-1}(s,a)
   +\alpha\bigl(\br_m(s,a,s')-\E[\br_m(s,a,s')\mid s,a]\bigr).
\]
By the strong Markov property, the next states at successive visits to a
fixed pair on the continued trajectory are i.i.d. given the initial history.
For each fixed visit count, the squared weights sum to at most
$\alpha/(2-\alpha)\leq\alpha$. Applying Hoeffding's inequality to
the successive visits and taking a union bound over all pairs and
visit counts up to $N$ gives, with probability at least $1-\delta/2$,
\[
  z:=\max_{0\leq t\leq N}\|\bZ_t\|_\infty
    \leq 9\sqrt{\frac{\alpha}{2}\log\frac{4|\cS||\cA|N}{\delta}}.
\]
Let $\bD_t=\widehat{\bQ}_{m,t}-\overline{\bQ}_t$. At the updated entry, the absolute difference between $\bD_t$ and $\bZ_t$ is at most $(1-\alpha)\|\bD_{t-1}-\bZ_{t-1}\|_\infty+ \alpha\gamma\|\bD_{t-1}\|_\infty$. Induction gives $\|\bD_t-\bZ_t\|_\infty\leq\gamma z/\lambda$. Thus $\|\bD_N\|_\infty\leq z/\lambda\leq\varepsilon/2$ by the first term in the lower bound on $N$ for sufficiently large $C_3$. The triangle inequality and a union bound complete the proof.

\end{proof}

\subsection{Proof of Corollary~\ref{cor:sync_stablized_q_learning_prior_knowledge_free}}
\label{app:subsec:prior_knowledge_free}
Set $\lambda=\varepsilon^{\zeta/4}$. Since $0<\varepsilon<(\tavg+1)^{-4/\zeta}$, we have $0<\lambda<1/(\tavg+1)$ and $0<\varepsilon<1<\lambda^{-1}$. Thus $\lambda$ and $\varepsilon$ satisfy the conditions of Theorem~\ref{thm:sync_stablized_q_learning}, and the prescribed step size is $\alpha=\log^3 N/(\lambda N)$.

To verify the iteration requirements, note that $\lambda^4=\varepsilon^\zeta$ and $\tavg<1/\lambda$. Hence
\[
    \frac{1+\varepsilon}{\lambda^4\varepsilon^2}
    =\frac{1+\varepsilon}{\varepsilon^{2+\zeta}}\leq\frac{2}{\varepsilon^{2+\zeta}},
    \qquad
    \log\frac{\tavg}{\varepsilon}\leq\log\frac{1}{\lambda}+\log\frac{1}{\varepsilon}
    =\bracket{1+\frac{\zeta}{4}}\log\frac{1}{\varepsilon}.
\]
Thus, with $c_{snp}=2c_{sn}$ and $c_{smp}=c_{sm}$, the stated lower bounds on $N$ and $M$ imply the corresponding bounds in Theorem~\ref{thm:sync_stablized_q_learning}. Applying the theorem gives $\mathrm{sp}(\widehat{Q}_M-Q^*)\leq\varepsilon$ with probability at least $1-\delta$.

\section{Proofs for the Results in Section~\ref{sec:targeted_v_r_q_learning}}
\label{app:sec:variance_reduced_proof}

\subsection{Proof of Theorem~\ref{thm:v_r_stablized_q_learning}}
At outer iteration $m$, Algorithm~\ref{alg:sync_v_r_q_learning} performs variance-reduced synchronous Q-learning with reward $\br_m$ and discount factor $1-\lambda$. We first bound the inner oracle error.
\begin{lemma}
    \label{lem:vr_single_stage_oracle}
    Fix $m$ and condition on the history before the inner loop. Suppose $0\leq\br_m\leq 9$ and $0\leq\widehat{\bQ}_{m,0}\leq 9/\lambda$ entrywise, and $0<\lambda\leq 1/2$. For any $\delta\in(0,1)$ and integer $N\geq 1$, take
    \[
        \alpha_k=\frac{1}{1+\lambda k},\qquad
        K=\left\lceil\frac{c_{vk}}{\lambda^3}\log\frac{|\cS||\cA|N}{\lambda\delta}\right\rceil,\qquad
        L_n=\left\lceil\frac{c_{vl}4^n}{\lambda^2}\log\frac{|\cS||\cA|N}{\lambda\delta}\right\rceil,\qquad 0\leq n<N.
    \]
    For sufficiently large universal constants $c_{vk},c_{vl}>0$, with probability at least $1-\delta$,
    \[
        \linftynorm{\widehat{\bQ}_{m,N}-\cB_\lambda(\widehat{\bQ}_m)}
        \leq \frac{9\cdot 4^{-N}}{\lambda}+\frac{C_4\,2^{-N}}{\sqrt{\lambda}},
    \]
    where $C_4>0$ is a universal constant.
\end{lemma}
We prove Lemma~\ref{lem:vr_single_stage_oracle} in Section~\ref{app:subsec:vr_single_stage_oracle}.

\begin{corollary}
    \label{cor:vr_bounded_reward}
    Under the conditions of Theorem~\ref{thm:v_r_stablized_q_learning}, with probability at least $1-\delta$, for all $m=0,\ldots,M-1$,
    \[
        \linftynorm{\br_m}\leq 9,\qquad
        \linftynorm{\widehat{\bQ}_m}\leq 2\tavg+\frac{6}{\lambda},\qquad
        \linftynorm{\widehat{\bQ}_{m,N}-\cB_\lambda(\widehat{\bQ}_m)}\leq\frac{(1-\kappa)\varepsilon}{4}.
    \]
\end{corollary}
\begin{proof}
As in the proof of Corollary~\ref{cor:async_bounded_reward}, let $\eta=(1-\kappa)\varepsilon/4$. If all preceding inner oracle errors are at most $\eta$ in the sup norm, their spans are at most $2\eta\leq 1/\lambda$. Following the same induction argument in Section~\ref{app:subsec:bound_the_pseduo_reward} gives the first two bounds and hence $\mathbf{0}\leq\widehat{\bQ}_{m,0}=\widehat{\bQ}_m\leq (9/\lambda) \mathbf{1}$ entrywise. Applying Lemma~\ref{lem:vr_single_stage_oracle} with failure probability $\delta/M$ and using $2^{-N}\leq\sqrt{\lambda}\varepsilon/c_{vn}$, we obtain
\[
    \linftynorm{\widehat{\bQ}_{m,N}-\cB_\lambda(\widehat{\bQ}_m)}
    \leq \frac{9\varepsilon^2}{c_{vn}^2}+\frac{C_4\varepsilon}{c_{vn}}\leq\eta
\]
for sufficiently large $c_{vn}$, since $\varepsilon\leq 1$. The probability of a first failure over all $M$ rounds is at most $M(\delta/M)=\delta$.
\end{proof}

Algorithm~\ref{alg:sync_v_r_q_learning} uses the same recentering step as Algorithm~\ref{alg:sync_stab_q_learning}, so~\eqref{equ:model_free_error_bound} still holds. By Corollary~\ref{cor:vr_bounded_reward} and $\spnorm{\bDelta_0}=\spnorm{\bQ^*}\leq\tavg$ (Lemma~\ref{lem:bias_span_under_unichain}),
\[
    \spnorm{\bDelta_M}\leq \kappa^M\tavg+(1-\kappa^M)\frac{\varepsilon}{2}\leq\varepsilon,
\]
where the last inequality follows from $\kappa^M\tavg\leq\varepsilon/4$ for $c_{vm}\geq 1/\log(1/\kappa)$. This proves Theorem~\ref{thm:v_r_stablized_q_learning}. Since $4^N\leq 4c_{vn}^2/(\lambda\varepsilon^2)$, the total number of samples is
\[
    |\cS||\cA|M\left(NK+\sum_{n=0}^{N-1}L_n\right)
    =\widetilde{O}\bracket{\frac{|\cS||\cA|}{\lambda^3\varepsilon^2}}
    =\widetilde{O}\bracket{\frac{|\cS||\cA|\tavg^3}{\varepsilon^2}}
    \quad\text{for }\lambda=\Theta(1/\tavg).
\]

\subsubsection{Proof of Lemma~\ref{lem:vr_single_stage_oracle}}
\label{app:subsec:vr_single_stage_oracle}
We first recall the variance-reduced Q-learning bound for a deterministic reward $\br^\circ(s,a)\in[0,1]$.
\begin{lemma}[Theorem~1(i) in~\citet{wang2026optimalstable}]
    \label{lem:vr_discounted_oracle}
    Let $0<\lambda\leq 1/2$, $\gamma=1-\lambda$, $\delta\in(0,1)$, and $N\geq 1$. Write $H=\spnorm{\bV_{\bQ^\circ}}$, where $\bQ^\circ$ is the optimal discounted Q-function. In Algorithm~2 of \citet{wang2026optimalstable}, initialize $\bQ_0=\mathbf{0}$ and take
    \[
        \alpha_k=\frac{1}{1+\lambda k},\qquad
        K=\left\lceil\frac{C}{\lambda^3}\log\frac{8|\cS||\cA|N}{\lambda\delta}\right\rceil,\quad
        L_n=\left\lceil C\left(4^{n+1}H+\frac{1}{\lambda^2}\right)\log\frac{8|\cS||\cA|N}{\delta}\right\rceil,\quad 0\leq n<N,
    \]
    for a sufficiently large universal constant $C>0$. With probability at least $1-\delta$, the estimate $\bQ_n$ after $n$ epochs satisfies $\linftynorm{\bQ_n-\bQ^\circ}\leq 2^{-n}/\lambda$ for all $0\leq n\leq N$.
\end{lemma}

\begin{proof}[Proof of Lemma~\ref{lem:vr_single_stage_oracle}]
Condition on the history before round $m$ and set $\gamma=1-\lambda$. We follow the proof of Theorem~1(i) in \citet[Section~4]{wang2026optimalstable}. The dependence of $\br_m$ on $s'$ affects only the recentering estimate~\eqref{equ:sync_averaging_operator}. In each of the $K$ updates, both evaluations of $\widehat{\cT}_{m,n}^k$ use the same $s'$, so the sampled reward cancels in their difference.

In their equation~(4.14), the deterministic reward $\br^\circ(s,a)$ cancels when the empirical Bellman operator is centered. Here $\br_m(s,a,s')=\br(s,a,s')+\lambda\bV_{\widehat{\bQ}_m}(s')$ depends on the sampled next state. To bound the additional term in~(4.14), we condition on the history before epoch $n$. Since $\mathbf{0}\leq\br_m\leq 9\, \mathbf{1}$, Hoeffding's inequality gives
\[
    \left|\frac{1}{L_n}\sum_{\ell=1}^{L_n}
    \Bigl(\br_m(s,a,s_{m,n,\ell})-\E[\br_m(s,a,s')\mid s,a]\Bigr)\right|
    \leq 9\sqrt{\frac{\log(8|\cS||\cA|N/\delta)}{2L_n}}
\]
simultaneously for all $(s,a)$ with probability at least $1-\delta/(4N)$. We add this bound to the right-hand side of their equation~(4.15). Since $\bP\bPi^\pi$ is row-stochastic, its discounted resolvent $(\bI-\gamma\bP\bPi^\pi)^{-1}=\sum_{j\geq 0}\gamma^j(\bP\bPi^\pi)^j$ is nonnegative with row sums $1/(1-\gamma)=1/\lambda$.
Hence, the additional term contributes at most $C\,2^{-n}/\sqrt{c_{vl}}$ to their fixed-point error bound~(4.22) for our choice of $L_n$. Thus the dependence on $s'$ changes only the universal constants.

Let $b_n=\|\widehat{\bQ}_{m,n}-\cB_\lambda(\widehat{\bQ}_m)\|_{\infty}$. Conditional on the history before epoch $n$, $b_n$ is fixed and replaces the deterministic error bound used in (4.13)--(4.16) of \citet{wang2026optimalstable}. By homogeneity, their Proposition~4.1 applies to the conditional mean reward $\E[\br_m(s,a,s')\mid s,a]$. The optimal value span and the value gap of any policy are at most $9/\lambda$. Substituting these bounds and $L_n$ into their equations~(4.16) and~(4.22), we find that recentering shifts the fixed point $\cB_\lambda(\widehat{\bQ}_m)$ in the sup norm by at most
\[
    C\left[\left(\frac{1}{\sqrt{\lambda}}+b_n\right)\frac{2^{-n}}{\sqrt{c_{vl}}}
    +\frac{4^{-n}}{c_{vl}}\right]
    \leq \frac{b_n}{16}+\frac{C\,2^{-n}}{\sqrt{\lambda}}
\]
for sufficiently large $c_{vl}$. Conditional on the recentering batch, their equation~(4.27) contracts the error relative to the shifted fixed point by a factor of at most $1/8$ for sufficiently large $c_{vk}$. As in their equation~(4.29), the triangle inequality gives
\[
    b_{n+1}\leq \frac18 b_n+\frac98\left(\frac{b_n}{16}+\frac{C\,2^{-n}}{\sqrt{\lambda}}\right)
    \leq \frac14 b_n+\frac{2C\,2^{-n}}{\sqrt{\lambda}}.
\]
In each epoch, we allocate failure probability $\delta/(4N)$ to each of the two bounds in their proof and to the additional reward bound above. A union bound gives the recursion simultaneously for all $0\leq n<N$ with probability at least $1-\delta$. Iterating yields $b_N\leq 4^{-N}b_0+8C\,2^{-N}/\sqrt{\lambda}$, and $b_0\leq 9/\lambda$ gives the claimed bound.
\end{proof}

\subsection{Proof of the Lower Bound in Section~\ref{sec:minimax_lower_bound}}
\textbf{Construction of instances with $|\cS|$ states and $|\cA|$ actions.} Consider the family in Definition~\ref{defn:hard_mdp_instance}. Denote $\cU := \left(\cS\backslash \{0\}\right)\times \cA$. We specify $\cM_{0}$ and $\cM_{z}$ for $z=(s_z,a_z)\in \cU$ below. The reward $r(s,a)$ is independent of the next state and is the same in all instances.
\begin{itemize}
    \item In $\cM_0$, the transition kernel and reward function are given by
\begin{alignat*}{4}
    P(0|0,a) &= 1-p,
    &\quad& \forall a\in\cA,
    &\qquad P(s|0,a) &= \frac{p}{|\cS|-1},
    &\quad& \forall (s,a)\in\cU, \\
    P(0|s,a) &= q,
    &\quad& \forall (s,a)\in\cU,
    &\qquad P(s|s,a) &= 1-q,
    &\quad& \forall (s,a)\in\cU, \\
    r(0,a) &= 0,
    &\quad& \forall a\in\cA,
    &\qquad r(s,a) &= 1,
    &\quad& \forall (s,a)\in\cU .
\end{alignat*}

\item In $\cM_z$, only the transition probabilities at $z$ change. We have
\begin{equation*}
\begin{alignedat}{4}
    P(0|0,a) &= 1-p,
    &\quad& \forall a\in\cA,
    &\qquad P(s|0,a) &= \frac{p}{|\cS|-1},
    &\quad& \forall (s,a)\in\cU, \\
    P(0|z) &= p,
    &&
    &\qquad P(s_z|z) &= 1-p,
    && \\
    P(0|s,a) &= q,
    &\quad& \forall (s,a)\in\cU\setminus\{z\},
    &\qquad P(s|s,a) &= 1-q,
    &\quad& \forall (s,a)\in\cU\setminus\{z\}, \\
    r(0,a) &= 0,
    &\quad& \forall a\in\cA,
    &\qquad r(s,a) &= 1,
    &\quad& \forall (s,a)\in\cU .
\end{alignedat}
\end{equation*}
\end{itemize}
For $\tau$ and $\varepsilon$ as in Theorem~\ref{thm:lower_bound}, set
\[
p=\frac{5}{\tau},\qquad \Delta=12\varepsilon p^2,\qquad q=p+\Delta.
\]
Then $p\leq 5/16$ and $0<\Delta/p<60/256<1/2$, so $p<q\leq 3p/2<1/2$. Figures~\ref{fig:lower_bound_m_0} and~\ref{fig:lower_bound_m_z} illustrate the two instances.

\begin{figure}[ht]
\centering
\begin{tikzpicture}[
    scale=0.75,
    transform shape,
    >=Stealth,
    state/.style={
        circle,
        draw=black,
        thick,
        minimum size=13mm,
        inner sep=0pt,
        font=\large
    },
    trans/.style={->, thick},
    prob/.style={font=\large},
    every node/.style={font=\large}
]

\node[state] (s0) at (-1.5,4) {$0$};

\node[state] (s1) at (-7.5,0) {$1$};
\node[state] (s2) at (-4.0,0) {$2$};
\node (dotsL) at (-1.625,0) {$\cdots$};
\node[state] (sz) at (1.0,0) {$s_z$};
\node (dotsR) at (3.125,0) {$\cdots$};
\node[state] (sk) at (4.5,0) {{\small $|\mathcal S|-1$}};

\draw[trans]
(s0) to[loop above,
    out=120,
    in=60,
    looseness=8
]
node[prob, pos=0.5] {$1-p$} (s0);

\draw[trans]
(s0.180) --
node[prob, pos=0.4, yshift=3mm, xshift=-6mm] {$\frac{p}{|\mathcal S|-1}$} (s1.60);

\draw[trans]
(s1.30) --
node[prob, below] {$q$} (s0.202.5);

\draw[trans]
(s0.225) --
node[prob, pos=0.5, yshift=2mm, xshift=-5mm] {$\frac{p}{|\mathcal S|-1}$}
(s2.60);

\draw[trans]
(s2.30) --
node[prob, right, yshift=-2mm] {$q$} (s0.247.5);

\draw[trans]
(s0.292.5) --
node[prob, pos=0.7, yshift=2mm, xshift=-8mm] {$\frac{p}{|\mathcal S|-1}$}(sz.120);

\draw[trans]
(sz.90) --
node[prob, right, yshift=0mm] {$q$} (s0.315);

\draw[trans]
(s0.337.5) --
node[prob, pos=0.6, yshift=-2mm, xshift=-4.5mm] {$\frac{p}{|\mathcal S|-1}$} (sk.150);

\draw[trans]
(sk.120) --
node[prob, above] {$q$} (s0.0);

\draw[trans]
(s1) edge[out=300,
    in=240,
    looseness=8]
node[prob, below] {$1-q$} (s1);

\draw[trans]
(s2) edge[out=300,
    in=240,
    looseness=8]
node[prob, below] {$1-q$} (s2);

\draw[trans]
(sz) edge[out=300,
    in=240,
    looseness=8]
node[prob, below] {$1-q$} (sz);

\draw[trans]
(sk) edge[out=300,
    in=240,
    looseness=8]
node[prob, below] {$1-q$} (sk);
\node[draw, rounded corners, inner sep=3pt, anchor=east, xshift=1.5cm, yshift=1.5cm] at (current bounding box.west) {
            \begin{tabular}{@{}r@{}l@{}}
                \textcolor{black}{$a \in \cA$: \rule[0.5ex]{0.5cm}{1pt}} &
            \end{tabular}
        };
\end{tikzpicture}
\caption{The constructed MDP instance $\cM_0$ used in the analysis of Theorem~\ref{thm:lower_bound}.}
    \label{fig:lower_bound_m_0}
\end{figure}
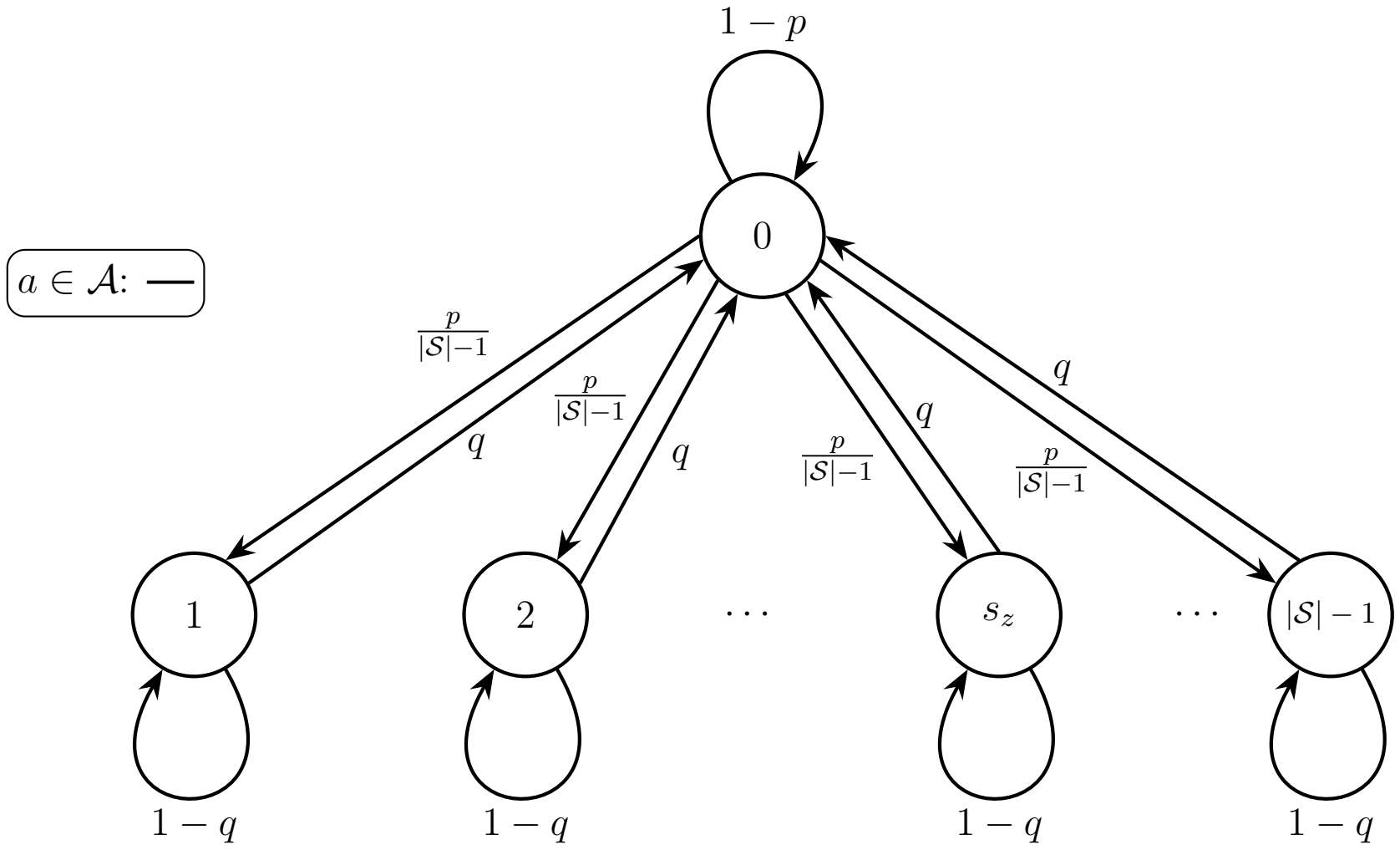

\begin{figure}[ht]
\centering
\begin{tikzpicture}[
    scale=0.75,
    transform shape,
    >=Stealth,
    state/.style={
        circle,
        draw=black,
        thick,
        minimum size=13mm,
        inner sep=0pt,
        font=\large
    },
    trans/.style={->, thick},
    prob/.style={font=\large},
    every node/.style={font=\large}
]

\node[state] (s0) at (-1.5,4) {$0$};

\node[state] (s1) at (-7.5,0) {$1$};
\node[state] (s2) at (-4.0,0) {$2$};
\node (dotsL) at (-1.625,0) {$\cdots$};
\node[state] (sz) at (1.0,0) {$s_z$};
\node (dotsR) at (3.125,0) {$\cdots$};
\node[state] (sk) at (4.5,0) {{\small $|\mathcal S|-1$}};

\draw[trans]
(s0) to[loop above,
    out=120,
    in=60,
    looseness=8
]
node[prob, pos=0.5] {$1-p$} (s0);

\draw[trans]
(s0.180) --
node[prob, pos=0.4, yshift=3mm, xshift=-6mm] {$\frac{p}{|\mathcal S|-1}$} (s1.60);

\draw[trans]
(s1.30) --
node[prob, below] {$q$} (s0.202.5);

\draw[trans]
(s0.225) --
node[prob, pos=0.5, yshift=2mm, xshift=-5mm] {$\frac{p}{|\mathcal S|-1}$}
(s2.60);

\draw[trans]
(s2.30) --
node[prob, right, yshift=0mm] {$q$} (s0.247.5);

\draw[trans]
(s0.292.5) --
node[prob, left, pos=0.7, yshift=0mm] {$\frac{p}{|\mathcal S|-1}$}
(sz.120);

\draw[trans, red]
(sz.90) --
node[prob, right, yshift=0mm] {$p$} (s0.315);

\draw[trans]
(s0.337.5) --
node[prob, pos=0.6, yshift=-2mm, xshift=-4.5mm] {$\frac{p}{|\mathcal S|-1}$} (sk.150);

\draw[trans]
(sk.120) --
node[prob, above] {$q$} (s0.0);

\draw[trans]
(s1) edge[out=300,
    in=240,
    looseness=8]
node[prob, below] {$1-q$} (s1);

\draw[trans]
(s2) edge[out=300,
    in=240,
    looseness=8]
node[prob, below] {$1-q$} (s2);

\draw[trans, red]
(sz) edge[out=300,
    in=240,
    looseness=8]
node[prob, below] {$1-p$} (sz);

\draw[trans]
(sk) edge[out=300,
    in=240,
    looseness=8]
node[prob, below] {$1-q$} (sk);

\node[draw, rounded corners, inner sep=3pt, anchor=east, xshift=1.5cm, yshift=1.5cm] at (current bounding box.west) {
            \begin{tabular}{@{}r@{}l@{}}
                \textcolor{red}{$(s,a)=z$: \rule[0.5ex]{0.5cm}{1pt}} &  \\
                \textcolor{black}{$(s,a)\neq z$: \rule[0.5ex]{0.5cm}{1pt}} &\\
            \end{tabular}
        };
\end{tikzpicture}
\caption{The instance $\cM_{z}$ in the proof of Theorem~\ref{thm:lower_bound}. The red arrows correspond to $(s_z,a_z)$. For all other actions at $s_z$, the transitions to $0$ and $s_z$ with probabilities $q$ and $1-q$ are omitted.}
    \label{fig:lower_bound_m_z}
\end{figure}
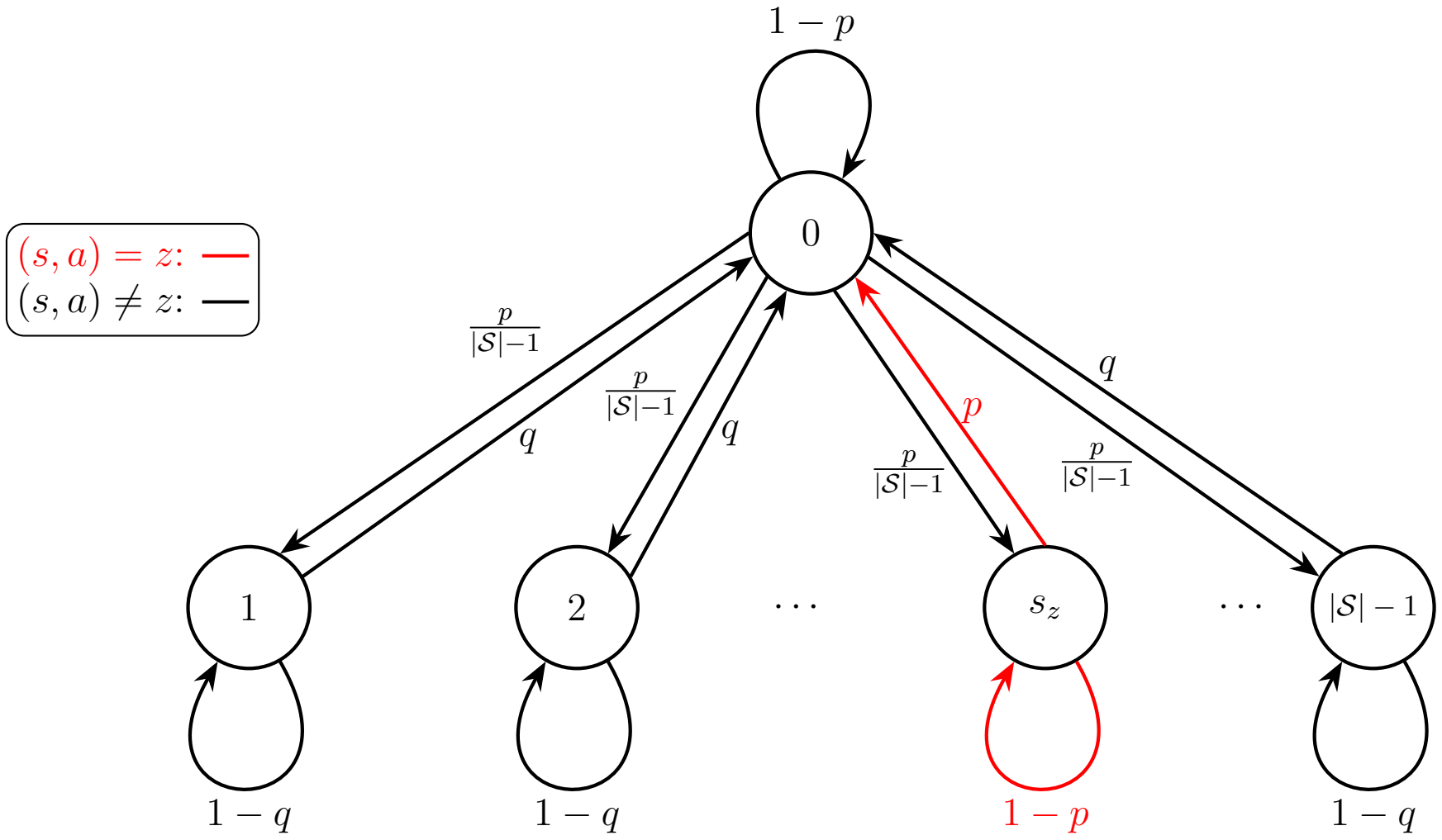

We use the following lemma to compute the stationary distribution and bound the averaging time of each instance.
\begin{lemma}
    \label{lem:lb_kernel_information}
    Let $p_0,p_1,\ldots,p_{|\cS|-1}\in(0,1/2]$ satisfy $p_0\leq p_s\leq 3p_0/2$ for all $s\neq 0$. Consider the transition kernel
    \begin{equation*}
        \bP
        =
        \begin{bmatrix}
        1-p_0 & \frac{p_0}{|\cS|-1} & \frac{p_0}{|\cS|-1} & \cdots & \frac{p_0}{|\cS|-1} \\
        p_{1} & 1-p_{1} & 0 & \cdots & 0 \\
        p_{2} & 0 & 1-p_{2} & \cdots & 0 \\
        \vdots & \vdots & \vdots & \ddots & \vdots \\
        p_{|\cS|-1} & 0 & 0 & \cdots & 1-p_{|\cS|-1}
        \end{bmatrix}.
    \end{equation*}
    Then the stationary distribution $\rho=(\rho_0,\ldots,\rho_{|\cS|-1})$ and the averaging time $\tavg(\bP)$ satisfy
    \begin{gather}
        \rho_0 = \frac{1}{1 + \sum_{s'=1}^{|\cS|-1}\frac{p_0}{(|\cS|-1)p_{s'}}},\quad \rho_s = \frac{\frac{p_0}{(|\cS|-1)p_{s}}}{1 + \sum_{s'=1}^{|\cS|-1}\frac{p_0}{(|\cS|-1)p_{s'}}}, \quad \forall s\in \set{1, \cdots, |\cS|-1},\\
        \frac{1}{8p_0}\leq \tavg(\bP)\leq \frac{5}{p_0}. \label{equ:lb_averaging_bound}
    \end{gather}
\end{lemma}
The proof of Lemma~\ref{lem:lb_kernel_information} is provided in Appendix~\ref{subsec:proof_of_lem:lb_kernel_information}.

\begin{lemma}
    \label{lem:lb_optimal_q}
    Consider the MDP $\cM$ in Definition~\ref{defn:hard_mdp_instance} with $p_{0,a}=p$ for all $a\in\cA$. The Bellman equation admits the solution
    \[
    \bQ^*(0,a)=0\quad(a\in\cA),\qquad \bQ^*(s,a)=\rho^*_{0}\bracket{1+ \frac{1-p_{s,a}}{\min_{a'}p_{s,a'}}}\quad((s,a)\in\cU),
    \]
    where $\rho^*_0=\rho_{\pi^*}(0)$ is the stationary probability of state $0$ under an optimal policy $\pi^*$.
\end{lemma}
The proof of Lemma~\ref{lem:lb_optimal_q} is provided in Appendix~\ref{subsec:proof_of_lem:lb_optimal_q}.

\begin{lemma}[Bretagnolle--Huber bound~\citep{canonne2023shortnoteinequalitykl}]
    \label{lem:the_bh_bound}
    For any two probability distributions $\mu$ and $\nu$, we have
    \[
    \TV{\mu, \nu}\leq 1-\frac{1}{2}\exp\bracket{ -D_{\mathrm{KL}}\bracket{\mu\|\nu}},
    \]
    where $D_{\mathrm{KL}}$ denotes the Kullback--Leibler (KL) divergence.
\end{lemma}

\subsubsection{Proof of Theorem~\ref{thm:lower_bound}}
\label{app:subsec:proof_of_theorem_lower_bound}
Write $Q_\theta^*=Q^*(\cM_\theta)$ for $\theta\in\{0\}\cup\cU$, with the normalization in Lemma~\ref{lem:lb_optimal_q}. In $\cM_0$, all actions induce the same transitions, so every stationary policy $\pi$ has transition kernel
\begin{equation*}
    \bP_{\pi}^{0}
    =
    \begin{bmatrix}
    1-p & \frac{p}{|\cS|-1} & \frac{p}{|\cS|-1} & \cdots & \frac{p}{|\cS|-1} \\
    q & 1-q & 0 & \cdots & 0 \\
    q & 0 & 1-q & \cdots & 0 \\
    \vdots & \vdots & \vdots & \ddots & \vdots \\
    q & 0 & 0 & \cdots & 1-q
    \end{bmatrix}.
\end{equation*}
By Lemma~\ref{lem:lb_kernel_information}, the stationary probability of state $0$ is
\[
\rho^*_{0} = \frac{1}{1 + \frac{p}{q}} = \frac{q}{p+q}.
\]
Lemma~\ref{lem:lb_optimal_q} therefore gives $\bQ_{0}^{*}(0,a)=0$ for all $a\in \cA$ and
\[
\bQ_{0}^{*}(s,a) = \frac{q}{p+q}\cdot \bracket{1 + \frac{1-q}{q}} = \frac{1}{p+q}=\frac{1}{2p + \Delta}\quad \forall (s,a)\in \cU.
\]
In $\cM_z$, a stationary policy $\pi$ induces the transition kernel
\begin{equation*}
    \bP_{\pi}^{z}
    =
    \begin{bmatrix}
    1-p & \frac{p}{|\cS|-1} & \frac{p}{|\cS|-1} & \cdots & \frac{p}{|\cS|-1} \\
    q & 1-q & 0 & \cdots & 0 \\
    \vdots & \vdots & \vdots & \vdots & \vdots \\
    \ell & 0 & \cdots & 1-\ell & \cdots \\
    \vdots & \vdots & \vdots & \vdots & \vdots \\
    q & 0 & 0 & \cdots & 1-q
    \end{bmatrix},
\end{equation*}
where
\[
\ell=\bP_\pi^z(s_z,0)=\pi(a_z\mid s_z)p+(1-\pi(a_z\mid s_z))q,
\]
and $\ell \in [p,q]$. Thus Lemma~\ref{lem:lb_kernel_information} applies to both instances with $p_0=p$. In particular,
\[
\frac{1}{8p}\leq \tavg(\bP_{\pi}^{\theta})\leq \frac{5}{p}=\tau,\qquad
\forall \pi\in\Pi^{\mathrm{S}},\quad \theta\in\{0,z\}.
\]
Since these chains are irreducible, $\cM_0,\cM_z\in\frakM_{\rm uni}(\tau)$.
In $\cM_z$, an optimal policy chooses $a_z$ at $s_z$ and any action elsewhere. By Lemma~\ref{lem:lb_kernel_information}, the stationary probability of state $0$ under this policy is
\[
\rho^*_{0} = \frac{1}{1 + \frac{p}{(|\cS|-1)p} + \frac{(|\cS|-2)p}{(|\cS|-1)q}} = \frac{(|\cS|-1)q}{|\cS|q + (|\cS|-2)p} = \frac{(|\cS|-1)(p+\Delta)}{2(|\cS|-1)p + |\cS|\Delta}.
\]
By Lemma~\ref{lem:lb_optimal_q},
\[
\bQ_{z}^{*}(z) = \rho^*_0\cdot \bracket{1 + \frac{1-p}{p}} = \frac{1}{p}\cdot \frac{(|\cS|-1)(p+\Delta)}{2(|\cS|-1)p + |\cS|\Delta} = \frac{(|\cS|-1)(p+\Delta)}{p\sqbk{2(|\cS|-1)p + |\cS|\Delta}}.
\]
The difference between $Q_z^*$ and $\bQ_{0}^{*}$ at $z$ is
\begin{align*}
    \bQ_{z}^{*}(z) - \bQ_{0}^{*}(z)=& \frac{(|\cS|-1)(p+\Delta)}{p\sqbk{2(|\cS|-1)p + |\cS|\Delta}} - \frac{1}{2p + \Delta}\\
    =& \frac{(|\cS|-1)(p+\Delta)(2p+\Delta) - p\sqbk{2(|\cS|-1)p + |\cS|\Delta}}{p\sqbk{2(|\cS|-1)p + |\cS|\Delta}(2p + \Delta)}\\
    =& \frac{2(|\cS|-1)p^2 + 3(|\cS|-1)\Delta p + (|\cS|-1)\Delta^2 - 2(|\cS|-1)p^2 - |\cS|\Delta p}{p\sqbk{2(|\cS|-1)p + |\cS|\Delta}(2p + \Delta)}\\
    =& \frac{\Delta\sqbk{(2|\cS|-3)p + (|\cS|-1)\Delta}}{p\sqbk{2(|\cS|-1)p + |\cS|\Delta}(2p + \Delta)}.
\end{align*}
Writing $x:=\Delta/p$ and $d:=|\cS|-1$, we have
\[
\bQ_{z}^{*}(z) - \bQ_{0}^{*}(z) = \frac{\Delta}{p^2}\frac{(2d-1) + dx}{(2 + x)\sqbk{2d + (d+1)x}}.
\]
For $d\geq 1$ and $0<x\leq 1/2$, we have
\[
5(dx + 2d - 1) - (2+x)(2d + (d+1)x)=6d - 5 + (d-2)x - (d+1)x^2\geq 1-x-2x^2\geq 0.
\]
Since $Q^*_{0}(0,a)=Q^*_{z}(0,a)=0$ and $\Delta=12\varepsilon p^2$, it follows that
\begin{equation}
    \label{equ:lb_minimax_rate_optimal_gap}
        \spnorm{\bQ_{0}^{*} - \bQ_{z}^{*}}\geq \bQ_{z}^{*}(z) - \bQ_{0}^{*}(z) \geq \frac{\Delta}{5p^2}> 2\varepsilon.
\end{equation}
Fix any deterministic sampling design $\{(s_i,a_i)\}_{i=1}^n$ as in Theorem~\ref{thm:lower_bound}. Let $\mathbb{P}_{\theta}^{(n)}$ denote the law of $\cD_n$ under $\cM_\theta$, and let
\[
N_z:=\sum_{i=1}^n\mathbb{I}\set{(s_i,a_i)=z},\qquad z\in\cU.
\]
The rewards are identical in both instances, and only the transitions at $z$ differ. By the chain rule for KL divergence,
\[
D_{\mathrm{KL}}\bracket{\mathbb{P}_{0}^{(n)}\|\mathbb{P}_{z}^{(n)}}=N_z D_{\mathrm{KL}}\bracket{\mathrm{Bern}(q)\|\mathrm{Bern}(p)}\leq N_z\frac{(q-p)^2}{p(1-p)}\leq N_z\frac{2\Delta^2}{p},
\]
where the first inequality follows from $\log x \leq x-1$. Since $\sum_{z\in\cU}N_z\leq n$, there exists $z^*\in\cU$ with $N_{z^*}\leq n/((|\cS|-1)|\cA|)$. Hence
\begin{equation}
    \label{equ:lb_kl_difference_bound}
    D_{\mathrm{KL}}\bracket{\mathbb{P}_{0}^{(n)}\|\mathbb{P}_{z^*}^{(n)}} \leq \frac{2\Delta^2}{p} \cdot \frac{n}{(|\cS|-1)|\cA|}\leq \frac{576n\varepsilon^2p^3}{|\cS||\cA|}.
\end{equation}
For any estimator $\widetilde Q=\widetilde Q(\cD_n)$, define the nearest-neighbor test
\[
\phi := \begin{cases}
    0,& \quad \spnorm{\widetilde Q-\bQ_{0}^{*}}\leq \spnorm{\widetilde Q-\bQ_{z^*}^*},\\
    1,& \quad \text{otherwise}.
\end{cases}
\]
By~\eqref{equ:lb_minimax_rate_optimal_gap} and the triangle inequality, the test is correct whenever the span error is at most $\varepsilon$. Thus
\begin{equation}
    \label{equ:phi_test_probability_bound}
    \begin{aligned}
        \mathbb{P}_{0}^{(n)}(\phi=1)&\leq\mathbb{P}_{0}^{(n)}\bracket{\spnorm{\widetilde Q-\bQ_{0}^{*}}>\varepsilon},\\
        \mathbb{P}_{z^*}^{(n)}(\phi=0)&\leq\mathbb{P}_{z^*}^{(n)}\bracket{\spnorm{\widetilde Q-\bQ_{z^*}^*}>\varepsilon}.
    \end{aligned}
\end{equation}
By Lemma~\ref{lem:the_bh_bound} and~\eqref{equ:lb_kl_difference_bound},
\begin{align*}
    \mathbb{P}_{0}^{(n)}(\phi=1)+\mathbb{P}_{z^*}^{(n)}(\phi=0)
    &\geq 1-\TV{\mathbb{P}_{0}^{(n)},\mathbb{P}_{z^*}^{(n)}}\\
    &\geq \frac{1}{2}\exp\bracket{-D_{\mathrm{KL}}\bracket{\mathbb{P}_{0}^{(n)}\|\mathbb{P}_{z^*}^{(n)}}}\\
    &\geq \frac{1}{2}\exp\bracket{-\frac{576n\varepsilon^2p^3}{|\cS||\cA|}}.
\end{align*}
Combining this bound with~\eqref{equ:phi_test_probability_bound} and substituting $p=5/\tau$ gives
\begin{equation}
    \max_{\theta\in\{0,z^*\}}\mathbb{P}_\theta^{(n)}\bracket{\spnorm{\widetilde Q-\bQ^*_\theta}>\varepsilon}
    \geq \frac{1}{4}\exp\bracket{-\frac{72000n\varepsilon^2}{|\cS||\cA|\tau^3}}.
\end{equation}
For $c_{\mathrm{lb}}=1/216000$ and $n$ as in Theorem~\ref{thm:lower_bound}, the right-hand side is at least $\delta^{1/3}/4>\delta$ since $\delta<1/8$. Both instances belong to $\frakM_{\rm uni}(\tau)$, so taking the infimum over all estimators completes the proof.

\section{Additional Proofs}
\label{sec:additional_proof}

\subsection{Proof of Lemma~\ref{lem:bound_tave_by_tmix}}
\label{app:subsec:proof_of_corollary_bound_tave_by_tmix}
For any fixed $\pi \in \Pi^{\mathrm{S}}$, let $\bK = \bP_{\pi} = P_\pi$ be the transition kernel of the Markov chain induced by $\pi$. If $\bK$ had two distinct recurrent classes, choosing an action from the support of $\pi(\cdot | s)$ at each state $s$ would give a stationary deterministic policy under which both classes remain closed. Each would then contain a recurrent class, contradicting Assumption~\ref{ass:unichain}. Thus $\bK$ has a unique stationary distribution $\rho$.

If $\tmix(\bK)=\infty$, the inequality $\tavg(\bK)\leq 8\tmix(\bK)$ is immediate. Suppose $\tmix(\bK)<\infty$. For any probability measure $\mu$ on $\cS$, stationarity of $\rho$ and~\eqref{equ:mixing_time} give
\[
\TV{\mu\bK^{\tmix(\bK)},\rho}
\leq \sum_{s\in\cS}|\mu(s)-\rho(s)|\TV{\bK^{\tmix(\bK)}(s,\cdot),\rho}
\leq \frac{1}{2}\TV{\mu,\rho}.
\]
For integers $\ell\geq 0$ and $t\geq \ell\tmix(\bK)$, we iterate this bound $\ell$ times starting from $\mu=\bK^{t-\ell\tmix(\bK)}(s,\cdot)$ to obtain~\citep[see also][Chapter~4]{levin2026markov}
\[
\sup_{s\in \cS}\TV{\bK^t(s, \cdot), \rho(\cdot)} \leq \frac{1}{2^\ell}.
\]
Then, for any fixed $T$, we have
\begin{align*}
    \sup_{s\in \cS}\TV{\frac{1}{T}\sum_{t=0}^{T-1} \bK^t(s,\cdot), \rho(\cdot)} =& \sup_{s\in \cS}\frac{1}{2}\lonenorm{\frac{1}{T}\sum_{t=0}^{T-1} \bK^{t}(s,\cdot) - \rho(\cdot)}\\
    \leq& \frac{1}{2T}\sum_{t=0}^{T-1}\sup_{s\in \cS}\lonenorm{\bK^{t}(s,\cdot) - \rho(\cdot)}\\
    =& \frac{1}{T}\sum_{t=0}^{T-1}\sup_{s\in \cS}\TV{\bK^{t}(s,\cdot), \rho(\cdot)}\\
    \leq& \frac{1}{T}\sum_{\ell=0}^{\infty}\sum_{t=\ell\tmix(\bK)}^{(\ell+1)\tmix(\bK) - 1} \sup_{s\in \cS}\TV{\bK^{t}(s,\cdot), \rho(\cdot)}\\
    \leq& \frac{1}{T}\sum_{\ell=0}^{\infty}\sum_{t=\ell \tmix(\bK)}^{(\ell+1)\tmix(\bK) - 1}\frac{1}{2^{\ell}} = \frac{2\tmix(\bK)}{T}.
\end{align*}
Taking $T = 8\tmix(\bK)$ gives $\tavg(\bK)\leq 8\tmix(\bK)$ by~\eqref{equ:averaging_time}.

We now show that $\tavg(P_\pi)$ is uniformly bounded over $\pi\in\Pi^{\mathrm{S}}$. For any such $\pi$, recall that $\bA_T=\frac{1}{T}\sum_{t=0}^{T-1}\bK^t$. Since $\bA_T\bK-\bA_T=(\bK^T-\bI)/T\to 0$, every limit point of each row of $\bA_T$ is stationary. By compactness of $\Delta(\cS)$ and uniqueness of $\rho$, each row converges to $\rho$. Thus, for some $T$,
\[
\max_{s,s'\in\cS}\TV{\bA_T(s,\cdot),\bA_T(s',\cdot)}<\frac{1}{4}.
\]
For this fixed $T$, $\bA_T$ depends continuously on $\pi$, so the inequality holds throughout a neighborhood of $\pi$. For each policy in this neighborhood, $\rho\bA_T=\rho$, so its stationary distribution is a convex combination of the rows of its averaging operator. By convexity of total variation, each row is within $1/4$ of that distribution. Hence the averaging time is at most $T$ throughout the neighborhood. By compactness of $\Pi^{\mathrm{S}}=\prod_{s\in\cS}\Delta(\cA)$, finitely many such neighborhoods cover $\Pi^{\mathrm{S}}$. The largest of the corresponding values of $T$ bounds $\sup_{\pi\in\Pi^{\mathrm{S}}}\tavg(P_\pi)$.

\subsection{Proof of Lemma~\ref{lem:lb_kernel_information}}
\label{subsec:proof_of_lem:lb_kernel_information}
The stationarity equation $\rho \bP=\rho$ gives
\[
\rho_s = \rho_0 \cdot \frac{p_0}{|\cS|-1} + \rho_s(1-p_{s}) \implies \rho_s = \rho_0 \frac{p_{0}}{(|\cS|-1)p_{s}},\quad \forall s\in \{1, \cdots, |\cS|-1\}.
\]
Since $\sum_{s}\rho_s = 1$, we have
\begin{gather}
    \rho_0 = \frac{1}{1 + \sum_{s'=1}^{|\cS|-1}\frac{p_0}{(|\cS|-1)p_{s'}}},\quad \rho_s = \frac{\frac{p_0}{(|\cS|-1)p_{s}}}{1 + \sum_{s'=1}^{|\cS|-1}\frac{p_0}{(|\cS|-1)p_{s'}}}, \quad \forall s\in \set{1, \cdots, |\cS|-1}.
\end{gather}
For the lower bound on the averaging time, fix $s\neq 0$ and suppose $T\leq 1/(8p_0)$. Since $p_s\leq 3p_0/2$, we have $tp_s\leq 3/16$ for $0\leq t<T$. Thus
\[
\frac{1}{T}\sum_{t=0}^{T-1}\bP^t(s,s) \geq \frac{1}{T}\sum_{t=0}^{T-1}(1-p_{s})^t \geq \frac{1}{T}\sum_{t=0}^{T-1}(1-tp_s)\geq \frac{13}{16}.
\]
Since $p_s\geq p_0$, we also have
\[
\rho_{s} = \frac{\frac{p_0}{(|\cS|-1)p_{s}}}{1+ \sum_{s'=1}^{|\cS|-1}\frac{p_0}{(|\cS|-1)p_{s'}}} \leq \frac{\frac{p_0}{(|\cS|-1)p_{s}}}{1+ \frac{p_0}{(|\cS|-1)p_{s}}} \leq \frac{1}{2}.
\]
It follows that
\[
d_{\mathrm{TV}}\bracket{\frac{1}{T}\sum_{t=0}^{T-1}\bP^t(s, \cdot), \rho} \geq \left|\frac{1}{T}\sum_{t=0}^{T-1}\bP^t(s, s) - \rho_s\right| \geq \frac{13}{16} - \frac{1}{2} > 1/4,
\]
which implies that
\[
\tavg(\bP) \geq \frac{1}{8p_0}.
\]
For the upper bound, every row of $\bP$ assigns mass at least $p_0$ to state $0$, since $1-p_0\geq p_0$ and $p_s\geq p_0$ for $s\neq 0$. Removing this common mass and normalizing the remaining rows gives a stochastic matrix $\widetilde{\bP}$ such that, for any distributions $\mu,\nu$,
\[
\TV{\mu\bP,\nu\bP}=(1-p_0)\TV{\mu\widetilde{\bP},\nu\widetilde{\bP}}\leq(1-p_0)\TV{\mu,\nu}.
\]
By stationarity of $\rho$ and convexity of total variation,
\[
\max_{s\in\cS}\TV{\frac{1}{T}\sum_{t=0}^{T-1}\bP^t(s,\cdot),\rho}
\leq \frac{1}{T}\sum_{t=0}^{T-1}(1-p_0)^t\leq \frac{1}{Tp_0}.
\]
Taking $T=\ceil{4/p_0}$ gives $\tavg(\bP)\leq T\leq 5/p_0$, completing the proof.

\subsection{Proof of Lemma~\ref{lem:lb_optimal_q}}
\label{subsec:proof_of_lem:lb_optimal_q}
We normalize $\bV^*(0)=0$. Since the reward is zero at state $0$ and one at all other states, we have $g^*=1-\rho_{\pi^*}(0)$. For any leaf state $s\in \set{1, \cdots, |\cS|-1}$, the Bellman equations give
\begin{align*}
    g^* + \bV^*(s) =& 1 + \max_{a\in\cA}\set{(1-p_{s,a})\bV^*(s) + p_{s,a}\bV^*(0)},\\
    g^* + \bQ^*(s,a) =& 1 + (1-p_{s,a}) \bV^*(s) + p_{s,a} \bV^*(0).
\end{align*}
At state $0$, the Bellman equation gives
\begin{equation}
    \label{equ:lower_bound_instance_normalized_v}
g^* = \frac{p}{|\cS|-1}\sum_{s'=1}^{|\cS|-1} \bV^*(s').
\end{equation}
Rearranging the equation for the leaf state, we obtain $\min_{a\in\cA}\set{p_{s,a}\bV^*(s)}=1-g^*=\rho_{\pi^*}(0)>0$, where the strict inequality follows from irreducibility. Since $p_{s,a}>0$ for all $a\in\cA$, we have $\bV^*(s)>0$ and hence
\[
\bV^*(s) = \frac{1-g^*}{\min_{a} p_{s,a}} = \frac{\rho_{\pi^*}(0)}{\min_{a} p_{s,a}}.
\]
Since $\bV^*(0)=0$, we have
\[
\bQ^*(s,a) = 1 - g^* + (1-p_{s,a}) \bV^*(s) = \rho_{\pi^*}(0) \bracket{1 + \frac{1-p_{s,a}}{\min_{a'}p_{s,a'}}}.
\]
At state $0$, we have
\[
g^* + \bQ^*(0, a) = \frac{p}{|\cS|-1}\sum_{s'=1}^{|\cS|-1} \bV^*(s') = g^*,
\]
where the last equality follows from~\eqref{equ:lower_bound_instance_normalized_v}. Thus $\bQ^*(0,a)=0$.

\section{\texorpdfstring{$\lambda$}{lambda}-Targeted Variance-Reduced Asynchronous Q-Learning}
\label{app:sec:async_v_r_q_learning}

We extend Algorithm~\ref{alg:sync_v_r_q_learning} to the asynchronous setting of Section~\ref{subsec:asynchronous_stablized_q_learning}. At each outer iteration $m$, we fix the reference Q-function $\widehat{Q}_m$ and use the variance-reduced asynchronous Q-learning algorithm of \citet{li2022sample} to approximate $\cB_\lambda(\widehat{Q}_m)$.

Each epoch uses $L+K$ consecutive transitions from a single trajectory generated by $\pi_b$. Denote the first $L$ transitions of epoch $n$ in outer iteration $m$ by $\{(s_{m,n,\ell-1},a_{m,n,\ell-1},s_{m,n,\ell})\}_{\ell=1}^L$. For each $(s,a)$, define the set of visit times
\[
    \cI_{m,n}(s,a)=\set{\ell\in\{1,\ldots,L\}:(s_{m,n,\ell-1},a_{m,n,\ell-1})=(s,a)}.
\]
The asynchronous counterpart of the averaged empirical Bellman operator in~\eqref{equ:sync_averaging_operator} is
\begin{equation}
    \label{equ:async_averaging_operator}
    \widetilde{\cT}_{m,n}(Q)(s,a)
    :=\frac{1}{|\cI_{m,n}(s,a)|}\sum_{\ell\in\cI_{m,n}(s,a)}
    \sqbk{r(s,a,s_{m,n,\ell})+\lambda V_{\widehat{Q}_m}(s_{m,n,\ell})+(1-\lambda)V_Q(s_{m,n,\ell})}.
\end{equation}
We set $\widetilde{\cT}_{m,n}(Q)(s,a)=0$ if $\cI_{m,n}(s,a)$ is empty. Each of the next $K$ transitions $(s,a,s')$ updates only the visited pair $(s,a)$. Both evaluations of $\widehat{\cT}_{m,n}^k$ in the update use the same $s'$ in~\eqref{equ:empirical_bellman_estimator}.

\begin{algorithm2e}[H]
\caption{Variance-Reduced Asynchronous $\lambda$-Targeted Q-Learning}
\label{alg:async_v_r_q_learning}
\DontPrintSemicolon
\textbf{Input:} $\lambda$, number of outer iterations $M$, number of epochs $N$, updates per epoch $K$, recentering length $L$, learning rate $\alpha$, initial state $s_0$, behavior policy $\pi_b$, initial value $\widehat{Q}_0=\mathbf{0}$\;

\For{$m=0,\ldots,M-1$}{
    Set $\widehat{Q}_{m,0}=\widehat{Q}_m$\;
    \For{$n=0,\ldots,N-1$}{
        Use the next $L$ transitions to form $\widetilde{\cT}_{m,n}(\widehat{Q}_{m,n})$ according to~\eqref{equ:async_averaging_operator}, and set $\widehat{Q}_{m,n}^0=\widehat{Q}_{m,n}$\;
        \For{$k=1,\ldots,K$}{
            Observe the next transition $(s,a,s')$ under $\pi_b$ and set $\widehat{Q}_{m,n}^k=\widehat{Q}_{m,n}^{k-1}$\;
            Update the entry $(s,a)$ according to
            \begin{equation}
                \label{equ:async_v_r_q_update}
                \begin{aligned}
                    \widehat{Q}_{m,n}^k(s,a)
                    &=(1-\alpha)\widehat{Q}_{m,n}^{k-1}(s,a)\\
                    &\quad+\alpha\bracket{\widehat{\cT}_{m,n}^k(\widehat{Q}_{m,n}^{k-1})
                    -\widehat{\cT}_{m,n}^k(\widehat{Q}_{m,n})
                    +\widetilde{\cT}_{m,n}(\widehat{Q}_{m,n})}(s,a).
                \end{aligned}
            \end{equation}
        }
        Set $\widehat{Q}_{m,n+1}=\widehat{Q}_{m,n}^K$\;
    }
    Set $\displaystyle\widehat{Q}_{m+1}=\widehat{Q}_{m,N}-\min_{(s,a)\in\cS\times\cA}\widehat{Q}_{m,N}(s,a)\mathbf{1}$\;
}
\Return{$\widehat{Q}_M$}\;
\end{algorithm2e}

Algorithm~\ref{alg:async_v_r_q_learning} uses a constant learning rate $\alpha$ and the same recentering length $L$ in every epoch. The trajectory continues across epochs and outer iterations without restarting.

\begin{theorem}
    \label{thm:async_v_r_stablized_q_learning}
    Suppose Assumptions~\ref{ass:unichain} and~\ref{ass:behavior_policy} hold and choose any $0<\lambda\leq 1/(\tavg+1)$. There exist universal constants $c_{avm},c_{avn},c_{av\alpha},c_{avk},c_{avl}>0$ such that, for any error probability $\delta\in(0,1)$ and accuracy level $\varepsilon\in(0,1]$, running Algorithm~\ref{alg:async_v_r_q_learning} with
    \begin{equation}
        \label{equ:async_v_r_parameter_selection}
        \begin{aligned}
            M&=\left\lceil c_{avm}\log\frac{4\tavg}{\varepsilon}\right\rceil,\qquad
            N=\left\lceil c_{avn}\log\frac{1}{\lambda^2\varepsilon}\right\rceil,\\
            \alpha&=\frac{c_{av\alpha}}{\log\frac{|\cS||\cA|MN(K+L)}{\delta}}
            \min\set{\frac{\lambda^2}{(1-\lambda)^2},\frac{1}{\tmix(P_{\pi_b})}},\\
            K&\geq\frac{c_{avk}}{\mu_\wedge}
            \bracket{\frac{1}{\lambda^3}+\frac{\tmix(P_{\pi_b})}{\lambda}}
            \log\frac{1}{\lambda^2\varepsilon}\log\frac{|\cS||\cA|MN(K+L)}{\delta},\\
            L&\geq\frac{c_{avl}}{\mu_\wedge}
            \bracket{\frac{1}{\lambda^3\varepsilon^2}+\tmix(P_{\pi_b})}
            \log\frac{|\cS||\cA|MN(K+L)}{\delta}
        \end{aligned}
    \end{equation}
    yields $\mathrm{sp}(\widehat{Q}_M-Q^*)\leq\varepsilon$ with probability at least $1-\delta$.
\end{theorem}

The proof follows that of Theorem~\ref{thm:v_r_stablized_q_learning} in the synchronous setting, using Theorem~4 of \citet{li2022sample} for the discounted inner oracle with $\gamma=1-\lambda$ and the mixing time comparison in Section~\ref{subsec:discounted_async_with_deterministic_reward}. Under the induction hypothesis in the proof of Corollary~\ref{cor:vr_bounded_reward}, the initial sup norm error is at most $9/\lambda$, which suffices for their argument in Section~IX-B. As in Section~\ref{app:subsec:vr_single_stage_oracle}, the sampled reward cancels in~\eqref{equ:async_v_r_q_update}. For~\eqref{equ:async_averaging_operator}, we apply Hoeffding's inequality to the rewards at the first $j$ visits to each $(s,a)$, uniformly over $1\leq j\leq L$, and then use Lemma~8 of \citet{li2022sample} to bound each visit count below by $L\mu_\wedge/2$. With failure probability at most $\delta/(2MN)$ per epoch, the additional reward error after division by $\lambda$ is
\[
    O\!\left(\frac{1}{\lambda}\sqrt{\frac{\log(|\cS||\cA|MNL/\delta)}{L\mu_\wedge}}\right)
    =O(\sqrt{\lambda}\,\varepsilon),
\]
which is absorbed by increasing $c_{avl}$. Allocating the remaining $\delta/(2M)$ per outer iteration to the discounted oracle gives an inner error of at most $(1-\kappa)\varepsilon/4$ with conditional failure probability at most $\delta/M$. The same induction and~\eqref{equ:model_free_error_bound} yield the claim.

\paragraph{Sample complexity.} Algorithm~\ref{alg:async_v_r_q_learning} uses $MN(K+L)$ transitions. For $\lambda=1/(\tavg+1)$, we can choose $K$ and $L$ satisfying~\eqref{equ:async_v_r_parameter_selection} so that the total sample complexity is
\[
    \widetilde{O}\bracket{\frac{\tavg^3}{\mu_\wedge\varepsilon^2}
    +\frac{\tavg\tmix(P_{\pi_b})}{\mu_\wedge}}.
\]

\end{document}